%% file: sn-article.tex
\documentclass[pdflatex,sn-mathphys-num]{sn-jnl}

\usepackage{graphicx}
\usepackage{array}      % Clean table column formatting
\usepackage{multirow}
\usepackage{amsmath,amssymb,amsfonts}
\usepackage{amsthm}
\usepackage{mathrsfs}
\usepackage[title]{appendix}
\usepackage{xcolor}
\usepackage{textcomp}
\usepackage{manyfoot}
\usepackage{booktabs}
\usepackage{algorithm}
\usepackage{algorithmicx}
\usepackage{algpseudocode}
\usepackage{listings}
\usepackage[utf8]{inputenc}
\usepackage[T1]{fontenc}
\usepackage{url}
\usepackage{nicefrac}
\usepackage{microtype}
\usepackage{subfig}
\usepackage{enumitem}
\theoremstyle{thmstyleone}
\newtheorem{theorem}{Theorem}

\newtheorem{corollary}[theorem]{Corollary}
\newtheorem{assumption}[theorem]{Assumption}

\theoremstyle{thmstyletwo}

\newtheorem{remark}[theorem]{Remark}

\theoremstyle{thmstylethree}
\newtheorem{definition}[theorem]{Definition}

\usepackage{thmtools}

\begin{document}

\title[No Labels, Some Problems: Continual Adaptation in Data Streams with Label Proportions]{No Labels, Some Problems: Continual Adaptation in Data Streams with Label Proportions}

%%=============================================================%%
%% GivenName	-> \fnm{Joergen W.}
%% Particle	-> \spfx{van der} -> surname prefix
%% FamilyName	-> \sur{Ploeg}
%% Suffix	-> \sfx{IV}
%% \author*[1,2]{\fnm{Joergen W.} \spfx{van der} \sur{Ploeg} 
%%  \sfx{IV}}\email{iauthor@gmail.com}
%%=============================================================%%

\author*[1]{\fnm{Huw} \sur{Day}}\email{huw.day@bristol.ac.uk}

\author[1]{\fnm{Nan} \sur{Lu}}%\email{iiauthor@gmail.com}
%\equalcont{These authors contributed equally to this work.}

\author[1]{\fnm{Telmo M.} \sur{Silva Filho}}%\email{iiiauthor@gmail.com}
%\equalcont{These authors contributed equally to this work.}

% \affil[1]{\orgdiv{School of Engineering Mathematics and Technology}, \orgname{University of Bristol}, \country{UK}}
% %\orgaddress{\street{Street}, \city{City}, \postcode{100190}, \state{State}, \country{Country}}}

% \affil[2]{\orgdiv{School of Computer Science}, \orgname{University of Bristol}, \country{UK}}

\affil[1]{\orgname{University of Bristol}, \country{UK}}
%\orgaddress{\street{Street}, \city{City}, \postcode{10587}, \state{State}, \country{Country}}}

%\affil[3]{\orgdiv{Department}, \orgname{Organization}, \orgaddress{\street{Street}, \city{City}, \postcode{610101}, \state{State}, \country{Country}}}

%%==================================%%
%% Sample for unstructured abstract %%
%%==================================%%

\abstract{
Learning from Label Proportions (LLP) trains instance-level classifiers using bags of unlabelled instances annotated only with class proportions. Although suitable to privacy-sensitive and annotation-constrained domains, existing LLP methods assume \emph{stationary} data distributions, whereas real-world data streams evolve under concept drift. In this work, we establish a loss-agnostic theoretical analysis of drift observability, and introduce principled continual adaptation strategies for \emph{continual} LLP across virtual, real, and total concept drift. We prove that under standard IID demographic bagging, virtual drift observability is $\mathcal{O}(1)$, invariant to bag size $N$, allowing passive continual adaptation via temporal-knowledge distillation and prior-constrained unlabelled replay, whereas pure real concept drift decays at rate $\mathcal{O}(1/N)$ regardless of LLP objective. Conversely, grouping instances into compact Voronoi partitions maximises worst-case real-drift sensitivity to $\Theta(1)$, but induces an irreducible Naive Bayes prior transport bias, pointwise mixture-operator rank degeneracy and a strictly positive excess classification risk floor, establishing a fundamental Observability--Identifiability Trade-Off. 
To resolve this tension, we decouple 
% To resolve this tension, we propose \textbf{V}oronoi-\textbf{I}nformed \textbf{S}patial \textbf{T}argeting for \textbf{A}daptation (\textbf{VISTA}), which decouples 
detection from learning by using synthetic Voronoi regrouping strictly as an unsupervised drift sensor to direct a minimal active medoid budget while retaining demographic bags for weak supervision. Across vision %(Coloured MNIST) 
and real-world tabular streams, %(ELEC2, Covertype), 
continual regularisation recovers up to $98.5\%$ of supervised performance under virtual drift.
% while exposing a structural replay-rank requirement for surrogate-set classification. 
Under real and total drift, our experiments confirm the impact of the transport noise floor, characterising when broad global-medoid coverage excels under diffuse unregularised drift versus when discrepancy-guided Voronoi querying better preserves backward retention and low-budget adaptation.}


%%\pacs[JEL Classification]{D8, H51}

%%\pacs[MSC Classification]{35A01, 65L10, 65L12, 65L20, 65L70}

\maketitle

\section{Introduction}
\label{intro}

% Previous work has considered the weakly supervised learning problem of performing multi-class classification equipped only with bagged class priors, often referred to as Learning from Label Proportions (LLP) 
Learning from Label Proportions (LLP) addresses a fundamental challenge in modern machine learning: training instance-level classifiers when only bagged class priors (label proportions) are available \cite{dulacarnold2019labelproportion, lu2021binary, lu2022federatedlearningunlabeleddata, NIPS2014_LabelProp, SVMLabelProp}. This weakly supervised paradigm is well motivated and practically useful in privacy-sensitive and annotation-constrained domains, ranging from
% well motivated problem in situations where annotation cost is high or where we seek to preserve privacy for individuals in a dataset, common in settings such as 
healthcare \cite{MedicalSegmentation}
% , social media data 
and demographic analysis \cite{PoliticalSentimentTwitter} to video event detection \cite{VideoDetectLabelProp}.
A key assumption in existing LLP literature is the \emph{stationarity} of the underlying data distribution. However, real-world data streams are inherently \emph{non-stationary}. Adapting LLP models to such evolving distributions, a.k.a., concept drift, without catastrophic forgetting~\cite{mccloskey1989catastrophic,ForgettingSurvey, CLMedical} remains a largely unexplored frontier.
% In addition to label scarcity, it is often not a valid assumption that the underlying distribution of training data is stationary in these settings. Continual Learning (CL) is where models receive samples from a distribution which is changing over time \cite{mccloskey1989catastrophic,ForgettingSurvey, CLMedical}. This distribution shift is termed \emph{Concept Drift} and can manifest in different ways, affecting the features as in virtual drift (VD), the relationship between labels and features as in real drift (RD), or affecting both as in total drift (TD), for incoming data \cite{driftsurvey}.

The primary challenge in this continual adaptation is a unique \emph{epistemic barrier} governing drift observability.
Concept drift manifests in different ways, affecting the features as in Virtual Drift (VD), the relationship between labels and features as in Real Drift (RD), or affecting both as in Total Drift (TD), for incoming data \cite{driftsurvey}. While these shifts are readily observable in fully supervised streaming via instance-level errors, detecting them in LLP is fundamentally entangled with the bagging geometry.
% In weakly supervised settings where we only have class priors for each bag of instances, our ability to detect drift over time is inherently limited. 
Assuming full access to features, we expect to be able to detect VD. However, when considering the relationship between labels and features, the drift signal depends on the size of the bags. If all items are in a single bag, then one can swap labels provided the class priors remain the same and perfectly obscure an RD signal. At the other extreme, at one item per bag, we have fully supervised learning, where RD is completely detectable. Intuitively the observability of RD decreases as bag size increases, but no previous work has formalised or tested this relationship.

To this end, this paper investigates continual adaptation in LLP across VD, RD and TD. Our main contributions are:
\begin{itemize}[leftmargin=*]
    \item \textbf{Loss-agnostic drift observability analysis (Section~\ref{sec:driftobs}):} We derive an exact decomposition of the Drift Observability Signal (Theorem \ref{thm:generalized_observability}), proving that for standard IID bagging, VD observability is $\mathcal{O}(1)$, invariant to bag size $N$, while pure RD decays at rate $\mathcal{O}(1/N)$ regardless of the LLP objective.
    \item \textbf{Continual adaptation to VD (Section~\ref{subsec:virtualdriftmit}):} We introduce a loss-agnostic framework combining temporal knowledge distillation~\cite{hinton2015distillingknowledgeneuralnetwork} and prior-constrained unlabelled replay~\cite{replaybuffers}, recovering up to 98.5\% of supervised performance on Coloured MNIST and up to 88.2\% on real-world tabular streams without instance labels.
    \item \textbf{The Observability--Identifiability Trade-Off (Theorem~\ref{thm:tradeoff}):} We prove Voronoi tesselation is the bag structure which maximises RD observability to $\Theta(1)$ (Theorem \ref{thm:voronoi}), but 
% simultaneously 
induces an irreducible Naive Bayes prior transport bias (Lemmas \ref{lem:transportdiv} and \ref{lem:transportbound}), pointwise mixture-operator degeneracy (Theorem \ref{thm:degeneracy}), and an irreducible excess classification risk floor (Theorem \ref{thm:riskdecoupling}), establishing a fundamental trade-off between drift detection and LLP learnability (Theorem \ref{thm:tradeoff}).
\item \textbf{Active adaptation (Section~\ref{sec:active_methodology}):} We propose decoupling detection from learning, using synthetic Voronoi regrouping as a drift sensor to direct an active budget toward prototypes, while retaining demographic bags for weak supervision. Our experiments characterise when global-medoid coverage excels under diffuse drift versus when discrepancy-guided querying better preserves backward task retention.
\end{itemize}

\section{Related Work and Problem Formulation}

\subsection{Learning from Label Proportions}
\label{sec:related_llp}

Learning from Label Proportions (LLP) trains instance-level classifiers using only bags of unlabelled samples annotated with aggregate class proportions, making it well suited to privacy-sensitive and annotation-constrained domains such as medical imaging~\cite{MedicalSegmentation}, social media demographic analysis~\cite{PoliticalSentimentTwitter} and video event detection~\cite{VideoDetectLabelProp}. Early work established statistical identifiability via mean-operator matching (MeanMap)~\cite{labelsfromlabelprop}, maximum-margin formulations ($\propto$SVM)~\cite{SVMLabelProp}, and proportion-risk consistency analyses~\cite{NIPS2014_LabelProp}. Modern deep LLP methods broadly divide into two paradigms: \emph{proportion-risk} methods, which directly minimise divergence between reported and predicted bag priors (optionally with consistency regularisation)~\cite{dulacarnold2019labelproportion,tsai2020learning}, and \emph{classification-risk} or transition-based methods, which exploit differences across bag mixtures to construct unbiased instance-level surrogates via learning from multiple unlabelled datasets, surrogate-set classification, or label-noise reductions~\cite{lu2018minimal,lu2021binary,lu2022federatedlearningunlabeleddata,zhang2022learning}.

Crucially, most LLP identifiability guarantees rely on conditional independence of features and bag assignment given the label ($X \perp Z \mid Y$, corresponding to random or demographic bagging) alongside linearly independent bag priors. Prior work showed that MeanMap fails when $P(X \mid Y=c, Z=k) \neq P(X \mid Y=c)$~\cite{labelsfromlabelprop,NIPS2014_LabelProp}, while transition-based analyses proved that unbiased risk inversion suffers exploding sample complexity as bag proportions converge~\cite{lu2018minimal}. When bags are instead constructed directly from features $X$ (e.g., $k$-means bagging~\cite{tsai2020learning}), Franco et al.~\cite{franco2023dependence} showed that standard surrogate model selection collapses. We build directly on these observations by formalising the exact pointwise operator degeneracy and information-theoretic risk floor induced by spatial (Voronoi) bagging, and situating this breakdown within non-stationary data streams.

\subsection{Continual Learning and Concept Drift}

Continual Learning (CL) studies sequential adaptation across non-stationary streams while mitigating \emph{catastrophic forgetting}---the rapid degradation of previously acquired representations when learning new tasks~\cite{mccloskey1989catastrophic,ForgettingSurvey}. Dominant mitigations include functional regularisation via knowledge distillation~\cite{hinton2015distillingknowledgeneuralnetwork} and rehearsal via experience replay buffers~\cite{replaybuffers}. In streaming settings, distribution non-stationarity is formalised as \emph{concept drift}, distinguishing between VD (shifts in $P(X)$ with invariant $P(Y \mid X)$), RD (shifts in $P(Y \mid X)$ with invariant $P(X)$), and TD (shifts in both $P(X)$ and $P(Y \mid X)$)~\cite{driftsurvey}.

Classical drift detectors and adaptive streaming learners~\cite{driftsurvey} assume access to instance-level ground-truth labels. Where full supervision is costly or delayed (e.g. clinical deployment~\cite{CLMedical}), practitioners combine drift detection with delayed labels or selective annotation. However, standard uncertainty-based active learning struggles under RD when a historical classifier becomes confidently wrong on shifted regions~\cite{zliobaite2014active}, while \emph{cold-start} active learning selects geometric prototypes or cluster medoids~\cite{hacohen2022active} without exploiting aggregate proportions to localise drift. Because existing LLP methods assume stationarity whereas CL and drift-adaptation methods assume instance-level supervision, their intersection remains largely unexplored. Our work bridges this gap by characterising drift observability under proportion supervision and combining passive continual regularisation (for VD) with targeted active querying (for RD and TD).

\subsection{Problem Formulation}
\label{subsec:learningclassprior}

At each time step $t$, we observe a dataset over $\mathcal{X} \times \{1, \dots, C\}$ partitioned into $K$ unlabelled bags, $D_t = \{B_{t,1}, \dots, B_{t,K}\}$. Instance-level labels are unobserved; instead, each bag $B_{t,k}$ is annotated with its class-prior vector $\pi_{t,k} \in \Delta^{C-1}$ with entries $\pi_{t,k,c} = P(Y=c \mid x \in B_{t,k})$ for $c \in [C]$, forming the aggregate class-statistics matrix $\mathbf{\Pi}_t = [\pi_{t,1}, \dots, \pi_{t,K}]^\top \in \mathbb{R}^{K \times C}$ (e.g., from public reports or census data~\cite{PoliticalSentimentTwitter}). Our goal at step $t$ is to update a parametrised classifier $f_{\theta_t}: \mathcal{X} \to \mathbb{R}^C$ that adapts to $D_t$ while preserving performance on past tasks where $P(Y \mid X)$ remains valid.

Because our continual framework is agnostic to the choice of stationary LLP objective, we denote by $\mathcal{L}_{\mathrm{surr}}(\theta; D_t, \mathbf{\Pi}_t)$ any differentiable bag-level loss whose stationary assumptions hold at time $t$, and instantiate it with two representative paradigms:
\begin{itemize}[leftmargin=*]
    \item \emph{Direct Bag-Level Proportion Matching ($\mathcal{L}_{\mathrm{prop}}$):} Following~\cite{dulacarnold2019labelproportion}, we compute each bag's empirical predicted distribution $\hat{\pi}_{t,k} = \frac{1}{|B_{t,k}|} \sum_{x \in B_{t,k}} \sigma(f_{\theta_t}(x))$ and minimise the mean KL divergence across bags: $\mathcal{L}_{\mathrm{prop}} = \frac{1}{K} \sum_{k=1}^K D_{\mathrm{KL}}(\pi_{t,k} \,\|\, \hat{\pi}_{t,k})$.
    \item \emph{Instance-Level Surrogate-Set Classification ($\mathcal{L}_{\mathrm{UL}}$):} Following~\cite{lu2021binary,lu2022federatedlearningunlabeleddata}, bag identity $Z \in [K]$ acts as an observable proxy label. A fixed, differentiable transformation $Q_t$---determined by $\mathbf{\Pi}_t$, bag-sampling probabilities, and target class priors---maps predicted class posteriors $\sigma(f_{\theta_t}(x))$ to bag posteriors $P_{\theta_t}(Z=k \mid x) = [Q_t(\sigma(f_{\theta_t}(x)))]_k$, optimised via negative log-likelihood: $\mathcal{L}_{\mathrm{UL}} = -\frac{1}{|D_t|} \sum_{k=1}^K \sum_{x \in B_{t,k}} \log P_{\theta_t}(Z=k \mid x)$. At inference, $Q_t$ is discarded and $f_{\theta_t}$ predicts class labels directly.
\end{itemize}

\section{Drift Observability in Data Streams with Label Proportions}
\label{sec:driftobs}

Our goal in this section is to understand concept drift at an instance level and then compare this with the aggregate signal that is detectable in the LLP setting. First we consider drift at the instance level.

% Consider a stream of $K$ bags $\{B_{k}\}_{k=1}^{K}$, each bag contains $N$ samples: $B_{k}=\{x_{1}^{(k)}, x_{2}^{(k)}, \ldots, x_{N}^{(k)} \}$. 

\begin{definition}[Pointwise Effective Drift]
\label{def:pointwise_drift}
Let $\hat{P}_{\theta_t}(Y \mid X = x) := \sigma(f_{\theta_t}(x)) \in \Delta^{C-1}$ denote the frozen class-posterior predictor trained on $P_t(X,Y)$. For any incoming feature $x \in \mathcal{X}$ at time $t+1$, we define the pointwise effective drift vector $\delta(x) \in \mathbb{R}^C$ as:
%\begin{equation}
$\delta(x) := P_{t+1}(Y \mid X = x) - \hat{P}_{\theta_t}(Y \mid X = x).$
%\end{equation}
When the historical model is well-calibrated on $P_t(X)$ (i.e., $\hat{P}_{\theta_t}(Y \mid x) = P_t(Y \mid x)$ on $\operatorname{supp}(P_t)$), $\delta(x)$ reduces under pure RD ($P_{t+1}(X) = P_t(X)$) to the exact posterior shift $P_{t+1}(Y \mid x) - P_t(Y \mid x)$.
\end{definition}

Now we consider the first two moments %(i.e. expectation and covariance) 
of our pointwise concept drift and show that they correspond with VD and RD respectively.

\begin{restatable}[Moments of Drift and Observability]{lemma}{moments}
\label{lem:moments}
Let $\bar{\delta} = \mathbb{E}_{x \sim P_{t+1}(X)}[\delta(x)]$ be the expected pointwise drift under the current input distribution, and let $\Sigma_\delta = \mathrm{Cov}_{x \sim P_{t+1}(X)}(\delta(x))$ be its covariance matrix.
\begin{enumerate}
    \item \emph{First Moment (Global Prior Shift):} $\bar{\delta} = P_{t+1}(Y) - \mathbb{E}_{x \sim P_{t+1}(X)}[\hat{P}_{\theta_t}(Y \mid X)]$. A non-zero first moment ($\|\bar{\delta}\|_2 > 0$) captures global distribution shifts and covariate-induced prior mismatches.
    \item \emph{Second Moment (Local Concept Variation):} Under pure RD with a well-calibrated historical model ($\hat{P}_{\theta_t}(Y \mid x) = P_t(Y \mid x)$) and no global label shift ($\bar{\delta} = \mathbf{0}$), the local spatial variation of the concept boundary is captured entirely by $\mathrm{Tr}(\Sigma_\delta) = \mathbb{E}_{x \sim P_{t+1}(X)}\left[\|\delta(x)\|_2^2\right]$.
\end{enumerate}
\end{restatable}

Proof in Appendix \ref{app:momentsofdrift}. Understanding the relationship between the moments of the pointwise drift signal and the different kinds of global concept drift will prove vital in deducing the limitations in drift observability in a LLP setting.

\begin{definition}[Drift Observability Signal]
\label{def:drift_signal}
The Drift Observability Signal (DOS) detected by the bag-level prior matching loss across $K$ unlabelled bags at time step $t+1$ is defined as:
%\begin{equation}
$\mathcal{O}(K, N) := \mathbb{E}_{\{B_k\}}\left[ \sum_{k=1}^K \|\pi_{t+1,k} - \hat{\pi}_{t+1,k}\|_2^2 \right]$
%\end{equation}
where $\pi_{t+1, k}=\frac{1}{N}\sum_{n=1}^{N}P_{t+1}(Y \mid x_{n}^{(k)})$ is the ground-truth bag prior and $\hat{\pi}_{t+1, k}=\frac{1}{N}\sum_{n=1}^{N}\hat{P}_{\theta_t}(Y \mid x_{n}^{(k)})$ is the average prediction of the frozen historical model evaluated on the incoming stream.
\end{definition}

%The DOS is defined in terms of the ground-truth bag priors and the historical model predictions evaluated on incoming streams of data. 
%\begin{equation}
Define the intra-bag covariance: $\Gamma_k := \mathbb{E}\left[ (\delta(x_i^{(k)}) - \bar{\delta})(\delta(x_j^{(k)}) - \bar{\delta})^\top \right] \in \mathbb{R}^{C \times C}$ for $i \neq j$.
%\end{equation}
Now we can show that the DOS can be written as a linear combination of the VD signal, the RD signal and a term that represents the mean intra-bag covariance. We note that this result is agnostic of LLP method.

\begin{restatable}[Generalised Drift Observability Theorem]{theorem}{obs}
\label{thm:generalized_observability}
The Drift Observability Signal across $K$ correlated bags satisfies:
\begin{equation}
\label{eq:gen_observability}
\mathcal{O}(K,N) = K\|\bar{\delta}\|_2^2 + \frac{K}{N}\operatorname{Tr}(\Sigma_\delta) + \frac{K(N-1)}{N}\overline{\operatorname{Tr}(\Gamma)},
\end{equation}
where $\overline{\operatorname{Tr}(\Gamma)} = \frac{1}{K}\sum_{k=1}^K \operatorname{Tr}(\Gamma_k)$ represents the mean intra-bag drift covariance.
\end{restatable}

The proof works by centring each bag's mean pointwise drift around $\bar{\delta}$ and expanding $\|\bar{\delta} + \frac{1}{N}\sum_{n=1}^N (\delta(x_n^{(k)}) - \bar{\delta})\|_2^2$ splits the expectation into the $N$-invariant global shift $\|\bar{\delta}\|_2^2$, $N$ diagonal variance terms ($\operatorname{Tr}(\Sigma_\delta)$), and $N(N-1)$ off-diagonal pairwise cross-covariances ($\operatorname{Tr}(\Gamma_k)$). Full proof in Appendix \ref{app:driftobservetheorem}. Lemma \ref{lem:moments} and Theorem \ref{thm:generalized_observability} show the relationship between $N$, $K$ and the observability of VD and RD. If we write $\rho = \frac{\overline{\operatorname{Tr}(\Gamma)}}{\operatorname{Tr}(\Sigma_\delta)} \in [-1, 1]$ for the intra-bag correlation ratio, then $\rho=0$ is precisely the case where instances are sampled IID from the global dataset into individual bags. This allows us to rewrite Equation~\eqref{eq:gen_observability}:

\begin{equation}
\label{eq:driftobs2}
\mathcal{O}(K,N) = \underbrace{K\|\bar{\delta}\|_2^2}_{\text{Virtual Drift Signal: } \mathcal{O}_{\mathrm{virtual}}} + \underbrace{K\operatorname{Tr}(\Sigma_\delta)\left( \frac{1 + (N-1)\rho}{N} \right)}_{\text{Real Drift Signal: } \mathcal{O}_{\mathrm{real}}}.
\end{equation}

\subsection{Drift Observability with IID Bags}

%First we consider the instance where the bags are IID: 

\begin{corollary}
\label{corr:observe}
As a direct corollary of Theorem \ref{thm:generalized_observability}, considering Equation \ref{eq:driftobs2} in the IID case where $\rho=0$ we have that:

\begin{enumerate}
    \item Under pure VD we have $\bar{\delta}\neq 0, \Sigma_\delta = 0$: $\mathcal{O}(K, N)=K||\mathbb{E}_x[\delta(x)]||_2^2$. VD observability is completely independent of bag size $N$. 
    \item Under pure RD we have $\bar{\delta}\ = 0, \Sigma_\delta \neq 0$: $\mathcal{O}(K, N)=\frac{K}{N}\mathrm{Tr}(\Sigma_\delta).$ RD observability is inversely proportional to bag size $N$.
    \item In the fully supervised limit ($N = 1$): $\mathcal{O}(K, 1) = K \left(\|\mathbb{E}_x[\delta(x)]\|_2^2 + \mathrm{Tr}(\Sigma_\delta)\right)$. At instance level, the model recovers full sensitivity to both global and localised concept drift.
\end{enumerate}
\end{corollary}

\begin{figure*}[t]
    \centering
    \includegraphics[width=\linewidth]{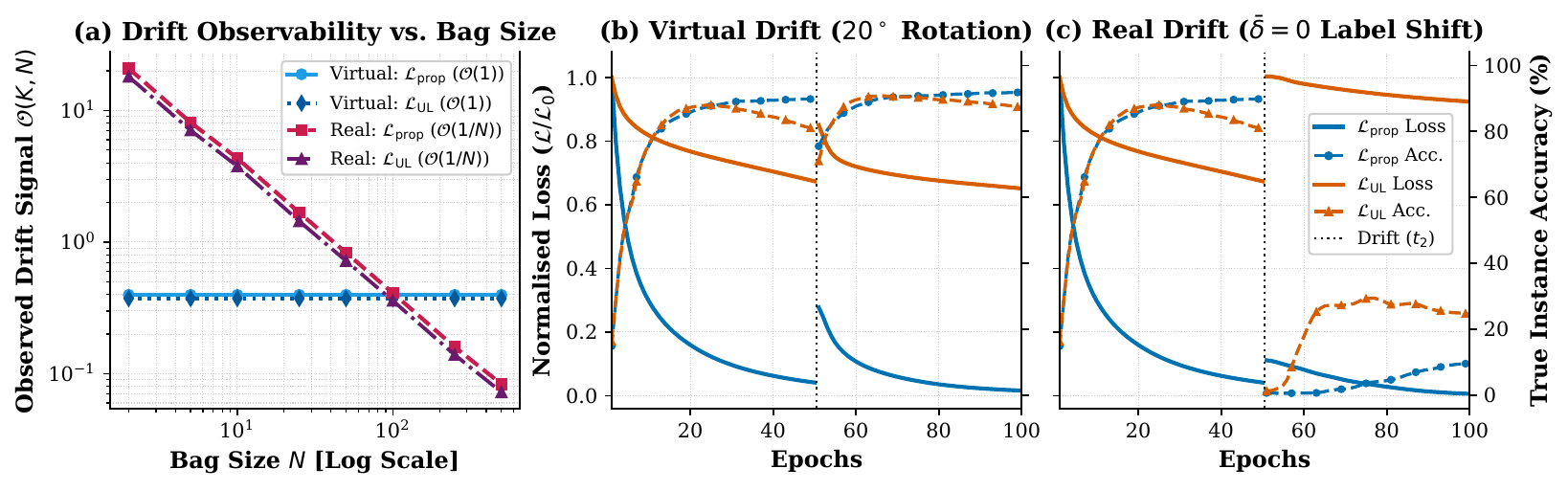}
    \caption{Empirical verification of Corollary~\ref{corr:observe} on bagged MNIST comparing Direct Proportion Matching ($\mathcal{L}_{\mathrm{prop}}$) and Surrogate Set Classification ($\mathcal{L}_{\mathrm{UL}}$). \textbf{(a)}~Isolating the pure virtual ($\bar{\delta} \neq \mathbf{0}, \Sigma_\delta = 0$) and pure real ($\bar{\delta} = \mathbf{0}, \Sigma_\delta \neq 0$) components across bag sizes %$N \in [2, 500]$ 
    confirms $\mathcal{O}(1)$ bag-size invariance versus $\mathcal{O}(1/N)$ epistemic masking for both losses (in practice, realistic covariate shifts also incur finite-sample variance $\Sigma_\delta \neq 0$, adding a $\mathcal{O}(1/N)$ transient at small $N$ that asymptotes to the same $\mathcal{O}(1)$ floor). \textbf{(b--c)}~Normalised observable loss ($\mathcal{L}/\mathcal{L}_0$, solid) versus true instance accuracy (dashed) across 25 bags of 100 instances with drift injected at epoch~50. VD ($20^\circ$ rotation) produces an observable loss jump enabling accuracy recovery, whilst RD causes both losses to decay smoothly while true accuracy severely collapses.}
    \label{fig:drift_combined}
\end{figure*}

In Figure \ref{fig:drift_combined} (a) we see the relationship between bag size $N$ and the signal from VD and RD, which is agnostic of which bag prior method we use. We see in Figure \ref{fig:drift_combined} (b) that when VD is introduced, the loss function jumps but then decreases as accuracy rises again. However in Figure \ref{fig:drift_combined} (c) we see that introducing RD does not cause the loss function to spike significantly and the accuracy completely flatlines. If the only available supervision signals are bag label proportions, model failure remains undetectable. %Note that there are some instances where weak supervision comes first followed later by instance level labels \cite{CLFraud}.

% \begin{remark}[$\mathcal{L}_{\text{UL}}$ overfitting]
%     Note that for $\mathcal{L}_{\text{UL}}$, instance accuracy peaks early ($\approx 65\%$ at epoch 15) before slightly decaying as training progresses on $t=1$, despite monotonic decrease in $\mathcal{L}_{\text{UL}}$. This reflects the known surrogate alignment gap in unregularised set classification on finite bag counts ($K=25$), where prolonged minimization can overfit to empirical bag-level partition artifacts \cite{lu2021binary, lu2022federatedlearningunlabeleddata, labelsfromlabelprop}. Importantly, this does not affect our drift analysis; $\mathcal{L}_{\text{UL}}$ still clearly differentiates between detectable VD (where loss spikes and recovers instance performance) and undetectable RD (where accuracy irreversibly collapses).
% \end{remark}

\subsection{Mitigating Virtual Drift via Continual Regularisation}
\label{subsec:virtualdriftmit}

To address adaptation to VD in LLP settings, we propose a general, loss-agnostic framework. Our framework extends \emph{any} base surrogate loss $\mathcal{L}_{\text{surr}}$ to a CL setting via temporal knowledge distillation \cite{hinton2015distillingknowledgeneuralnetwork} and a replay buffer \cite{replaybuffers}. 

Let $f_{\theta_t}: \mathcal{X} \rightarrow \mathbb{R}^C$ denote the neural network parameterised by $\theta_t$ at streaming time step $t$. At each epoch, the unified objective $\mathcal{L}_{\text{total}}$ optimises:
\begin{equation}
    \mathcal{L}_{\mathrm{total}} = \mathcal{L}_{\mathrm{surr}} + \lambda_{\mathrm{KD}} \mathcal{L}_{\mathrm{KD}} + \gamma_{\mathrm{rep}} \mathcal{L}_{\mathrm{replay}}
    \label{eq:total_loss}
\end{equation}
where $\lambda_{\mathrm{KD}} \ge 0$ and $\gamma_{\mathrm{rep}} \ge 0$ balance plasticity on newly introduced feature domains against historical representation stability. We also aim to prevent catastrophic forgetting under VD. To do this without access to historical instance labels, we consider temporal knowledge distillation \cite{hinton2015distillingknowledgeneuralnetwork} and replay buffers \cite{replaybuffers} as solutions. The terms in Equation \ref{eq:total_loss} are:

\emph{Base LLP Objective ($\mathcal{L}_{\text{surr}}$)}: %Given a dataset $D_t = \{B_{t,1}, \dots, B_{t,K}\}$ of $K$ unlabelled bags, where each bag $B_{t,k}$ contains $N$ instances with empirical class prior vector $\pi_{t,k} \in \Delta^{C-1}$, 
Practitioners can instantiate $\mathcal{L}_{\text{surr}}$ using either of the two dominant LLP paradigms highlighted in Section \ref{subsec:learningclassprior}.

\emph{Temporal Knowledge Distillation ($\mathcal{L}_{\text{KD}}$)}:
We freeze the optimal network checkpoint from the previous time step, $f_{\theta_{t-1}}$, as a teacher. For all streaming samples $x \in D_t$, we minimize the temperature-scaled distillation loss: 
%\begin{equation}
$\mathcal{L}_{\text{KD}} = \frac{\tau^2}{|D_t|} \sum_{x \in D_t} D_{\text{KL}}\left( \sigma\left(\frac{f_{\theta_{t-1}}(x)}{\tau}\right) \;\Big\|\; \sigma\left(\frac{f_{\theta_t}(x)}{\tau}\right) \right)$,
%\end{equation}
where $\tau > 0$ controls the smoothness of the softened teacher posterior. $\mathcal{L}_{\text{KD}}$ preserves historical geometric decision boundaries while allowing $\mathcal{L}_{\text{surr}}$ to adapt activations to shifted input domains.

\emph{Prior-Constrained Replay ($\mathcal{L}_{\text{replay}}$)}:
When a replay buffer of previous bags is available, we can use a small subset of unlabelled bags from previous tasks ($t' < t$) $\mathcal{M}_{\mathrm{buf}}$ alongside their historical class prior vectors $\pi_{t', k}$. During training on task $t$, replay mini-batches are drawn alongside current stream batches and optimized directly using the chosen surrogate loss:
% \begin{equation}
$\mathcal{L}_{\mathrm{replay}} = \mathcal{L}_{\mathrm{surr}}\left(\mathcal{M}_{\mathrm{buf}}, \{\pi_{t', k}\}\right)$. 
%     \label{eq:loss_replay}
% \end{equation}
This enforces backwards consistency without violating data privacy or requiring true instance-level annotations. %Both $\mathcal{L}_{\text{KD}}$ and $\mathcal{L}_{\mathrm{replay}}$ anchor a new model to previous instances, mitigating catastrophic forgetting in the face of VD.

% We evaluate this framework in Section \ref{subsec:virtual_drift_eval}.

\section{Geometry of Real Drift: Voronoi Partitioning \& Prior Transport}
\label{sec:voronoi}

Next we consider the case where there exists intra-bag correlation. This is common in practice, where bags might be from individual data sources (e.g. individual doctors bagging information from their specific cohort of patients \cite{MedicalSegmentation, VideoDetectLabelProp}). %In this instance, our ability to uncover drift increases but at the cost of stationary LLP model convergence.

\begin{corollary}[Breaking the $\mathcal{O}(1/N)$ Epistemic Barrier]
\label{cor:breaking_barrier}
For any positive intra-bag correlation ($\rho > 0$), in the asymptotic bag-size limit ($N \to \infty$):
%\begin{equation}
$\lim_{N \to \infty} \mathcal{O}_{\text{real}}(K,N) = K\rho \operatorname{Tr}(\Sigma_\delta) = \Theta(1).$
%\end{equation}
Hence, intra-bag correlation prevents destructive signal cancellation, rendering RD observable under arbitrarily large bags. The proof comes directly from  Eq. \eqref{eq:driftobs2} where $\rho > 0$.
\end{corollary}

\begin{remark}%[Anticorrelation and Accelerated Epistemic Masking ($\rho < 0$)]
\label{rem:anticorrelation}
While $\rho > 0$ rescues drift observability, negative intra-bag 
correlation ($\rho < 0$) accelerates epistemic masking beyond the $\mathcal{O}(1/N)$ 
demographic rate. From Equation \eqref{eq:driftobs2}, the drift signal vanishes completely whenever 
the bag size exceeds the critical threshold $N \ge 1 - 1/\rho$. In practice, this could occur 
in pipelines employing stratified anticlustering, deliberate cohort balancing, or adversarial 
perturbation schemes, where opposing local posterior shifts within the same bag mutually 
cancel out the aggregate prior divergence.
\end{remark}

\subsection{Ideal Partitioning via Voronoi Tessellation}
\label{sec:ideal_bags}

Given a pool of $M = KN$ %(where $K$ is the number of bags and $N$ is the number of instances per bag) 
incoming streaming instances $\mathcal{X}_M = \{x_1, \dots, x_M\}$, we formulate the problem of finding an optimal partition $\mathcal{P}^* = \{B_1, \dots, B_K\}$ with $|B_k| = N$ that maximises RD observability.

\begin{assumption}[Lipschitz Drift Continuity]
The pointwise drift vector mapping $\delta: \mathcal{X} \rightarrow \mathbb{R}^C$ is $L$-Lipschitz continuous with respect to the feature metric. That is, there exists some $L>0$ such that
$\|\delta(x_i) - \delta(x_j)\|_2 \le L \|x_i - x_j\|_2, \quad \forall x_i, x_j \in \mathcal{X}$.
\label{ass:lipschitz}
\end{assumption}

This assumption states that the pointwise posterior shift $\delta(x) = P_{t+1}(Y \mid x) - P_t(Y \mid x)$ varies smoothly over feature space $\mathcal{X}$. This is standard in non-parametric classification and domain adaptation theory, where class-posterior surfaces are commonly assumed to satisfy an $L$-Lipschitz regularity condition \cite{tsybakov2004optimal}. % audibert2007fast, cortes2019adaptation}. 
%Under this assumption, we consider the ideal bagging process to unmask RD signals in an LLP setting.

\begin{restatable}[Voronoi Optimality for Drift Sensitivity]{theorem}{voronoi}
\label{thm:voronoi}
Under Assumption~\ref{ass:lipschitz}, for any equal-sized bag partition $\mathcal{P} = \{B_1, \dots, B_K\}$ with $|B_k| = N$, the observable RD signal satisfies the tight worst-case lower bound:
\begin{equation}
\label{eq:voronoi_lower_bound}
\mathcal{O}_{\mathrm{real}}(K, N) \ge K \operatorname{Tr}(\Sigma_\delta) - \frac{L^2}{2N^2} \sum_{k=1}^K \sum_{i, j \in B_k} \|x_i - x_j\|_2^2 = K \operatorname{Tr}(\Sigma_\delta) - \frac{L^2}{N} \operatorname{WCSS}(\mathcal{P}).
\end{equation}
Consequently, maximising RD observability is equivalent to solving the balanced minimum Within-Cluster Sum of Squares (WCSS) clustering problem:
%\begin{equation}
$\max_{\mathcal{P}} \inf_{\delta \in \operatorname{Lip}(L)} \mathcal{O}_{\mathrm{real}}(K, N; \mathcal{P}, \delta) \iff \min_{\{B_k\}_{k=1}^K} \operatorname{WCSS}(\mathcal{P}),$
%\end{equation}
whose unconstrained continuous relaxation yields a Voronoi tessellation.
\end{restatable}

\begin{proof}[Sketch Proof:]
Expanding pairwise differences inside each bag yields $\mathcal{O}_{\mathrm{real}}(K,N) = K\operatorname{Tr}(\Sigma_\delta) - \frac{1}{2N^2}\sum_{k=1}^K \sum_{i,j \in B_k}\|\delta(x_i)-\delta(x_j)\|_2^2$. Applying Assumption~\ref{ass:lipschitz} bounds the dispersion term by $\frac{L^2}{N}\operatorname{WCSS}(\mathcal{P})$, with equality attained uniformly across all pairs by any centered linear isometric drift field $\delta(x) = L U (x - \bar{x})$ with $U^\top U = I$. Full proof in Appendix~\ref{app:proofvoronoi}.
\end{proof}

\begin{figure*}[t]
    \centering
    \includegraphics[width=0.8\linewidth]{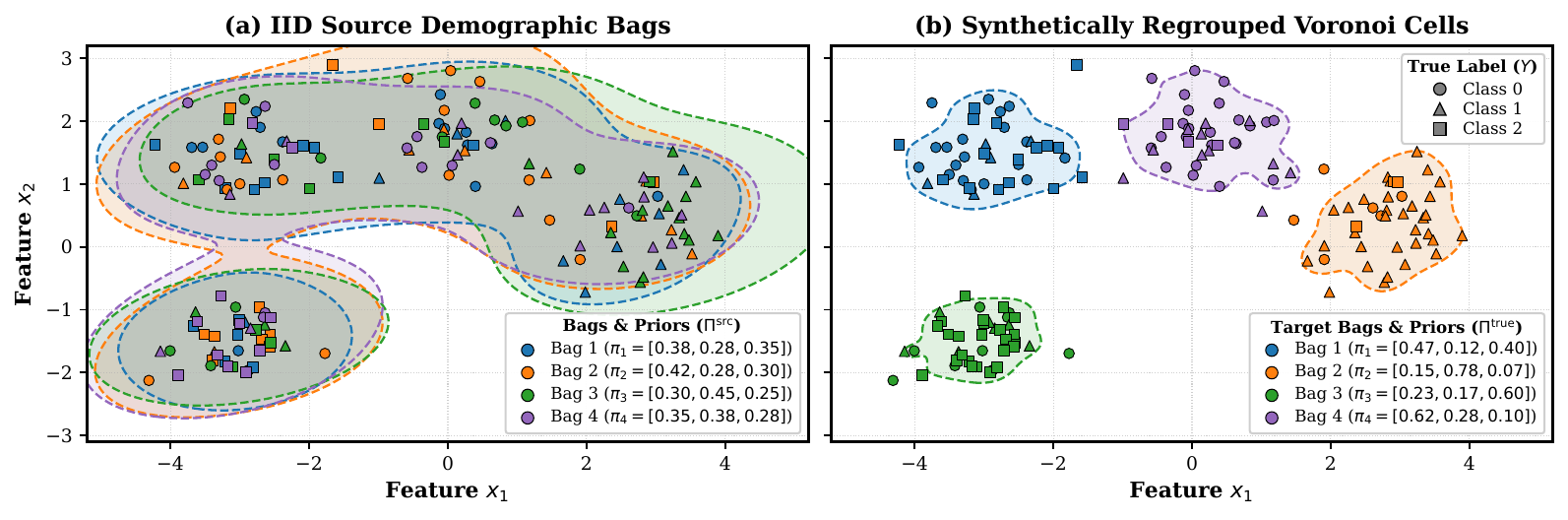}
    \caption{\textbf{Synthetic Regrouping from IID to Voronoi Partitions.} \textbf{(a)}~Source stream partitioned into IID demographic bags sampled uniformly across feature space, sharing roughly balanced class priors ($\boldsymbol{\pi}_k^{\mathrm{src}} \approx [0.36, 0.34, 0.29]$). \textbf{(b)}~Synthetic regrouping into $J=4$ spatial Voronoi cells via $k$-means  to maximise RD observability. Because points were grouped by features $X$, estimating target priors via Naive Bayes transport incurs an irreducible baseline transport discrepancy of $\overline{\mathcal{D}}(\mathcal{P}) = \frac{1}{J}\sum_{j=1}^J \|\mathbf{e}_j\|_2^2 = 0.1419 > 0$, directly motivating noise-floor filtering prior to active query allocation.}
    \label{fig:synthetic_regrouping}
\end{figure*}

To maximise RD observability one can perform k-means  on the instances and then have each cluster be a bag. %, which could be preceded by dimensionality reduction to well approximate the WCSS objective \cite{ding2004k}. %, drineas2004clustering, boutsidis2015randomized, cohen2015dimensionality, dhillon2001concept}.
Instances could be \textit{synthetically regrouped} this way and  new label proportions for each group could be requested, which can be expensive. So we consider the problem of estimating the new bag priors given the old bag priors and the proportion of instances from each old bag now in each new bag, as seen in Figure \ref{fig:synthetic_regrouping}.

% \begin{remark}
%     To avoid confounding terminology we refer to the process of taking bagged instances with label proportions, imagining new bags and estimating what those new bag priors would be as \textit{Synthetically Regrouping} instances. 
% \end{remark}

% \subsection{Estimating New Bag Priors after Synthetic Regrouping}
% \label{sec:newbagestimate}
% Let instance-label pairs $(X, Y)$ reside on domain $\mathcal{X} \times \{1, \dots, C\}$. Suppose we observe an initial partition of $M$ samples into $K$ source demographic cohorts $\mathcal{B}^{\mathrm{src}} = \{B_1^{\mathrm{src}}, \dots, B_K^{\mathrm{src}}\}$, where each cohort has  known class proportions:
% %\begin{equation}
% $\boldsymbol{\pi}_k^{\mathrm{src}} := P(Y \mid B_k^{\mathrm{src}}) = \left[ P(Y=1 \mid B_k^{\mathrm{src}}), \dots, P(Y=C \mid B_k^{\mathrm{src}}) \right]^\top \in \Delta^{C-1}.$
% %\end{equation}
% The full unlabelled pool $\mathcal{X}_M = \bigcup_{k=1}^K B_k^{\mathrm{src}}$ is restructured into $J$ target Voronoi cells $\mathcal{P} = \{V_1, \dots, V_J\}$ via an unsupervised clustering mapping $\psi: \mathcal{X} \to \{1, \dots, J\}$.

\subsection{Estimating New Bag Priors after Synthetic Regrouping}
\label{sec:newbagestimate}
Following the setting of Section~\ref{subsec:learningclassprior}, suppose we observe $K$ source demographic cohorts $\mathcal{B}^{\mathrm{src}} = \{B_1^{\mathrm{src}}, \dots, B_K^{\mathrm{src}}\}$ with known class priors $\boldsymbol{\pi}_k^{\mathrm{src}} := P(Y \mid B_k^{\mathrm{src}}) \in \Delta^{C-1}$, and restructure their pooled unlabelled instances $\mathcal{X}_M = \bigcup_{k=1}^K B_k^{\mathrm{src}}$ into $J$ target Voronoi cells $\mathcal{P} = \{V_1, \dots, V_J\}$ via an unsupervised clustering map $\psi: \mathcal{X} \to \{1, \dots, J\}$.

The objective is to deduce the \emph{true target cell priors}:
%\begin{equation}   
$\boldsymbol{\pi}_j^{\mathrm{true}} := P(Y \mid V_j) = \int_{\mathcal{X}} P(Y \mid X=x) \, dP(x \mid V_j)$.
%\end{equation}
Let $w_{j,k} := P(B_k^{\mathrm{src}} \mid V_j)$ denote the empirical mixing proportion of points in target cell $V_j$ that originated from source cohort $B_k^{\mathrm{src}}$:
%\begin{equation}
    $w_{j,k} = \frac{|V_j \cap B_k^{\mathrm{src}}|}{|V_j|}$, such that $sum_{k=1}^K w_{j,k} = 1$.
%\end{equation}
By the Law of Total Probability, the conditional class proportion in $V_j$ expands as:
\begin{equation}
    P(Y \mid V_j) = \sum_{k=1}^K P(B_k^{\mathrm{src}} \mid V_j) \, P(Y \mid V_j, B_k^{\mathrm{src}}) = \sum_{k=1}^K w_{j,k} \, P(Y \mid V_j \cap B_k^{\mathrm{src}}).
    \label{eq:total_prob}
\end{equation}

\vspace{-2em}
\begin{definition}[Naive Bayes Transport Estimator]
\label{def:naive_bayes}
The Naive Bayes estimator assumes %conditional independence assumption 
that an instance's true label is independent of its destination cluster given its source bag ($Y \perp \psi(X) \mid B_k^{\mathrm{src}}$), approximating $P(Y \mid V_j \cap B_k^{\mathrm{src}}) \approx P(Y \mid B_k^{\mathrm{src}}) = \boldsymbol{\pi}_k^{\mathrm{src}}$:
\begin{equation}
    \hat{\boldsymbol{\pi}}_j^{\mathrm{Bayes}} := \sum_{k=1}^K w_{j,k} \boldsymbol{\pi}_k^{\mathrm{src}}.
    \label{eq:naive_bayes}
\end{equation}
\end{definition}

\vspace{-2em}
\begin{restatable}[Exact Transport Divergence]{lemma}{transport}
\label{lem:transportdiv}
The bias vector $\mathbf{e}_j = \boldsymbol{\pi}_j^{\mathrm{true}} - \hat{\boldsymbol{\pi}}_j^{\mathrm{Bayes}}$ of the Naive Bayes estimator satisfies %:
%\begin{equation}
    $\mathbf{e}_j = \sum_{k=1}^K w_{j,k} \, \boldsymbol{\pi}_k^{\mathrm{src}} \odot \boldsymbol{d}_{j,k}$,
%\end{equation}
where $\odot$ is the Hadamard (element-wise) product, and the discrepancy vector $\boldsymbol{d}_{j,k} \in \mathbb{R}^C$ is
%\begin{equation}
    $d_{j,k}(c) := \frac{P(V_j \mid Y=c, B_k^{\mathrm{src}})}{P(V_j \mid B_k^{\mathrm{src}})} - 1$.
%\end{equation}
\end{restatable}

\begin{remark}
\label{rem:transport_unbiased}
The estimator is unbiased ($\mathbf{e}_j = \mathbf{0}$) if and only if assignment to cluster $V_j$ provides zero mutual information about label $Y$ within cohort $B_k^{\mathrm{src}}$. However, spatial clustering of points by features $X$ induces strong statistical dependence with $Y$ whenever $X$ is predictive. Proof in Appendix~\ref{app:prooftransport}. Note the average squared bias is  strictly positive.%bounded away from $0$.
\end{remark}

\vspace{-2em}
\begin{restatable}[Prior Transport Discrepancy Lower Bound]{lemma}{transportlowerbound}
\label{lem:transportbound}
Let $\hat{\boldsymbol{\pi}}_j^{\mathrm{Bayes}} = \sum_{k=1}^K w_{j,k}\boldsymbol{\pi}_k^{\mathrm{src}}$ be the Naive Bayes transport prior and $\mathbf{e}_j = \boldsymbol{\pi}_j^{\mathrm{true}} - \hat{\boldsymbol{\pi}}_j^{\mathrm{Bayes}}$, with average squared transport bias $\overline{\mathcal{D}}(\mathcal{P}) = \frac{1}{J}\sum_{j=1}^J \|\mathbf{e}_j\|_2^2$.
\begin{enumerate}
    \item \textbf{Homogeneous IID source cohorts:} If all source cohorts share the global class prior ($\boldsymbol{\pi}_k^{\mathrm{src}} = P(Y)$ for all $k \in [K]$), then for any spatial partition $\mathcal{P} = \{V_1, \dots, V_J\}$:
    \begin{equation}
    \label{eq:transport_exact_iid}
    \overline{\mathcal{D}}(\mathcal{P}) = \frac{1}{J} \sum_{j=1}^J \sum_{c=1}^C P(Y = c)^2 \left( \frac{P(V_j \mid Y = c)}{P(V_j)} - 1 \right)^2,
    \end{equation}
    which is strictly positive whenever the partition carries non-zero mutual information with $Y$ ($I(V; Y) > 0$).
    \item \textbf{General heterogeneous cohorts:} For arbitrary source cohort priors $\{\boldsymbol{\pi}_k^{\mathrm{src}}\}_{k=1}^K$, the discrepancy is bounded below by the squared Euclidean distance from each true cell prior to the convex hull of source priors:
    \begin{equation}
    \label{eq:transport_convhull}
    \overline{\mathcal{D}}(\mathcal{P}) \ge \frac{1}{J} \sum_{j=1}^J \inf_{\mathbf{q} \in \operatorname{conv}(\{\boldsymbol{\pi}_k^{\mathrm{src}}\}_{k=1}^K)} \|\boldsymbol{\pi}_j^{\mathrm{true}} - \mathbf{q}\|_2^2.
    \end{equation}
    If no source cohort is class-pure ($\max_{k,c}\pi_k^{\mathrm{src}}(c) \le 1 - \eta$ for some $\eta > 0$) and $P(Y \mid X)$ is continuous with deterministic regions, then $\overline{\mathcal{D}}(\mathcal{P}) \ge \eta^2 > 0$ as $\operatorname{WCSS}(\mathcal{P}) \to 0$.
\end{enumerate}
\end{restatable}

Full proof in Appendix \ref{app:transportlower}. When attempting to detect drift, we cannot rely on a positive RD signal as perfect evidence of drift.

\subsection{Structured Bags Do Not Give Enough Information to Learn from Label Proportions}

While Theorem~\ref{thm:voronoi} shows that compact Voronoi partitions circumvent Corollary~\ref{corr:observe}'s $\mathcal{O}(1/N)$ barrier, spatial grouping violates the conditional independence assumption ($X \perp Z \mid Y$) underpinning LLP identifiability~\cite{NIPS2014_LabelProp,labelsfromlabelprop}. We formalise this failure mode across all LLP paradigms via pointwise operator degeneracy, universal risk decoupling, and the resulting Observability--Identifiability Trade-Off.

\subsubsection{Pointwise Operator Degeneracy under Spatial Partitioning}
\label{sec:operator_degeneracy}

Omitting the time index $t$ for clarity, let $p_k(x) := p(x \mid Z = k)$ denote the feature mixture density within bag $k \in [K]$ and $p^{(c)}(x) := p(x \mid Y = c)$ the global class-conditional density for $c \in [C]$. Writing $p_{\mathcal{B}}(x) := [p_1(x), \dots, p_K(x)]^\top \in \mathbb{R}^K$ and $p_{\mathcal{Y}}(x) := [p^{(1)}(x), \dots, p^{(C)}(x)]^\top \in \mathbb{R}^C$, any LLP method seeks to recover $p_{\mathcal{Y}}(x)$ (or $P(Y \mid X = x)$) from $p_{\mathcal{B}}(x)$ and $\Pi$. Under spatial partitions such as Voronoi cells, the demographic independence condition $p(x \mid Y = c, Z = k) = p(x \mid Y = c)$ is explicitly broken.

\begin{restatable}[Pointwise Mixture Coupling Operator]{lemma}{pointwiseop}
\label{lemma:pointwiseop}
For any bag partition $Z \in \{1, \dots, K\}$, the bag mixture densities expand as:
\begin{equation}
\label{eq:mixture_expansion}
p_k(x) = \sum_{c=1}^{C} \Pi_{k,c} \, p(x \mid Y = c, Z = k).
\end{equation}
Defining the pointwise density-ratio transformation matrix $T(x) \in \mathbb{R}^{K \times C}$ with entries:
\begin{equation}
\label{eq:pointwise_T_def}
T_{k,c}(x) := \Pi_{k,c} \frac{p(x \mid Y = c, Z = k)}{p(x \mid Y = c)},
\end{equation}
the observed bag mixtures and latent class-conditional densities satisfy the pointwise linear coupling:
%\begin{equation}
%\label{eq:pointwise_coupling}
$p_{\mathcal{B}}(x) = T(x) p_{\mathcal{Y}}(x).$
%\end{equation}
\end{restatable}

Proof in Appendix~\ref{app:proof_pointwiseop}. From Lemma~\ref{lemma:pointwiseop}, recovering latent class structure from bag observations at any point $x \in \mathcal{X}$ requires inverting or constraining the local linear operator $T(x)$. Under Voronoi partitioning, however, $T(x)$ collapses everywhere.

\begin{restatable}[Degeneracy of the Pointwise Operator under Voronoi Bags]{theorem}{degeneracy}
\label{thm:degeneracy}
Suppose instances are partitioned into Voronoi bags $B_k = \{x \in \mathcal{X} : \|x - \mu_k\|_2 \le \|x - \mu_j\|_2, \; \forall j\}$. Then:
\begin{enumerate}
    \item If the class-conditional distributions $p(x \mid Y = c)$ are supported across $\mathcal{X}$, then for any interior point $x \in \operatorname{int}(B_k)$, all off-bag rows vanish: $T_{j,c}(x) = 0$ for all $j \neq k$ and all $c \in \{1, \dots, C\}$.
    \item For almost every $x \in \mathcal{X}$, $\operatorname{rank}(T(x)) \le 1$.
    \item Consequently, for $C \ge 2$, the minimum singular value of the pointwise transformation matrix vanishes almost everywhere: $\sigma_{\min}(T(x)) = 0$ a.e.\ on $\mathcal{X}$, even when the global aggregate proportion matrix $\Pi$ is full-rank and well-conditioned ($\sigma_{\min}(\Pi) > 0$).
\end{enumerate}
\end{restatable}

Because distinct Voronoi cells have disjoint interiors, any interior point $x \in \operatorname{int}(B_k)$ has zero conditional density in every other bag ($p(x \mid Y=c, Z=j) = 0$ for $j \neq k$), zeroing out all rows of $T(x)$ except row $k$ and forcing $\operatorname{rank}(T(x)) \le 1 < C$. Since Voronoi boundary hyperplanes have Lebesgue measure zero, $\sigma_{\min}(T(x)) = 0$ almost everywhere regardless of $\mathbf{\Pi}$. Full proof in  Appendix~\ref{app:proof_degeneracy}.

\begin{remark}[Local Singularity vs.\ Global Invertibility]
\label{rem:local_vs_global}
In transition-based formulations \cite{lu2018minimal, lu2021binary} and proportion-matching frameworks \cite{dulacarnold2019labelproportion}, identifiability relies on $\Pi$ being globally full-rank because $T(x) \equiv \Pi$ whenever $X \perp Z \mid Y$. Under spatial bagging, however, the coupling operator $T(x)$ between class posteriors and bag posteriors has a $(C - 1)$-dimensional null space at almost every point $x \in \mathcal{X}$. Inverting $\Pi$ algebraically or matching bag-level moments globally cannot invert $T(x)$ geometrically within the interior of any cell.
\end{remark}

\subsubsection{Mutual Information Collapse and Universal Risk Decoupling}
\label{sec:risk_decoupling}

The pointwise degeneracy of Theorem~\ref{thm:degeneracy} induces an information-theoretic lower bound on classification risk for \textit{any} valid LLP objective $\mathcal{L}_{\text{surr}}$, including both direct proportion matching ($\mathcal{L}_{\text{prop}}$)~\cite{dulacarnold2019labelproportion} and surrogate set classification ($\mathcal{L}_{\text{UL}}$)~\cite{lu2021binary, lu2022federatedlearningunlabeleddata}. Let $f: \mathcal{X} \to \Delta^{C-1}$ denote the learner's predicted class-posterior mapping, and let $\mathcal{R}^* = \inf_g P(g(X) \neq Y)$ denote the Bayes instance classification error for selector $g: \mathcal{X} \to \mathcal{Y}$.

\begin{restatable}[Entropy Limit of Clustering]{lemma}{entropylimit}
\label{lemma:entropylimit}
Let $\mathcal{P} = \{V_1, \dots, V_K\}$ be the bag partition produced by minimising the WCSS:
%\begin{equation}
%\label{eq:WCSS_main}
$\operatorname{WCSS}(\mathcal{P}) = \sum_{k=1}^{K} \sum_{x_i \in V_k} \|x_i - \mu_k\|_2^2.$
%\end{equation}
Let $D = \max_k \sup_{u, v \in V_k} \|u - v\|_2$ denote the maximum cell diameter. As $K \to \infty$ or $\operatorname{WCSS}(\mathcal{P}) \to 0$ for continuous distributions, the conditional entropy vanishes ($H(Z \mid X) \to 0$), which implies:
%\begin{equation}
%\label{eq:mi_limit}
$I(X; Z) = H(Z) - H(Z \mid X) \to H(Z).$
%\end{equation}
Furthermore, for any deterministic partition map $\psi: \mathcal{X} \to \{1, \dots, K\}$, we have $H(Z \mid X) = 0$ identically.
\end{restatable}

Full proof is provided in Appendix~\ref{app:proof_entropylimit}. Because $Z = \psi(X)$ is a deterministic function of $X$, Lemma~\ref{lemma:entropylimit} implies that all information in $Z$ comes purely from spatial location in $\mathcal{X}$. Consequently, any bag-level objective can be minimised trivially by memorising cluster identity without learning intra-cluster class boundaries.

\begin{restatable}[Universal Risk Decoupling and Excess Risk Lower Bound]{theorem}{riskdecoupling}
\label{thm:riskdecoupling}
Let bags be defined by a deterministic spatial partition $Z = \psi(X)$, and let $\mathcal{R}_{\text{surr}}$ denote the population risk of any consistent bag-level LLP objective (such as $\mathcal{L}_{\text{prop}}$ or $\mathcal{L}_{\text{UL}}$). Then:
\begin{enumerate}
    \item \textbf{Trivial Surrogate Optimality:} Both objectives admit unconstrained global minima ($\inf_f \mathcal{L}_{\text{prop}}(f) = 0$ via $f^*(x) = \sum_{k=1}^K \boldsymbol{\pi}_k \mathbb{I}(x \in V_k)$, and $\inf_{P(Z \mid X)} \mathcal{R}_{\text{UL}} = H(Z \mid X) = 0$ via $P^*(Z=k \mid x) = \mathbb{I}(x \in V_k)$) that are piecewise constant within each cell $V_k$ and encode no intra-cell decision boundary.
    \item \textbf{Instance Error Lower Bound:} For any classifier $g: \mathcal{X} \to \mathcal{Y}$ measurable with respect to the partition $\sigma$-algebra $\sigma(Z)$, the instance classification error $\mathcal{R}(g) = P(g(X) \neq Y)$ satisfies:
    %\begin{equation}
    %\label{eq:fano_lower_bound}
    $\mathcal{R}(g) \ge \mathbb{E}_{Z}\left[ 1 - \max_{c \in \mathcal{Y}} P(Y = c \mid Z) \right], \qquad H(Y \mid Z) \le h_2(\mathcal{R}(g)) + \mathcal{R}(g)\log(C - 1),$
    %\end{equation}
    where $h_2(\cdot)$ is the binary entropy function. In particular, $\mathcal{R}(g) > 0$ whenever $H(Y \mid Z) > 0$, with $\mathcal{R}(g) \ge \frac{H(Y \mid Z) - \log 2}{\log C}$ whenever $H(Y \mid Z) > \log 2$.
    \item \textbf{Excess Risk and Supervisory Information Loss:} Let $\mathcal{R}^* = \mathbb{E}_X[1 - \max_c P(Y=c \mid X)]$ be the Bayes optimal instance risk. The excess risk $\epsilon(g) = \mathcal{R}(g) - \mathcal{R}^*$ and the discarded intra-bag supervisory information $I(X; Y \mid Z)$ satisfy:
    \begin{align}
    \label{eq:excess_risk_exact}
    \epsilon(g) &\ge \mathbb{E}_X\left[\max_{c \in \mathcal{Y}} P(Y = c \mid X)\right] - \mathbb{E}_Z\left[\max_{c \in \mathcal{Y}} P(Y = c \mid Z)\right] \ge 0, \\
    \label{eq:excess_risk_mi}
    I(X; Y \mid Z) &= H(Y \mid Z) - H(Y \mid X) = I(X; Y) - I(X; Z) + I(X; Z \mid Y) \ge 0,
    \end{align}
    with strict inequality $\epsilon(g) > 0$ whenever any positive-measure cell $V_k$ straddles the true Bayes decision boundary.
\end{enumerate}
\end{restatable}

The supervision available for classifying $Y$ through $Z$ is $I(Y; Z) = I(X; Z) - I(X; Z \mid Y)$. As $I(X; Z) \to H(Z)$ and $I(X; Z \mid Y)$ remains large due to feature clustering within classes, the gap between the trivial surrogate minimum and the true classification boundary expands strictly with $I(X; Z \mid Y)$. Full proof in Appendix~\ref{app:proof_riskdecoupling}. 

% \subsubsection{The Observability Identifiability Trade-Off}
% \label{subsec:final_tradeoff}

We now unify our results on drift observability (Theorems~\ref{thm:generalized_observability} and~\ref{thm:voronoi}), prior transport bias (Lemmas~\ref{lem:transportdiv} and~\ref{lem:transportbound}), and LLP non-identifiability (Theorems~\ref{thm:degeneracy} and~\ref{thm:riskdecoupling}). %Together, Equation~\eqref{eq:driftobs2} and Theorem~\ref{thm:voronoi} show that real-drift observability $\mathcal{O}_{\mathrm{real}}(K, N)$ increases with the intra-bag drift correlation ratio $\rho$ and is bounded below in the worst case by a decreasing linear function of $\operatorname{WCSS}(\mathcal{P})$. %: making partitions more spatially compact ($\operatorname{WCSS}(\mathcal{P}) \to 0$) raises $\rho$ and lifts worst-case sensitivity from $\mathcal{O}(1/N)$ to $\Theta(1)$, but simultaneously inflates the prior transport discrepancy $\overline{\mathcal{D}}(\mathcal{P})$ and induces pointwise operator degeneracy.

\begin{restatable}[Observability--Identifiability Trade-Off in LLP]{theorem}{tradeoff}
\label{thm:tradeoff}
Let $\{\mathcal{P}_\nu\}_{\nu \in [0, 1]}$ be any family of $K$-bag partitions of size $N$ ordered monotonically by spatial compactness (non-increasing $\operatorname{WCSS}(\mathcal{P}_\nu)$ and non-decreasing $\overline{\mathcal{D}}(\mathcal{P}_\nu)$) from IID demographic bags ($\nu = 0$) to compact Voronoi partitions ($\nu = 1$), on a task with informative features ($I(X; Y) > 0$). Defining the worst-case Lipschitz drift observability $\mathcal{O}_{\mathrm{real}}^{\mathrm{wc}}(\mathcal{P}_\nu) := \inf_{\delta \in \operatorname{Lip}(L)} \mathcal{O}_{\mathrm{real}}(K, N; \mathcal{P}_\nu, \delta)$, there exists a monotonically decreasing function $\Phi: \mathbb{R}_+ \to \mathbb{R}_+$ such that along $\{\mathcal{P}_\nu\}$:
%\begin{equation}
%\label{eq:tradeoff_bound}
$\mathcal{O}_{\mathrm{real}}^{\mathrm{wc}}(\mathcal{P}_\nu) \le \Phi\left( \frac{1}{\overline{\mathcal{D}}(\mathcal{P}_\nu)} \right).$
%\end{equation}
More generally, any LLP system operating on data streams with label proportions is governed by two mutually exclusive asymptotic regimes:
\begin{enumerate}
    \item \textbf{Maximum Drift Observability  ($\operatorname{WCSS}(\mathcal{P}) \to 0$):} Compact Voronoi partitions maximise the worst-case RD guarantee ($\mathcal{O}_{\mathrm{real}}(K, N) = \Theta(1)$ by Theorem~\ref{thm:voronoi} and Corollary~\ref{cor:breaking_barrier}), but force strictly positive prior transport bias ($\overline{\mathcal{D}}(\mathcal{P}) \ge d_{\min} > 0$ by Lemma~\ref{lem:transportbound}), pointwise operator singularity ($\sigma_{\min}(T(x)) = 0$ a.e.\ by Theorem~\ref{thm:degeneracy}), and an irreducible excess classification risk ($\epsilon(g) > 0$ whenever cells cross the Bayes boundary, by Theorem~\ref{thm:riskdecoupling}) across both $\mathcal{L}_{\mathrm{prop}}$ and $\mathcal{L}_{\mathrm{UL}}$.
    \item \textbf{Maximum LLP Identifiability  ($\overline{\mathcal{D}}(\mathcal{P}) \to 0$):} Conditionally independent demographic partitions ($X \perp Z \mid Y$) restore full pointwise operator rank ($T(x) \equiv \Pi$ by Lemma~\ref{lemma:pointwiseop}) and eliminate spatial information loss ($I(X; Z \mid Y) = 0$), but force intra-bag drift correlation $\rho = 0$, collapsing RD observability to $\mathcal{O}_{\mathrm{real}}(K, N) = \mathcal{O}(N^{-1})$ (Corollary~\ref{corr:observe}).
\end{enumerate}
\end{restatable}

Along any sequence of partitions ordered by non-increasing $\operatorname{WCSS}(\mathcal{P}_\nu)$ and non-decreasing transport bias $\overline{\mathcal{D}}(\mathcal{P}_\nu)$, Theorem~\ref{thm:voronoi}'s worst-case observability lower bound is non-decreasing while $1/\overline{\mathcal{D}}(\mathcal{P}_\nu)$ is non-increasing, defining a decreasing trade-off envelope $\Phi$. Conversely, driving $\overline{\mathcal{D}}(\mathcal{P}) \to 0$ restores $X \perp Z \mid Y$ and full operator rank $T(x) \equiv \mathbf{\Pi}$, but eliminates intra-bag drift correlation ($\Gamma_k = 0 \Rightarrow \rho = 0$), collapsing RD observability back to $\mathcal{O}(N^{-1})$. Full proof in Appendix~\ref{app:proof_tradeoff}. %RD presents a fundamental epistemic barrier for LLP. Any bag structure that maximises drift observability necessarily minimises LLP identifiability and vice versa. 

\subsection{Proposed Solution: Active Adaptation via Discrepancy-Guided Spatial Medoids}
\label{sec:active_methodology}
\label{subsec:active_pipeline}

We resolve this dilemma by decoupling detection from learning: we use \emph{synthetic regrouping} into Voronoi partitions strictly as an unsupervised \emph{diagnostic sensor} to direct a minimal active annotation budget $B$, while retaining the original demographic bags for weak supervision.

\textbf{1. Spatial Tessellation and Discrepancy Sensing.}
Incoming unlabelled instances $\mathcal{X}_t$ from $K$ demographic cohorts $\{B_{t,1}, \dots, B_{t,K}\}$ are synthetically regrouped into $J$ compact Voronoi cells $\mathcal{P} = \{V_1, \dots, V_J\}$ via $k$-means clustering on feature representations (throughout, unsubscripted $B$ denotes the active annotation budget). %, whereas subscripted $B_{t,k}$ denotes demographic bag $k$). 
For each cell $V_j$, we compute the localised discrepancy vector $\Delta_j \in \mathbb{R}^C$:
\begin{equation}
    \Delta_j := \hat{\boldsymbol{\pi}}_{t,j} - \hat{\boldsymbol{\pi}}_j^{\mathrm{Bayes}}, \quad \text{where} \quad \hat{\boldsymbol{\pi}}_{t,j} = \frac{1}{|V_j|} \sum_{x \in V_j} \sigma(f_{\theta_{t-1}}(x)), \quad \hat{\boldsymbol{\pi}}_j^{\mathrm{Bayes}} = \sum_{k=1}^K w_{j,k} \boldsymbol{\pi}_{t,k}^{\mathrm{src}},
    \label{eq:delta_v_metric}
\end{equation}
with demographic mixing weights $w_{j,k} = |V_j \cap B_{t,k}| / |V_j|$.

Note that even under symmetric RD ($\bar{\delta} = \mathbf{0}$), heterogeneous source cohort priors ($\boldsymbol{\pi}_{t,k}^{\mathrm{src}} \sim \mathrm{Dir}(\alpha)$) ensure that swapping labels between classes $(c_a \leftrightarrow c_b)$ shifts the cohort membership of instances inside the affected Voronoi cells $V_j$, altering the mixing weights $w_{j,k}$ and exposing a localised discrepancy $\Delta_j \neq \mathbf{0}$.

\textbf{2. Mitigating Spatial Transport Bias via Filtering.}
By Lemma~\ref{lem:transportbound}, feature clustering induces an irreducible transport bias $\|\mathbf{e}_j\|_2 > 0$, causing undrifted cells to report non-zero raw discrepancy. Allocating cell quotas via raw softmax weights $p_j \propto \exp(\|\Delta_j\|_2^2 / \sigma_\Delta)$ with adaptive temperature $\sigma_\Delta = \operatorname{std}(\{\|\Delta_j\|_2^2\}) + 10^{-6}$ (\emph{Bagged Medoids Naive}, BM-N) therefore leaks label budget into stationary classes. To suppress this noise floor, we introduce three filtering rules:
(i)~\emph{Bagged Medoids Threshold} (BM-T), which applies softmax allocation strictly to cells exceeding the robust noise floor $\tau_{\mathrm{MAD}} = \operatorname{median}_j(\|\Delta_j\|_2^2) + \operatorname{MAD}(\|\Delta_j\|_2^2)$;
(ii)~\emph{Bagged Medoids Ranked} (BM-R), which allocates quotas proportionally to $\|\Delta_j\|_2^2$ across only the top $\lceil 0.2 J \rceil$ highest-discrepancy cells; and
(iii)~\emph{Bagged Medoids Threshold + Ranked} (BM-TR), which allocates quotas proportionally to the excess signal $s_j = \max(0, \|\Delta_j\|_2^2 - \tau_{\mathrm{MAD}})$ across at most the top $\lceil 0.2 J \rceil$ surviving cells. All four strategies convert cell weights into exact integer quotas $\sum_{j=1}^J b_j = B$ via deterministic largest-remainder proportional allocation respecting per-cell capacities.

\textbf{3. Medoid Prototype Extraction and Unified Objective.}
Within each cell $V_j$ assigned quota $b_j > 0$, we extract spaced-out empirical prototypes: when $b_j = 1$, we query the instance nearest the cell centroid $\mu_j$; when $b_j > 1$, we sub-cluster $V_j$ into $b_j$ sub-cells via $k$-means and query the instance nearest each sub-centroid to cover the cell core without redundant boundary points. Queried exemplars $\mathcal{D}_{\mathrm{proto}}$ augment our unified continual objective:
%\textbf{2. Mitigating Spatial Transport Bias via Filtering.}
%By Lemma~\ref{lem:transportbound}, feature clustering induces an irreducible transport bias $\|\mathbf{e}_j\|_2 > 0$, causing un-drifted cells to report non-zero raw discrepancy. Allocating queries via raw softmax over $\|\Delta_j\|_2^2$ (\textit{Bagged Medoids Naive}, \textbf{BM-N}) therefore leaks label budget into stationary classes. To suppress this noise floor, we introduce three filtering rules (formalised in Appendix~\ref{app:query_strategies_formal}): (i)~\textit{Bagged Medoids Threshold} (\textbf{BM-T}), which subtracts the robust median--MAD noise floor $\tau_{\mathrm{MAD}} = \mathrm{median}_j(\|\Delta_j\|_2^2) + \mathrm{MAD}(\|\Delta_j\|_2^2)$ to isolate excess signal $s_j = \max(0, \|\Delta_j\|_2^2 - \tau_{\mathrm{MAD}})$; (ii)~\textit{Bagged Medoids Ranked} (\textbf{BM-R}), which restricts quotas to the top $20\%$ highest-discrepancy cells; and (iii)~\textit{Bagged Medoids Threshold + Ranked} (\textbf{BM-TR}), which ranks surviving cells strictly above $\tau_{\mathrm{MAD}}$.

% \textbf{3. Medoid Prototype Extraction and Unified Objective.}
% Within each cell $V_j$ assigned quota $b_j$, we query the $b_j$ empirical medoid prototypes in $V_j$ with lowest intra-cell distance $\sum_{x' \in V_j} \|x - x'\|_2$ to anchor dense class cores and avoid boundary noise. Queried exemplars $\mathcal{D}_{\mathrm{proto}}$ augment our unified continual objective:
\begin{equation}
\begin{aligned}
    \mathcal{L}_{\mathrm{total}}(\theta_t) &= \mathcal{L}_{\mathrm{surr}}(\mathcal{X}_{\mathrm{unlab}}; \Pi_t^{\mathrm{unlab}}) + \lambda_{\mathrm{proto}} \mathcal{L}_{\mathrm{proto}}(\mathcal{D}_{\mathrm{proto}}) \\
    &\quad + \lambda_{\mathrm{KD}} \mathcal{L}_{\mathrm{KD}}(\theta_t, \theta_{t-1}) + \gamma_{\mathrm{rep}} \mathcal{L}_{\mathrm{replay}}(\mathcal{M}_{\mathrm{buf}}),
\end{aligned}
\label{eq:unified_active_loss}
\end{equation}
where unlabelled instances $\mathcal{X}_{\mathrm{unlab}} = \mathcal{X}_t \setminus \mathcal{D}_{\mathrm{proto}}$ maintain weak demographic supervision ($\mathcal{L}_{\mathrm{prop}}$ or $\mathcal{L}_{\mathrm{UL}}$) with prototype-adjusted bag priors $\Pi_t^{\mathrm{unlab}}$, $\mathcal{L}_{\mathrm{proto}}$ applies supervised cross-entropy on active medoids to override corrupted boundaries, and $\mathcal{L}_{\mathrm{KD}}, \mathcal{L}_{\mathrm{replay}}$ preserve historical representations ($\lambda_{\mathrm{KD}} = 0, \gamma_{\mathrm{rep}} = 0$ under stationary-feature RD; $\lambda_{\mathrm{KD}} = 0.05, \gamma_{\mathrm{rep}} = 0.5$ under TD).

\section{Experimental Evaluation}
\label{sec:experiments}

We empirically validate our continual LLP framework across three non-stationary regimes: pure VD (Section~\ref{subsec:virtual_drift_eval}), pure RD under spatially localised epistemic masking (Section~\ref{subsec:real_drift_eval}), and concurrent TD (Section~\ref{subsec:total_drift_eval}).

\textbf{Experimental Protocol.} All learners are instantiated as two-hidden-layer MLPs ($256 \to 128$, BatchNorm, ReLU), trained with AdamW ($\text{lr}=10^{-3}$, weight decay $10^{-4}$) for $40$ epochs per streaming task using whole-bag batching ($\max(2, \lfloor K/5 \rfloor)$ intact bags per step) so empirical bag averages remain exact. All metrics are reported as $\text{Mean} \pm \text{Std}$ over three random seeds $\{42, 123, 456\}$ on  held-out test splits (official MNIST test splits; $80/20$ per-window splits on tabular streams, with feature standardisation fit strictly on Task~1 training data to prevent temporal leakage). To preserve unbiased weak supervision under active querying, revealed labels of queried prototypes $\mathcal{D}_{\mathrm{proto}}$ are subtracted from each bag's empirical class counts to form adjusted unlabelled priors $\Pi_t^{\mathrm{unlab}}$ for $\mathcal{X}_t \setminus \mathcal{D}_{\mathrm{proto}}$. Appendices~\ref{app:virtual_loss_dynamics} and~\ref{app:real_drift_extended} provide full sweeps across  $\mathcal{L}_{\mathrm{prop}}$ and $\mathcal{L}_{\mathrm{UL}}$. For active adaptation, synthetic Voronoi sensing partitions $\mathcal{X}_t$ into $J = 25$ cells on Standard/Coloured MNIST and $J = 15$ cells on ELEC2 and Covertype, softmax allocation uses the empirical discrepancy standard deviation $\sigma_\Delta = \operatorname{std}(\{\|\Delta_j\|_2^2\}) + 10^{-6}$, and the unified objective sets $\lambda_{\mathrm{proto}} = 1.0$ (concatenating up to $128$ queried prototypes with each whole-bag batch to stabilise BatchNorm). 

\subsection{Evaluation I: Adaptation under Virtual Drift}
\label{subsec:virtual_drift_eval}

We first evaluate passive continual regularisation (Section~\ref{subsec:virtualdriftmit}) under pure VD ($P_{t+1}(X) \neq P_t(X)$, $P_{t+1}(Y \mid X) = P_t(Y \mid X)$), where Corollary~\ref{corr:observe} guarantees $\mathcal{O}(1)$ bag-size invariance.

We evaluate across three 3-task streams: Coloured MNIST~\cite{colored_mnist} (rotating HSV hue angles $\theta \in \{0^\circ, 20^\circ, 40^\circ\}$, $K=25$ bags), Electricity (ELEC2)~\cite{harries1999} (binary demand stream across three temporal windows, $K=10$), and Forest Covertype~\cite{blackard1999} (7-class environmental stream across sequential windows, $K=10$). Each bag contains $N=100$ instances with empirical-prior-centred Dirichlet proportions ($\alpha=0.3$). We optimise Eq.~\eqref{eq:total_loss} with distillation temperature $\tau=2.0$ and a task-grouped FIFO replay buffer $\mathcal{M}_{\mathrm{buf}}$ storing up to $K_{\mathrm{rep}}=5$ intact historical unlabelled bags per task, sweeping $\lambda_{\mathrm{KD}} \in \{0.001, 0.050, 0.100\}$ and $\gamma_{\mathrm{rep}} \in \{0.0, 0.5, 1.0\}$ under both Direct Proportion Matching ($\mathcal{L}_{\mathrm{prop}}$) and Surrogate Set Classification ($\mathcal{L}_{\mathrm{UL}}$). In Table~\ref{tab:virtual_drift}, we report the unregularised baseline ($\lambda_{\mathrm{KD}}=0.001, \gamma_{\mathrm{rep}}=0.0$) alongside each loss's best configuration by Stream Mean against two fully supervised upper bounds: \emph{Oracle (Joint)}, trained jointly on all three tasks, and \emph{Specialised (Per-Task)}, trained independently per task. The full $3 \times 3$ sensitivity surfaces are visualised in Table~\ref{tab:virtual_heatmaps} and tabulated in Appendix~\ref{app:virtual_loss_dynamics}.

\input{tables/tab_virtual_drift.tex}

% \begin{figure}[t]
%     \centering
%     \includegraphics[width=\linewidth]{figures/fig_virtual_heatmaps.pdf}
%     \caption{Stream Mean accuracy (\%) sensitivity surfaces under pure VD across distillation weight $\lambda_{\mathrm{KD}} \in \{0.001, 0.05, 0.1\}$ and unlabelled bag replay weight $\gamma_{\mathrm{rep}} \in \{0.0, 0.5, 1.0\}$ for Direct Proportion Matching ($\mathcal{L}_{\mathrm{prop}}$, top row) and Surrogate Set Classification ($\mathcal{L}_{\mathrm{UL}}$, bottom row). While $\mathcal{L}_{\mathrm{prop}}$ pairs stably with replay across all three benchmarks, $\mathcal{L}_{\mathrm{UL}}$ degrades sharply when $\gamma_{\mathrm{rep}} > 0$ on 10-class Coloured MNIST because the per-task replay buffer ($K_{\mathrm{rep}}=5 < C=10$) yields a rank-deficient transition matrix.}
%     \label{fig:virtual_heatmaps}
% \end{figure}

\begin{table}[t]
\centering
\scriptsize
\setlength{\tabcolsep}{3.2pt}
\caption{Stream Mean accuracy (\%) sensitivity across distillation weight $\lambda_{\mathrm{KD}} \in \{0.001, 0.05, 0.1\}$ and unlabelled bag replay weight $\gamma_{\mathrm{rep}} \in \{0.0, 0.5, 1.0\}$ under pure VD. Best configuration per loss and dataset is in \textbf{bold}. While $\mathcal{L}_{\mathrm{prop}}$ pairs stably with replay across all three benchmarks, $\mathcal{L}_{\mathrm{UL}}$ degrades sharply when $\gamma_{\mathrm{rep}} > 0$ on 10-class Coloured MNIST because the per-task replay buffer ($K_{\mathrm{rep}}=5 < C=10$) yields a rank-deficient transition matrix.}
\label{tab:virtual_heatmaps}
\begin{tabular}{ll ccc ccc ccc}
\toprule
& & \multicolumn{3}{c}{\textbf{Coloured MNIST}} & \multicolumn{3}{c}{\textbf{ELEC2}} & \multicolumn{3}{c}{\textbf{Covertype}} \\
\cmidrule(lr){3-5} \cmidrule(lr){6-8} \cmidrule(lr){9-11}
\textbf{Loss} & $\boldsymbol{\lambda_{\mathrm{KD}}}$ & $\gamma_{\mathrm{rep}}{=}0.0$ & $0.5$ & $1.0$ & $\gamma_{\mathrm{rep}}{=}0.0$ & $0.5$ & $1.0$ & $\gamma_{\mathrm{rep}}{=}0.0$ & $0.5$ & $1.0$ \\
\midrule
\multirow{3}{*}{\shortstack[l]{Prop.\\Match\\($\mathcal{L}_{\mathrm{prop}}$)}}
  & $0.001$ & \textbf{94.33} & 94.30 & 94.19 & 66.90 & 68.62 & 69.48 & 54.63 & \textbf{58.21} & 57.69 \\
  & $0.05$  & 94.11 & 93.97 & 93.93 & 69.34 & \textbf{71.30} & 70.87 & 56.82 & 56.81 & 55.80 \\
  & $0.1$   & 93.90 & 93.79 & 93.72 & 69.80 & 71.06 & 70.46 & 56.64 & 55.74 & 55.12 \\
\midrule
\multirow{3}{*}{\shortstack[l]{UL\\Surr.\\($\mathcal{L}_{\mathrm{UL}}$)}}
  & $0.001$ & 89.76 & 82.56 & 80.00 & 64.93 & 66.39 & 68.49 & 58.37 & \textbf{58.84} & 57.10 \\
  & $0.05$  & 89.64 & 81.39 & 78.74 & 66.05 & 67.93 & 69.12 & 57.94 & 58.03 & 56.41 \\
  & $0.1$   & \textbf{89.83} & 82.44 & 79.91 & 67.09 & 69.58 & \textbf{70.16} & 58.33 & 57.72 & 56.94 \\
\bottomrule
\end{tabular}
\end{table}

\textbf{Findings (Tables~\ref{tab:virtual_drift} and~\ref{tab:virtual_heatmaps}).}
On Coloured MNIST, where $20^\circ$ hue shifts preserve strong feature overlap, baseline whole-bag $\mathcal{L}_{\mathrm{prop}}$ already reaches $94.33 \pm 0.12\%$ Stream Mean ($98.5\%$ of the Specialised ceiling of $95.80\%$) with minimal forgetting ($92.01\%$ Task~1 retention). Under the harsher temporal shifts in ELEC2 and Covertype, unregularised $\mathcal{L}_{\mathrm{prop}}$ suffers substantial backward degradation ($65.28\%$ and $54.89\%$ Task~1 retention); combining distillation and prior replay recovers $+4.40\%$ Stream Mean on ELEC2 ($71.30\%$, $88.2\%$ of Specialised; $+5.15\%$ Task~1) and $+3.58\%$ on Covertype ($58.21\%$), with $\mathcal{L}_{\mathrm{UL}}$ exhibiting analogous gains ($+5.23\%$ on ELEC2 to $70.16\%$; $58.84\%$ on Covertype). Crucially, Table~\ref{tab:virtual_heatmaps} and Appendix~\ref{app:virtual_loss_dynamics} expose a structural replay-rank requirement for $\mathcal{L}_{\mathrm{UL}}$: while $K_{\mathrm{rep}}=5$ replay bags per task suffices on binary ELEC2 ($K_{\mathrm{rep}} > C=2$), it renders the replay transition matrix $Q_{t'} \in \mathbb{R}^{C \times K_{\mathrm{rep}}}$ rank-deficient on 10-class Coloured MNIST ($K_{\mathrm{rep}} < C$), dropping Stream Mean from $89.76\%$ to $78.74\text{--}82.56\%$ unless replay is disabled ($\gamma_{\mathrm{rep}}=0.0$ achieves $89.83\%$), whereas $\mathcal{L}_{\mathrm{prop}}$ remains stable regardless of $K_{\mathrm{rep}}$.

\subsection{Evaluation II: Adaptation under Pure Real Drift}
\label{subsec:real_drift_eval}

To evaluate genuine decision-boundary shifts satisfying Lipschitz spatial smoothness (Assumption~\ref{ass:lipschitz}) and balanced global priors ($\bar{\delta} \approx \mathbf{0}$), we inject spatially coherent RD at Task~3 on Coloured MNIST (fixed hue $\theta=0^\circ$, with matching Standard MNIST and $\mathcal{L}_{\mathrm{UL}}$ sweeps reported in Appendix~\ref{app:real_drift_extended}). For each selected class pair $(c_a, c_b)$, we project instances onto each class's leading principal component and swap labels with probability $1.0$ inside equal-count top-quantile half-spaces, sweeping both \emph{drift intensity} ($p \in \{0.20, 0.50, 1.00\}$ across 2 classes) and \emph{drift spread} ($p=0.20$ across 6 and 10 classes) with identical geometric rules applied to training and held-out test splits. Because overall accuracy is dominated by undrifted classes, we report \emph{Drifted-Region Accuracy} (held-out accuracy on label-flipped test samples) for $B \in [0\%, 20\%]$. We set $\lambda_{\mathrm{KD}}=0$ and $\gamma_{\mathrm{rep}}=0$ under pure RD so continual regularisation does not anchor the learner to stale boundaries. We compare six active querying policies selecting $B = \lfloor \beta M \rfloor$ instances: \emph{Uniform Random (UR)}, which samples $B$ indices uniformly without replacement; \emph{Global Medoids (GM)}, which fits $k$-means with $k=B$ clusters over the full unlabelled pool $\mathcal{X}_t$ and queries the empirical medoid nearest each centroid without synthetic prior transport; and our four Voronoi discrepancy strategies (BM-N, BM-R, BM-T, BM-TR; Section~\ref{sec:active_methodology}, formalised in Appendix~\ref{app:query_strategies_formal}).

% and compare Uniform Random (UR), Global Medoids (GM), and our four Voronoi discrepancy strategies (BM-N, BM-R, BM-T, BM-TR; formalised in Appendix~\ref{app:query_strategies_formal}). Table~\ref{tab:real_drift} compares all six strategies at $B=4\%$ and Figure~\ref{fig:real_drift_curves} traces recovery from the $B=0\%$ baseline across budgets $B \in [0\%, 20\%]$.

\input{tables/tab_real_drift.tex}

\begin{figure}[t]
    \centering
    \includegraphics[width=\linewidth]{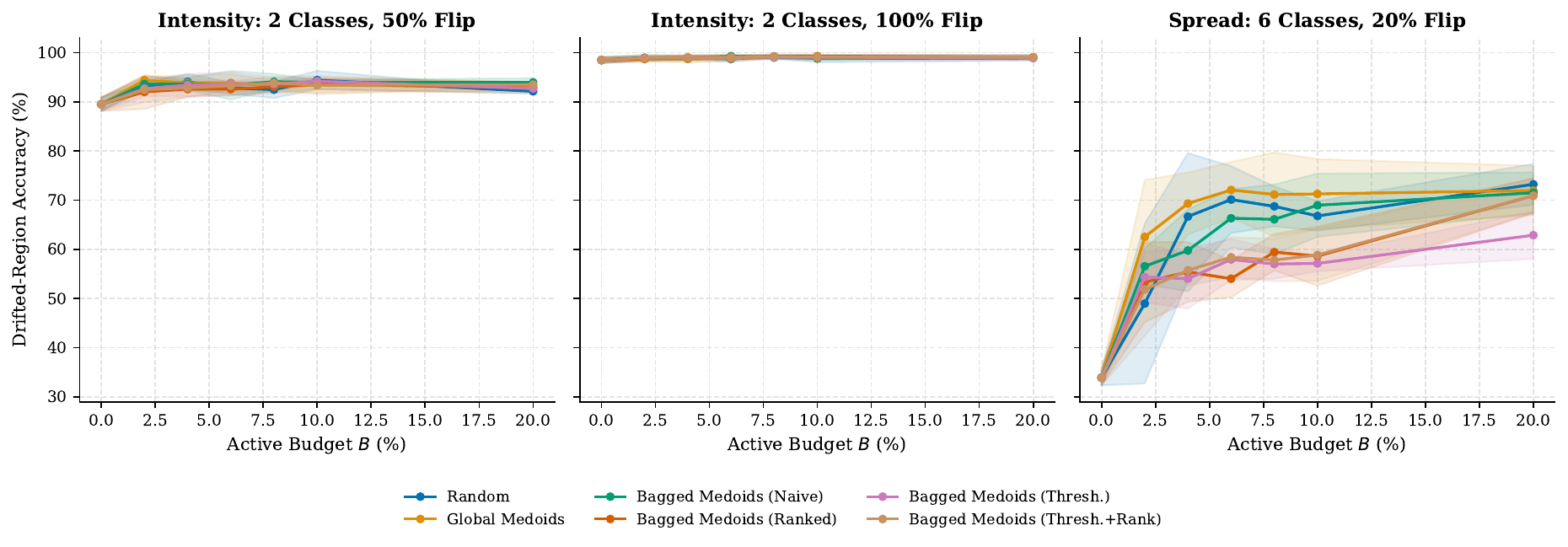}
    \caption{Pure RD recovery (Drifted-Region Accuracy, \%) on Coloured MNIST under Direct Proportion Matching ($\mathcal{L}_{\mathrm{prop}}, \lambda_{\mathrm{KD}}=0, \gamma_{\mathrm{rep}}=0$) across active budgets $B \in [0\%, 20\%]$. Shaded bands show $\pm 1$ standard deviation over 3 seeds. High-intensity 2-class swaps ($p=0.50$ and $p=1.00$, left and middle) already achieve strong passive recovery at $B=0\%$ ($89.50\%$ and $98.49\%$) under heterogeneous Dirichlet bags, whereas diffuse multi-class partial drift ($6$ classes, $p=0.20$, right) begins at $33.91\%$ and exposes the truncation penalty of hard noise-floor filtering (BM-R, BM-T, BM-TR) relative to Global Medoids and soft weighting (BM-N) between $B=4\%$ and $B=10\%$.}
    \label{fig:real_drift_curves}
\end{figure}

\textbf{Findings (Table~\ref{tab:real_drift} and Figure~\ref{fig:real_drift_curves}).}
Across the intensity sweep, full-class swaps ($p=1.00$) preserve conditional independence $X \perp Z \mid Y$ under the permuted labels and recover passively under heterogeneous Dirichlet bags ($98.49\%$ drifted-region accuracy at $B=0\%$, and $89.50\%$ even at $p=0.50$). Epistemic masking is thus sharpest under localised partial inversions ($p \in \{0.10, 0.20\}$), where passive accuracy collapses ($0.00\%$ for $p=0.10$; $14.08\%$ for 2-class $p=0.20$; $32.85\text{--}33.91\%$ for 6--10 class $p=0.20$). At $B=4\%$ on these localised regimes (Table~\ref{tab:real_drift}), hard-truncation rules (BM-R, BM-T, BM-TR: $49.14\text{--}57.76\%$) lag behind soft discrepancy weighting (BM-N: $59.77\text{--}71.84\%$) and Global Medoids (GM: $69.31\text{--}85.34\%$),  manifesting Lemma~\ref{lem:transportbound}: cell-varying Naive Bayes transport bias $\|\mathbf{e}_j\|_2 > 0$ elevates $\tau_{\mathrm{MAD}}$ and zeroes out secondary drifted cells until larger budgets ($B=20\%$) saturate top partitions. Without continual regularisation resisting boundary updates, GM has the strongest overall recovery at $B=4\%$ with much lower variance than UR ($\pm 2.28\text{--}6.32\%$ vs.\ $\pm 8.71\text{--}18.44\%$). Extended sweeps in Appendix~\ref{app:real_drift_extended} show a more competitive BM-N for $\mathcal{L}_{\mathrm{UL}}$ and $B=2\%$ on Standard MNIST.

\subsection{Evaluation III: Concurrent Total Concept Drift}
\label{subsec:total_drift_eval}

\begin{figure}[t]
    \centering
    \includegraphics[width=\linewidth]{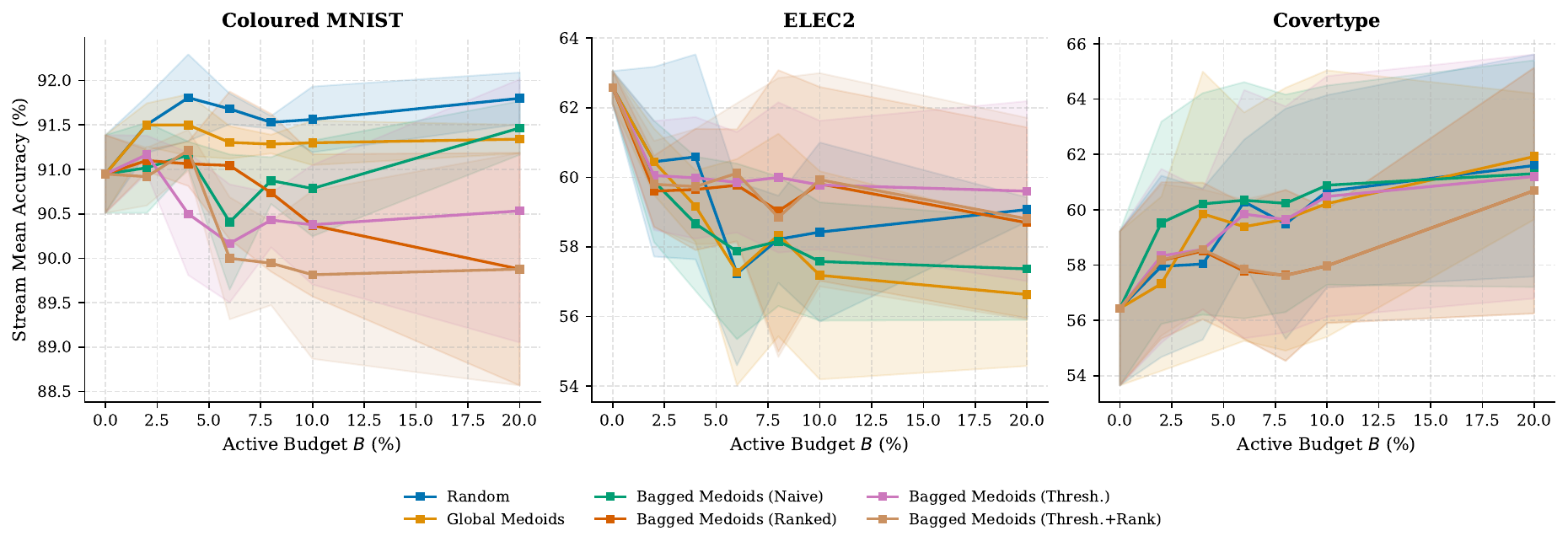}
    \caption{Stream Mean accuracy (\%) under concurrent TD (2 drifted classes, $p=0.50$) for Direct Proportion Matching ($\mathcal{L}_{\mathrm{prop}}, \lambda_{\mathrm{KD}}=0.05, \gamma_{\mathrm{rep}}=0.5$) across active budgets $B \in [0\%, 20\%]$. Shaded bands indicate $\pm 1$ standard deviation over 3 seeds. On ELEC2 (middle), where adapting to the Task~3 label flip conflicts directly with Task~1--2 boundaries, filtered Voronoi strategies (BM-T, BM-R, BM-TR) localise updates to preserve higher Stream Mean than Global Medoids and Uniform Random. On Covertype (right), soft discrepancy weighting (BM-N) leads across low budgets ($B \le 10\%$), whereas on Coloured MNIST (left) concentrated queries trade a small amount of backward stability for substantially higher Task~3 drifted-region plasticity (77.4--79.9\% for BM-T/R/TR vs.\ 61.8\% for GM at $B=10\%$, and 50.3--52.3\% for BM-N/T vs.\ 27.9\% for GM under localised $p=0.20$ drift at $B=2\%$) SeeTable~\ref{tab:appE_total_prop_p050}.}
    \label{fig:total_drift_stream_mean}
\end{figure}

Finally, we evaluate concurrent covariate shift ($P_{t+1}(X) \ne P_t(X)$) and spatially localised RD ($P_{t+1}(Y \mid X) \ne P_t(Y \mid X)$) across Coloured MNIST ($0^\circ \to 20^\circ \to 40^\circ$ hue shifts), ELEC2, and Forest Covertype under our unified continual objective (Eq.~\eqref{eq:unified_active_loss}), with distillation applied solely to unlabelled instances so it does not directly oppose supervised prototype updates. We focus on the 2-class, $p=0.50$ spatial flip regime in the main text (with complete $p=0.20$ and $p=0.50$ strategy sweeps across both losses in Appendix~\ref{app:total_drift_sweeps}). Table~\ref{tab:total_drift} fixes the active strategy to BM-TR at $B=10\%$ and compares $\gamma_{\mathrm{rep}} \in \{0.0, 0.5\}$ at each dataset's best distillation weight $\lambda_{\mathrm{KD}} \in \{0.01, 0.05\}$ across both $\mathcal{L}_{\mathrm{prop}}$ and $\mathcal{L}_{\mathrm{UL}}$ to isolate the stability--plasticity frontier across Task~1 retention, overall Task~3 recovery, Task~3 drifted-region accuracy, and Stream Mean. Figure~\ref{fig:total_drift_stream_mean} fixes $(\lambda_{\mathrm{KD}}=0.05, \gamma_{\mathrm{rep}}=0.5)$ under $\mathcal{L}_{\mathrm{prop}}$ and compares Stream Mean for all six active querying strategies over $B \in [0\%, 20\%]$.

\input{tables/tab_total_drift}

\textbf{Findings (Table~\ref{tab:total_drift} and Figure~\ref{fig:total_drift_stream_mean}).}
With BM-TR fixed at $B=10\%$ ($p=0.50$, Table~\ref{tab:total_drift}), enabling unlabelled replay ($\gamma_{\mathrm{rep}}=0.5$) governs an explicit stability--plasticity frontier: it lifts Task~1 retention and Stream Mean on Coloured MNIST under $\mathcal{L}_{\mathrm{prop}}$ ($81.53\% \to 87.83\%$ Task~1; $89.81\%$ mean) and on ELEC2 under $\mathcal{L}_{\mathrm{UL}}$ ($41.76\% \to 51.55\%$ Task~1; $57.01\% \to 59.51\%$ mean) while moderating Task~3 drifted-region plasticity, whereas on 10-class Coloured MNIST under $\mathcal{L}_{\mathrm{UL}}$ it again degrades performance due to $K_{\mathrm{rep}} < C$; on Covertype, moderate replay ($\lambda_{\mathrm{KD}}=0.01, \gamma_{\mathrm{rep}}=0.5$) peaks for both losses ($60.20\%$ and $60.31\%$). Across querying strategies (Figure~\ref{fig:total_drift_stream_mean}), domain structure determines the optimal policy: on ELEC2, where Task~3 flips conflict directly with historical boundaries, filtered Voronoi strategies (BM-TR: $59.93\%$, BM-R: $59.81\%$, BM-T: $59.78\%$ at $B=10\%$) isolate updates to preserve markedly higher Task~1 retention and Stream Mean than GM ($57.18\%$) and UR ($58.42\%$). On Covertype, soft weighting (BM-N) leads Stream Mean across low budgets ($59.53\%$ at $B=2\%$; $60.89\%$ at $B=10\%$). On Coloured MNIST, targeted Voronoi querying achieves far stronger localised recovery ($77.40\text{--}79.91\%$ vs.\ $61.76\%$ for GM at $B=10\%$) at a minor cost to Task~1 retention, leaving UR and GM marginally ahead on overall Stream Mean; under more localised $p=0.20$ drift (Appendix~\ref{app:total_drift_sweeps}), where regularisation inertia completely blinds passive adaptation ($0.00\%$), discrepancy-guided targeting is decisive even at $B=2\%$ ($50.29\text{--}52.30\%$ for BM-N/BM-T vs.\ $27.87\%$ for GM).

\section{Concluding Remarks}
We established  theoretical and algorithmic foundations for continual LLP. We proved that while VD remains $\mathcal{O}(1)$-observable regardless of bag size and can be mitigated passively via temporal knowledge distillation and replay, RD suffers $\mathcal{O}(1/N)$ epistemic masking under IID demographic bags and faces a fundamental Observability--Identifiability Trade-Off against compact Voronoi partitions. Decoupling diagnostic Voronoi geometry from demographic learning geometry controls this trade-off  via targeted active medoid querying.

% \subsection{Limitations}
\textbf{Limitations:} We rely on Euclidean $L$-Lipschitz drift continuity. Positive Naive Bayes transport bias can mask secondary drifted cells under hard noise-floor filtering, while surrogate-set replay requires storing at least $K_{\mathrm{rep}} \ge C$ linearly independent bags per task. Finally, our evaluation considers abrupt three-task transitions with exact bag priors; extending to gradual or recurring drift, noisy or delayed priors, and partially correlated cohorts ($0 < \rho < 1$) remains open.

% \subsection{Future Work}
\textbf{Future Works:} LLP has been extended to continuous targets via bag summary statistics (means, variances, quantiles). Extending Theorem~\ref{thm:generalized_observability} to higher-order aggregate moments remains an open challenge.
%\textbf{Federated Continual Learning:}
Integrating LLP with Federated Learning~\cite{lu2022federatedlearningunlabeleddata} leads naturally to Federated Continual Learning, where clients experience asynchronous local concept drift.
%\textbf{Adaptive Prior Collection:}
Finally, %framing historical priors and model posteriors in 
a Bayesian online changepoint setting could determine whether and when new bag priors actually need to be collected.

% % \bmhead{Acknowledgements}

% % Acknowledgements are not compulsory. Where included they should be brief. Grant or contribution numbers may be acknowledged.

% % Please refer to Journal-level guidance for any specific requirements.

\bibliography{sn-bibliography}% common bib file
% % %% if required, the content of .bbl file can be included here once bbl is generated
% % %\input sn-article.bbl

\clearpage

\section*{Statements and Declarations}

\bmhead{Funding}
% Replace with grant details if applicable, or keep the standard Springer statement:
HD thanks the EPSRC funded VIVO Hub for Enhanced Independent Living (UKRI142) for their support. The authors acknowledge the use of resources provided by the Isambard-AI National AI Research Resource (AIRR). Isambard-AI is operated by the University of Bristol and is funded by the UK Government’s Department for Business, Innovation, Science and Trade (DBIST) via UK Research and Innovation; and the Science and Technology Facilities Council [ST/AIRR/I-A-I/1023].

\bmhead{Competing Interests}
The authors have no relevant financial or non-financial interests to disclose.

\bmhead{Author Contributions}
% Confirm exact roles with co-authors before submission:
HD conceived the theoretical framework, implemented the experiments, and drafted the manuscript. NL and TSF contributed to the theoretical formulation, experimental design, and critical revision of the manuscript. All authors read and approved the final manuscript.

\bmhead{Data and Code Availability}
All experiments use publicly available benchmark datasets (MNIST/Coloured MNIST, Electricity/ELEC2, and Forest Covertype). Complete source code, configuration scripts, and instructions to reproduce all figures and tables are publicly available at \url{https://github.com/HuwWDay/NoLabels}. %Upon acceptance, the release will be archived with a persistent Zenodo DOI.

\bmhead{Ethics Statement}
This study relies exclusively on public, anonymised benchmark datasets and involves no human subjects or personally identifiable data. Because LLP is frequently motivated by privacy-sensitive healthcare and demographic domains, practitioners deploying active medoid querying should ensure that querying a minimal instance budget $B$ complies with domain-specific consent and re-identification safeguards.

\section*{Use of Generative AI}

Generative AI tools were used to assist in both the research workflow and manuscript preparation in the following capacities:

\begin{itemize}
    \item Mathematical Proofs \& Formalisation: Assisting with structuring derivations, checking algebraic steps, and drafting proof expositions. All theorem statements, assumptions, and proofs were independently verified line-by-line by the authors.
    \item Code Implementation \& Debugging: Assisting with writing, refactoring, and debugging experimental scripts, data-streaming pipelines, and plotting code. All code was reviewed, executed, and validated by the authors against held-out benchmarks.
    \item Writing \& Editing: Assisting with drafting, refining phrasing, LaTeX formatting, and improving clarity throughout the manuscript.
\end{itemize}

The authors take full responsibility for the mathematical correctness, reproducibility, and entire content of this manuscript.

\begin{appendices}

\section{Proofs concerning Drift Observability}\label{app:proofsdriftobs}

\subsection{Proof of Moments of Drift Observability}
\label{app:momentsofdrift}

\moments*

\begin{proof}
\noindent \textbf{1)} Taking expectations of $\delta(x) = P_{t+1}(Y \mid X = x) - \hat{P}_{\theta_t}(Y \mid X = x)$ with respect to the incoming marginal $P_{t+1}(X)$ gives:
\begin{align}
\bar{\delta} &= \mathbb{E}_{x \sim P_{t+1}(X)}[P_{t+1}(Y \mid X = x)] - \mathbb{E}_{x \sim P_{t+1}(X)}[\hat{P}_{\theta_t}(Y \mid X = x)] \\
&= P_{t+1}(Y) - \mathbb{E}_{x \sim P_{t+1}(X)}[\hat{P}_{\theta_t}(Y \mid X = x)].
\end{align}
Under virtual drift ($P_{t+1}(X) \neq P_t(X)$), even when the true posterior $P(Y \mid X)$ is invariant, the frozen classifier $\hat{P}_{\theta_t}$ trained on $P_t(X)$ is generically miscalibrated on shifted feature regions, producing a systematic aggregate bias $\mathbb{E}_{P_{t+1}}[\hat{P}_{\theta_t}(Y \mid X)] \neq P_{t+1}(Y)$. Because $\|\bar{\delta}\|_2^2 > 0 \iff \bar{\delta} \neq \mathbf{0}$, the first-moment term $K\|\bar{\delta}\|_2^2$ in Theorem~\ref{thm:generalized_observability} captures macro-level prior mismatches induced by covariate shift without vanishing as $N$ grows.

\noindent \textbf{2)} By definition of the covariance matrix, linearity of expectation, and the cyclic property of the trace:
\begin{align}
\mathrm{Tr}(\Sigma_\delta) &= \mathrm{Tr}\left( \mathbb{E}_{x \sim P_{t+1}(X)}\left[ (\delta(x) - \bar{\delta})(\delta(x) - \bar{\delta})^\top \right] \right) \\
&= \mathbb{E}_{x \sim P_{t+1}(X)}\left[ \mathrm{Tr}\left( (\delta(x) - \bar{\delta})(\delta(x) - \bar{\delta})^\top \right) \right] \\
&= \mathbb{E}_{x \sim P_{t+1}(X)}\left[ \|\delta(x) - \bar{\delta}\|_2^2 \right].
\end{align}
Under pure real concept drift ($P_{t+1}(X) = P_t(X)$) with a well-calibrated historical model ($\hat{P}_{\theta_t}(Y \mid x) = P_t(Y \mid x)$) and no global label shift ($\bar{\delta} = \mathbf{0}$), we obtain:
\begin{equation}
\mathrm{Tr}(\Sigma_\delta) = \mathbb{E}_{x \sim P_{t+1}(X)}\left[ \|\delta(x)\|_2^2 \right] = \int_{\mathcal{X}} \|P_{t+1}(Y \mid x) - P_t(Y \mid x)\|_2^2 \, dP_{t+1}(x).
\end{equation}
Since $\|\delta(x)\|_2^2 \ge 0$, any non-trivial local shift in $P(Y \mid X)$ on a set of positive $P_{t+1}(X)$-measure ensures $\mathrm{Tr}(\Sigma_\delta) > 0$, even when the first moment cancels out identically ($\bar{\delta} = \mathbf{0}$).
\end{proof}

\subsection{Proof of Generalised Drift Observability Theorem}
\label{app:driftobservetheorem}
\obs*

\begin{proof}
Recall that $\mathcal{O}(K,N) = \sum_{k=1}^K \mathbb{E}_{B_k}\left[ \left\| \frac{1}{N}\sum_{n=1}^N \delta(x_n^{(k)}) \right\|_2^2 \right]$. Expanding the expectation of bag $k$ about the global mean $\bar{\delta}$:
\begin{align}
\mathbb{E}_{B_k}\left[ \left\| \frac{1}{N}\sum_{n=1}^N \delta(x_n^{(k)}) \right\|_2^2 \right] 
&= \mathbb{E}_{B_k}\left[ \left\| \bar{\delta} + \frac{1}{N}\sum_{n=1}^N (\delta(x_n^{(k)}) - \bar{\delta}) \right\|_2^2 \right] \notag \\
&= \|\bar{\delta}\|_2^2 + \frac{1}{N^2}\mathbb{E}_{B_k}\left[ \left\| \sum_{n=1}^N (\delta(x_n^{(k)}) - \bar{\delta}) \right\|_2^2 \right].
\end{align}
Expanding the squared sum into diagonal and off-diagonal terms:
\begin{equation}
\left\| \sum_{n=1}^N (\delta(x_n^{(k)}) - \bar{\delta}) \right\|_2^2 = \sum_{n=1}^N \|\delta(x_n^{(k)}) - \bar{\delta}\|_2^2 + \sum_{i \neq j} (\delta(x_i^{(k)}) - \bar{\delta})^\top (\delta(x_j^{(k)}) - \bar{\delta}).
\end{equation}
Taking expectations across the $N$ single instances and $N(N-1)$ pairwise combinations:
\begin{equation}
\mathbb{E}_{B_k}\left[ \left\| \frac{1}{N}\sum_{n=1}^N \delta(x_n^{(k)}) \right\|_2^2 \right] = \|\bar{\delta}\|_2^2 + \frac{1}{N^2}\left( N\operatorname{Tr}(\Sigma_\delta) + N(N-1)\operatorname{Tr}(\Gamma_k) \right).
\end{equation}
Summing over all $K$ bags yields Eq.~\eqref{eq:gen_observability}.
\end{proof}

\section{Proofs concerning Voronoi Cell Optimality}
\label{app:proofvoronoiandtransport}
\subsection{Proof of Voronoi Optimality for Drift Sensitivity}
\label{app:proofvoronoi}
\voronoi*

\begin{proof}
Let $\mathcal{X}_M = \{x_1, \dots, x_M\}$ be a pool of $M = KN$ incoming streaming samples, partitioned into $K$ disjoint bags $\mathcal{P} = \{B_1, \dots, B_K\}$, each containing exactly $|B_k| = N$ instances.

Recall from Definition~\ref{def:pointwise_drift} that $\delta(x) := P_{t+1}(Y \mid x) - \hat{P}_{\theta_t}(Y \mid x) \in \mathbb{R}^C$. Under pure real concept drift with a well-calibrated historical model and no global label shift, the expected drift vanishes globally:
\begin{equation}
\bar{\delta} = \mathbb{E}_{x}[\delta(x)] = \mathbf{0}.
\end{equation}
The total variance of pointwise drift over the streaming pool is given by:
\begin{equation}
\operatorname{Tr}(\Sigma_\delta) = \frac{1}{M} \sum_{m=1}^M \|\delta(x_m)\|_2^2 = \frac{1}{KN} \sum_{k=1}^K \sum_{i \in B_k} \|\delta(x_i)\|_2^2.
\end{equation}
By Definition~\ref{def:drift_signal}, the observable real drift signal $\mathcal{O}_{\mathrm{real}}(K, N)$ across the $K$ bags is:
\begin{equation}
\label{eq:proof_dos_def}
\mathcal{O}_{\mathrm{real}}(K, N) = \sum_{k=1}^K \left\| \frac{1}{N} \sum_{i \in B_k} \delta(x_i) \right\|_2^2 = \frac{1}{N^2} \sum_{k=1}^K \left\| \sum_{i \in B_k} \delta(x_i) \right\|_2^2.
\end{equation}

For any bag $B_k$, we expand the squared Euclidean norm of pairwise differences of pointwise drift vectors:
\begin{align}
\sum_{i, j \in B_k} \|\delta(x_i) - \delta(x_j)\|_2^2 &= \sum_{i, j \in B_k} \left( \|\delta(x_i)\|_2^2 + \|\delta(x_j)\|_2^2 - 2 \langle \delta(x_i), \delta(x_j) \rangle \right) \nonumber \\
&= N \sum_{i \in B_k} \|\delta(x_i)\|_2^2 + N \sum_{j \in B_k} \|\delta(x_j)\|_2^2 - 2 \sum_{i, j \in B_k} \langle \delta(x_i), \delta(x_j) \rangle \nonumber \\
&= 2N \sum_{i \in B_k} \|\delta(x_i)\|_2^2 - 2 \left\| \sum_{i \in B_k} \delta(x_i) \right\|_2^2.
\end{align}
Rearranging terms yields an exact identity for the squared norm of the bag sum:
\begin{equation}
\label{eq:pairwise_drift_identity}
\left\| \sum_{i \in B_k} \delta(x_i) \right\|_2^2 = N \sum_{i \in B_k} \|\delta(x_i)\|_2^2 - \frac{1}{2} \sum_{i, j \in B_k} \|\delta(x_i) - \delta(x_j)\|_2^2.
\end{equation}

Substituting Eq.~\eqref{eq:pairwise_drift_identity} into Eq.~\eqref{eq:proof_dos_def} and summing across all $K$ bags:
\begin{align}
\mathcal{O}_{\mathrm{real}}(K, N) &= \frac{1}{N^2} \sum_{k=1}^K \left( N \sum_{i \in B_k} \|\delta(x_i)\|_2^2 - \frac{1}{2} \sum_{i, j \in B_k} \|\delta(x_i) - \delta(x_j)\|_2^2 \right) \nonumber \\
&= \frac{1}{N} \sum_{k=1}^K \sum_{i \in B_k} \|\delta(x_i)\|_2^2 - \frac{1}{2N^2} \sum_{k=1}^K \sum_{i, j \in B_k} \|\delta(x_i) - \delta(x_j)\|_2^2 \nonumber \\
&= K \operatorname{Tr}(\Sigma_\delta) - \frac{1}{2N^2} \sum_{k=1}^K \sum_{i, j \in B_k} \|\delta(x_i) - \delta(x_j)\|_2^2.
\label{eq:exact_dos_pairwise}
\end{align}
Because the incoming pool of instances $\mathcal{X}_M$ and their corresponding pointwise drift values $\{\delta(x_m)\}_{m=1}^M$ are fixed, the quantity $K \operatorname{Tr}(\Sigma_\delta)$ is an invariant constant with respect to the partition $\mathcal{P}$. Hence, maximising $\mathcal{O}_{\mathrm{real}}(K, N)$ over valid partitions $\mathcal{P}$ is strictly equivalent to minimising the intra-bag drift dispersion:
\begin{equation}
\label{eq:equiv_dispersion}
\max_{\mathcal{P}} \mathcal{O}_{\mathrm{real}}(K, N) \iff \min_{\mathcal{P}} \sum_{k=1}^K \sum_{i, j \in B_k} \|\delta(x_i) - \delta(x_j)\|_2^2.
\end{equation}

By Assumption~\ref{ass:lipschitz}, the pointwise drift map $\delta: \mathcal{X} \to \mathbb{R}^C$ is $L$-Lipschitz continuous with respect to the Euclidean feature metric:
\begin{equation}
\|\delta(x_i) - \delta(x_j)\|_2 \le L \|x_i - x_j\|_2, \quad \forall x_i, x_j \in \mathcal{X}.
\end{equation}
Squaring both sides yields:
\begin{equation}
\label{eq:lipschitz_squared}
\|\delta(x_i) - \delta(x_j)\|_2^2 \le L^2 \|x_i - x_j\|_2^2.
\end{equation}
Applying the upper bound~\eqref{eq:lipschitz_squared} to Eq.~\eqref{eq:exact_dos_pairwise} provides a rigorous lower bound on the observable drift signal:
\begin{equation}
\mathcal{O}_{\mathrm{real}}(K, N) \ge K \operatorname{Tr}(\Sigma_\delta) - \frac{L^2}{2N^2} \sum_{k=1}^K \sum_{i, j \in B_k} \|x_i - x_j\|_2^2.
\end{equation}
Recalling the standard definition of the WCSS for equi-sized partitions:
\begin{equation}
\operatorname{WCSS}(\mathcal{P}) = \sum_{k=1}^K \sum_{i \in B_k} \|x_i - \mu_k\|_2^2 = \frac{1}{2N} \sum_{k=1}^K \sum_{i, j \in B_k} \|x_i - x_j\|_2^2,
\end{equation}
where $\mu_k = \frac{1}{N} \sum_{i \in B_k} x_i$ is the empirical centroid of bag $B_k$.

Equality in~\eqref{eq:lipschitz_squared} is attained uniformly across all pairs $(x_i, x_j)$ by any linear isometric drift field $\delta(x) = L U (x - \bar{x})$ with $U^\top U = I$ (where $\bar{x} = \frac{1}{M}\sum_m x_m$ ensures $\bar{\delta} = \mathbf{0}$). Hence the lower bound is tight over the class $\operatorname{Lip}(L)$ of $L$-Lipschitz drift fields, and maximising the worst-case real drift observability guarantee is strictly equivalent to solving the balanced minimum-WCSS problem $\min_{\mathcal{P}} \operatorname{WCSS}(\mathcal{P})$. Relaxing the exact cardinality constraint $|B_k| = N$ over a continuous Euclidean domain partitions $\mathcal{X}$ into convex nearest-centroid regions:
\begin{equation}
B_k^* = \left\{ x \in \mathcal{X} : \|x - \mu_k\|_2 \le \|x - \mu_l\|_2, \; \forall l \ne k \right\},
\end{equation}
which forms a Voronoi tessellation, completing the proof.
\end{proof}

\subsection{Proof of Transport Divergence}
\label{app:prooftransport}
\transport*

\begin{proof}
Subtracting \eqref{eq:naive_bayes} from \eqref{eq:total_prob} gives:
\begin{equation}
    \mathbf{e}_j = \sum_{k=1}^K w_{j,k} \Big( P(Y \mid V_j \cap B_k^{\mathrm{src}}) - P(Y \mid B_k^{\mathrm{src}}) \Big).
\end{equation}
Applying Bayes' Theorem to the first term yields:
\begin{align}
    P(Y=c \mid V_j \cap B_k^{\mathrm{src}}) &= \frac{P(V_j \mid Y=c, B_k^{\mathrm{src}}) P(Y=c \mid B_k^{\mathrm{src}})}{P(V_j \mid B_k^{\mathrm{src}})}.
\end{align}
Factoring out $P(Y=c \mid B_k^{\mathrm{src}}) = \pi_k^{\mathrm{src}}(c)$ yields:
\begin{equation}
    P(Y=c \mid V_j \cap B_k^{\mathrm{src}}) - P(Y=c \mid B_k^{\mathrm{src}}) = \pi_k^{\mathrm{src}}(c) \left[ \frac{P(V_j \mid Y=c, B_k^{\mathrm{src}})}{P(V_j \mid B_k^{\mathrm{src}})} - 1 \right],
\end{equation}
which establishes the result.
\end{proof}

\subsection{Proof of Prior Transport Discrepancy Lower Bound}
\label{app:transportlower}

\transportlowerbound*

\begin{proof}
\noindent \textbf{Part 1 (Homogeneous IID cohorts):} When $\boldsymbol{\pi}_k^{\mathrm{src}} = P(Y)$ for all $k \in [K]$, since $\sum_{k=1}^K w_{j,k} = 1$, Definition~\ref{def:naive_bayes} yields $\hat{\boldsymbol{\pi}}_j^{\mathrm{Bayes}} = P(Y)$. By Bayes' theorem, the $c$-th coordinate of the true target prior is $\pi_j^{\mathrm{true}}(c) = P(Y = c \mid V_j) = P(Y = c)\frac{P(V_j \mid Y = c)}{P(V_j)}$. Subtracting $\hat{\pi}_j^{\mathrm{Bayes}}(c) = P(Y = c)$ gives:
\begin{equation}
e_j(c) = P(Y = c)\left(\frac{P(V_j \mid Y = c)}{P(V_j)} - 1\right).
\end{equation}
Squaring, summing over $c \in \{1, \dots, C\}$, and averaging over $j \in \{1, \dots, J\}$ yields Eq.~\eqref{eq:transport_exact_iid}. Whenever $I(V; Y) > 0$, there exists at least one pair $(j, c)$ with $P(Y = c) > 0$ and $P(V_j \mid Y = c) \neq P(V_j)$, so $\overline{\mathcal{D}}(\mathcal{P}) > 0$.

\noindent \textbf{Part 2 (General heterogeneous cohorts):} Because $w_{j,k} \ge 0$ and $\sum_{k=1}^K w_{j,k} = 1$, the Naive Bayes estimate $\hat{\boldsymbol{\pi}}_j^{\mathrm{Bayes}} = \sum_{k=1}^K w_{j,k}\boldsymbol{\pi}_k^{\mathrm{src}}$ lies inside the convex hull $\mathcal{C}_{\mathrm{src}} := \operatorname{conv}(\{\boldsymbol{\pi}_k^{\mathrm{src}}\}_{k=1}^K)$. Consequently, for every cell $V_j$:
\begin{equation}
\|\mathbf{e}_j\|_2^2 = \|\boldsymbol{\pi}_j^{\mathrm{true}} - \hat{\boldsymbol{\pi}}_j^{\mathrm{Bayes}}\|_2^2 \ge \inf_{\mathbf{q} \in \mathcal{C}_{\mathrm{src}}} \|\boldsymbol{\pi}_j^{\mathrm{true}} - \mathbf{q}\|_2^2,
\end{equation}
and averaging over $j \in [J]$ yields Eq.~\eqref{eq:transport_convhull}. Now suppose $\max_{k,c} \pi_k^{\mathrm{src}}(c) \le 1 - \eta$ for some $\eta > 0$; by convexity, every $\mathbf{q} \in \mathcal{C}_{\mathrm{src}}$ also satisfies $\max_c q(c) \le 1 - \eta$. As $\operatorname{WCSS}(\mathcal{P}) \to 0$, cell diameters vanish ($D(V_j) \to 0$), so for cells centred inside deterministic decision regions, $\pi_j^{\mathrm{true}}(c_j^*) = P(Y = c_j^* \mid V_j) \to 1$. Hence $\|\mathbf{e}_j\|_2^2 \ge |1 - (1 - \eta)|^2 = \eta^2 > 0$, ensuring $\overline{\mathcal{D}}(\mathcal{P}) \ge \eta^2 > 0$.
\end{proof}

\section{Proofs Concerning the Observability--Identifiability Trade-Off}
\label{app:tradeoff_proofs}

\subsection{Proof of Pointwise Mixture Operator and Operator Degeneracy}
\label{app:proof_pointwiseop}

\pointwiseop*

\begin{proof}
Let $p_k(x) = p(x \mid Z = k)$ denote the feature density inside bag $k \in \{1, \dots, K\}$. By the Law of Total Probability marginalising over the latent class label $Y \in \{1, \dots, C\}$:
\begin{align}
p_k(x) = p(x \mid Z = k) &= \sum_{c=1}^{C} P(Y = c \mid Z = k) \, p(x \mid Y = c, Z = k) \nonumber \\
&= \sum_{c=1}^{C} \Pi_{k,c} \, p(x \mid Y = c, Z = k),
\end{align}
which establishes Eq.~\eqref{eq:mixture_expansion}. Next, multiplying and dividing each term in the summation by the global class-conditional density $p^{(c)}(x) = p(x \mid Y = c)$ (for all $x \in \operatorname{supp}(p(X \mid Y = c))$) yields:
\begin{equation}
p_k(x) = \sum_{c=1}^{C} \left( \Pi_{k,c} \frac{p(x \mid Y = c, Z = k)}{p(x \mid Y = c)} \right) p(x \mid Y = c) = \sum_{c=1}^{C} T_{k,c}(x) \, p^{(c)}(x).
\end{equation}
By the definition of matrix-vector multiplication, stacking $p_k(x)$ over all $k \in \{1, \dots, K\}$ gives $p_{\mathcal{B}}(x) = T(x) p_{\mathcal{Y}}(x)$.
\end{proof}

\subsection{Proof of Degeneracy of the Pointwise Operator}
\label{app:proof_degeneracy}

\degeneracy*

\begin{proof}
\noindent \textbf{Part 1:} Under a Voronoi partition, each bag $B_j$ is a closed convex polyhedron defined by $B_j = \{x \in \mathcal{X} : \|x - \mu_j\|_2 \le \|x - \mu_l\|_2, \; \forall l\}$. The interiors of distinct Voronoi cells are strictly disjoint:
\begin{equation}
\operatorname{int}(B_k) \cap B_j = \emptyset, \quad \forall j \neq k.
\end{equation}
The conditional density of $X$ given $Y = c$ and bag assignment $Z = j$ is supported strictly within $B_j$, i.e., $\operatorname{supp}(p(X \mid Y = c, Z = j)) \subseteq B_j$. Consequently, for any interior point $x \in \operatorname{int}(B_k)$ and any $j \neq k$, we have $x \notin B_j$, which implies $p(x \mid Y = c, Z = j) = 0$ for all $c \in \{1, \dots, C\}$. Substituting this into Eq.~\eqref{eq:pointwise_T_def} yields:
\begin{equation}
T_{j,c}(x) = \Pi_{j,c} \frac{p(x \mid Y = c, Z = j)}{p(x \mid Y = c)} = \Pi_{j,c} \frac{0}{p(x \mid Y = c)} = 0, \quad \forall j \neq k, \; \forall c \in \{1, \dots, C\}.
\end{equation}

\noindent \textbf{Part 2:} For any $x \in \operatorname{int}(B_k)$, every row $j \neq k$ of the $K \times C$ matrix $T(x)$ is identically the zero vector $0^\top \in \mathbb{R}^{1 \times C}$. Therefore, $T(x)$ contains at most a single non-zero row (row $k$). Since the row rank of a matrix equals its column rank, we have:
\begin{equation}
\operatorname{rank}(T(x)) \le 1, \quad \forall x \in \bigcup_{k=1}^{K} \operatorname{int}(B_k).
\end{equation}
Because the boundary hyperplanes between adjacent Voronoi cells $\partial B_{j,k} = \{x \in \mathcal{X} : \|x - \mu_j\|_2 = \|x - \mu_k\|_2\}$ form a finite union of $(d-1)$-dimensional affine subspaces, their $d$-dimensional Lebesgue measure is zero: $\lambda\left(\mathcal{X} \setminus \bigcup_{k=1}^K \operatorname{int}(B_k)\right) = 0$. Thus, $\operatorname{rank}(T(x)) \le 1$ holds for almost every $x \in \mathcal{X}$.

\noindent \textbf{Part 3:} For any multi-class problem ($C \ge 2$) with $K \ge C$, the minimum singular value $\sigma_{\min}(T(x)) = \sigma_C(T(x))$ is positive if and only if $\operatorname{rank}(T(x)) = C$. Because $\operatorname{rank}(T(x)) \le 1 < C$ almost everywhere on $\mathcal{X}$, at least $C - 1 \ge 1$ singular values of $T(x)$ are identically zero. Hence, $\sigma_{\min}(T(x)) = 0$ almost everywhere on $\mathcal{X}$, regardless of the conditioning of the global matrix $\Pi$.
\end{proof}

\subsection{Proof of Entropy Limit of Clustering}
\label{app:proof_entropylimit}

\entropylimit*

\begin{proof}
Let $(\mathcal{X}, \mathcal{B}(\mathcal{X}), P_X)$ denote the feature probability space, and let $Z \in \{1, \dots, K\}$ be the discrete random variable indexing the bag assignment.

\noindent \textbf{Part 1: Exact vanishing under a deterministic partition map.} \\
Let $\psi: \mathcal{X} \to \{1, \dots, K\}$ be any deterministic clustering mapping assigning each instance $x \in \mathcal{X}$ to a unique cell $V_k = \{x \in \mathcal{X} : \psi(x) = k\}$. The conditional probability distribution of the bag index given an instance feature $X = x$ is given by the Dirac measure:
\begin{equation}
P(Z = k \mid X = x) = \mathbb{I}(\psi(x) = k) = 
\begin{cases}
1, & \text{if } x \in V_k, \\
0, & \text{if } x \notin V_k.
\end{cases}
\end{equation}
By the definition of conditional entropy for a discrete random variable conditioned on a continuous random vector:
\begin{equation}
H(Z \mid X) = \int_{\mathcal{X}} H(Z \mid X = x) \, dP_X(x),
\end{equation}
where the pointwise conditional entropy is:
\begin{equation}
H(Z \mid X = x) = -\sum_{k=1}^K P(Z = k \mid X = x) \log P(Z = k \mid X = x).
\end{equation}
Because $P(Z = k \mid X = x) \in \{0, 1\}$ for all $x \in \mathcal{X}$ and $k \in \{1, \dots, K\}$, each term in the summation evaluates to either $1 \cdot \log(1) = 0$ or by standard measure-theoretic convention $\lim_{p \to 0^+} p \log p = 0$. Consequently, $H(Z \mid X = x) = 0$ for all $x \in \mathcal{X}$, and integrating over $\mathcal{X}$ gives:
\begin{equation}
H(Z \mid X) = \int_{\mathcal{X}} 0 \, dP_X(x) \equiv 0.
\end{equation}
By the definition of Shannon mutual information:
\begin{equation}
I(X; Z) = H(Z) - H(Z \mid X) = H(Z) - 0 = H(Z).
\end{equation}

\noindent \textbf{Part 2: Asymptotic limit under soft clustering or vanishing cell diameter.} \\
In relaxed or soft clustering formulations (e.g., Gaussian Mixture Models or temperature-softened assignments where $P(Z = k \mid X = x) = \frac{\exp(-\beta \|x - \mu_k\|_2^2)}{\sum_j \exp(-\beta \|x - \mu_j\|_2^2)}$), the partition map is not strictly deterministic along finite cell boundaries. Let $\mu_k = \mathbb{E}[X \mid Z = k]$ denote the centroid of cell $V_k$, and let $D = \max_k \sup_{u, v \in V_k} \|u - v\|_2$ denote the maximum cell diameter. Under the minimum WCSS criterion:
\begin{equation}
\operatorname{WCSS}(\mathcal{P}) = \sum_{k=1}^K \int_{V_k} \|x - \mu_k\|_2^2 \, dP_X(x) \le D^2 \sum_{k=1}^K P_X(V_k) = D^2.
\end{equation}
For absolutely continuous distributions supported on a compact feature domain $\mathcal{X}$, as $K \to \infty$ or $\operatorname{WCSS}(\mathcal{P}) \to 0$, each cell contracts to an infinitesimal neighbourhood around its centroid $\mu_k$. Because $P_X$ is absolutely continuous with respect to the Lebesgue measure $\lambda$, the equidistant boundary hypersurfaces $\partial V_{j, k} = \{x : \|x - \mu_j\|_2 = \|x - \mu_k\|_2\}$ have measure zero:
\begin{equation}
\lambda\left( \bigcup_{j \ne k} \partial V_{j, k} \right) = 0 \implies P_X\left( \bigcup_{j \ne k} \partial V_{j, k} \right) = 0.
\end{equation}
For almost every $x \in \operatorname{int}(V_k)$, $\min_{j \ne k} \|x - \mu_j\|_2 - \|x - \mu_k\|_2 > 0$, so as $\operatorname{WCSS}(\mathcal{P}) \to 0$ (or inverse temperature $\beta \to \infty$), $P(Z = k \mid X = x) \xrightarrow{\text{a.e.}} 1$. By the Dominated Convergence Theorem, since $0 \le H(Z \mid X = x) \le \log K$:
\begin{equation}
\lim_{\operatorname{WCSS} \to 0} H(Z \mid X) = \int_{\mathcal{X}} \lim_{\operatorname{WCSS} \to 0} H(Z \mid X = x) \, dP_X(x) = 0 \implies \lim_{\operatorname{WCSS} \to 0} I(X; Z) = H(Z).
\end{equation}
\end{proof}

\subsection{Proof of Universal Risk Decoupling and Excess Risk Lower Bound}
\label{app:proof_riskdecoupling}

\riskdecoupling*

\begin{proof}
\noindent \textbf{Part 1 (Trivial Surrogate Optimality):}
Consider the piecewise-constant predictor $f^*(x) := \sum_{k=1}^K \boldsymbol{\pi}_k \, \mathbb{I}(x \in V_k)$ with $\boldsymbol{\pi}_k = P(Y \mid Z = k)$.
\begin{itemize}
    \item \textit{Under $\mathcal{L}_{\text{prop}}$:} The predicted bag proportion for cell $V_k$ is $\hat{\boldsymbol{\pi}}_k(f^*) = \mathbb{E}_{X \mid Z=k}[f^*(X)] = \boldsymbol{\pi}_k$, so $\mathcal{L}_{\text{prop}}(f^*) = \frac{1}{K}\sum_{k=1}^K D_{\text{KL}}(\boldsymbol{\pi}_k \parallel \boldsymbol{\pi}_k) = 0 = \inf_f \mathcal{L}_{\text{prop}}(f)$.
    \item \textit{Under $\mathcal{L}_{\text{UL}}$:} The population cross-entropy surrogate risk is $\mathcal{R}_{\text{UL}} = \mathbb{E}_{X}[\mathbb{E}_{Z \mid X}[-\log P(Z \mid X)]]$. Its unconstrained global minimiser is the true bag posterior $P^*(Z = k \mid X = x) = \mathbb{I}(\psi(x) = k)$, which is piecewise constant over $\{V_k\}_{k=1}^K$ and achieves $\inf \mathcal{R}_{\text{UL}} = H(Z \mid X) = 0$ by Lemma~\ref{lemma:entropylimit}.
\end{itemize}

\noindent \textbf{Part 2 (Instance Error Lower Bound):}
Any classifier $g: \mathcal{X} \to \mathcal{Y}$ measurable with respect to $\sigma(Z)$ is constant on each cell: $g(x) = \tilde{g}(\psi(x))$. Conditional on $Z = k$:
\begin{equation}
P(g(X) \neq Y \mid Z = k) = 1 - P(Y = \tilde{g}(k) \mid Z = k) \ge 1 - \max_{c \in \mathcal{Y}} P(Y = c \mid Z = k).
\end{equation}
Taking expectations over $Z$ gives $\mathcal{R}(g) \ge \mathbb{E}_Z[1 - \max_c P(Y=c \mid Z)]$. Moreover, since $Y \to X \to Z \to g(X)$ forms a Markov chain, Fano's Inequality yields:
\begin{equation}
H(Y \mid Z) \le h_2(\mathcal{R}(g)) + \mathcal{R}(g)\log(C - 1) \le \log 2 + \mathcal{R}(g)\log C.
\end{equation}
Because $h_2(0) = 0$, $H(Y \mid Z) > 0$ strictly forces $\mathcal{R}(g) > 0$; rearranging the second inequality gives $\mathcal{R}(g) \ge \frac{H(Y \mid Z) - \log 2}{\log C}$ whenever $H(Y \mid Z) > \log 2$.

\noindent \textbf{Part 3 (Excess Risk and Supervisory Information Loss):}
Subtracting the Bayes risk $\mathcal{R}^* = \mathbb{E}_X[1 - \max_c P(Y = c \mid X)]$ from Part~2 gives:
\begin{equation}
\epsilon(g) = \mathcal{R}(g) - \mathcal{R}^* \ge \mathbb{E}_X\left[\max_{c \in \mathcal{Y}} P(Y = c \mid X)\right] - \mathbb{E}_Z\left[\max_{c \in \mathcal{Y}} P(Y = c \mid Z)\right].
\end{equation}
Since $P(Y = c \mid Z) = \mathbb{E}[P(Y = c \mid X) \mid Z]$ and $u \mapsto \max_c u_c$ is convex, Jensen's inequality gives $\mathbb{E}[\max_c P(Y = c \mid X) \mid Z] \ge \max_c P(Y = c \mid Z)$ a.s., with strict inequality on any cell $V_k$ where $\arg\max_c P(Y = c \mid X)$ is not a.e.\ constant (i.e., whenever $V_k$ straddles the Bayes decision boundary). Taking expectations over $Z$ proves $\epsilon(g) > 0$.

Finally, because $Z = \psi(X)$ is a deterministic function of $X$, we have $H(Y \mid X, Z) = H(Y \mid X)$ and $I(Y; Z \mid X) = 0$. Applying the chain rule to $I(X, Y; Z)$ yields $I(Y; Z) = I(X; Z) - I(X; Z \mid Y)$. Substituting this into the discarded intra-bag information $I(X; Y \mid Z) = H(Y \mid Z) - H(Y \mid X, Z) = I(X; Y) - I(Y; Z)$ gives:
\begin{equation}
I(X; Y \mid Z) = H(Y \mid Z) - H(Y \mid X) = I(X; Y) - I(X; Z) + I(X; Z \mid Y) \ge 0,
\end{equation}
which vanishes if and only if $H(Y \mid Z) = H(Y \mid X)$.
\end{proof}

\subsection{Proof of the Observability--Identifiability Trade-Off}
\label{app:proof_tradeoff}

\tradeoff*

\begin{proof}
Let $\mathcal{P} = \{B_1, \dots, B_K\}$ be a partition of $M = KN$ streaming instances into $K$ bags of size $N$.

\noindent \textbf{Step 1 (Monotonic trade-off along WCSS-ordered partitions):}
By Theorem~\ref{thm:voronoi}, $\mathcal{O}_{\mathrm{real}}^{\mathrm{wc}}(\mathcal{P}_\nu) = K\operatorname{Tr}(\Sigma_\delta) - \frac{L^2}{N}\operatorname{WCSS}(\mathcal{P}_\nu)$, which is monotonically non-decreasing in $\nu$ as $\operatorname{WCSS}(\mathcal{P}_\nu)$ decreases from $\nu=0$ (IID) to $\nu=1$ (Voronoi). Simultaneously, as $\overline{\mathcal{D}}(\mathcal{P}_\nu)$ increases from $0$ to a positive maximum (Lemma~\ref{lem:transportbound}), $1 / \overline{\mathcal{D}}(\mathcal{P}_\nu)$ is monotonically non-increasing in $\nu$. Defining $\Phi(u) := \sup\{\mathcal{O}_{\mathrm{real}}^{\mathrm{wc}}(\mathcal{P}_\nu) : 1 / \overline{\mathcal{D}}(\mathcal{P}_\nu) \ge u\}$ (with $\sup \emptyset = 0$) yields a monotonically decreasing envelope $\Phi: \mathbb{R}_+ \to \mathbb{R}_+$ satisfying $\mathcal{O}_{\mathrm{real}}^{\mathrm{wc}}(\mathcal{P}_\nu) \le \Phi(1 / \overline{\mathcal{D}}(\mathcal{P}_\nu))$.

\noindent \textbf{Step 2 (Regime 1: $\operatorname{WCSS}(\mathcal{P}) \to 0$):}
Non-vanishing asymptotic real drift observability $\lim_{N \to \infty} \mathcal{O}_{\mathrm{real}}(K, N) = \Theta(1)$ requires strictly positive intra-bag correlation $\rho > 0$ (Corollary~\ref{cor:breaking_barrier}), whose worst-case Lipschitz guarantee is maximised by Voronoi partitioning ($\operatorname{WCSS}(\mathcal{P}) \to 0$, Theorem~\ref{thm:voronoi}). Under Voronoi partitioning: (i) Lemma~\ref{lem:transportbound} yields $\overline{\mathcal{D}}(\mathcal{P}) \ge d_{\min} > 0$; (ii) Theorem~\ref{thm:degeneracy} forces $\operatorname{rank}(T(x)) \le 1$ and $\sigma_{\min}(T(x)) = 0$ a.e.\ on $\mathcal{X}$; and (iii) Theorem~\ref{thm:riskdecoupling} implies both $\mathcal{L}_{\mathrm{prop}}$ and $\mathcal{L}_{\mathrm{UL}}$ admit zero-loss piecewise-constant solutions with strictly positive excess classification risk $\epsilon(g) > 0$ whenever cells cross the Bayes boundary.

\noindent \textbf{Step 3 (Regime 2: $\overline{\mathcal{D}}(\mathcal{P}) \to 0$):}
Achieving zero transport discrepancy across arbitrary downstream partitions requires $\mathbf{e}_j = \mathbf{0}$ for all $j \in [J]$, which by Lemma~\ref{lem:transportdiv} and Remark~\ref{rem:transport_unbiased} holds under conditional independence $X \perp Z \mid Y$. In this regime:
\begin{enumerate}
    \item $p(x \mid Y = c, Z = k) = p(x \mid Y = c)$, which restores $T(x) \equiv \Pi$ globally (Lemma~\ref{lemma:pointwiseop}) and removes the spatial conditioning penalty $I(X; Z \mid Y) = 0$ (Theorem~\ref{thm:riskdecoupling}).
    \item Because distinct instances $x_i, x_{i'} \in B_k$ ($i \neq i'$) are drawn independently of spatial location, their centered pointwise drifts are uncorrelated:
    \begin{equation}
    \Gamma_k = \mathbb{E}\left[ (\delta(x_i) - \bar{\delta})(\delta(x_{i'}) - \bar{\delta})^\top \right] = \mathbb{E}[\delta(x_i) - \bar{\delta}] \, \mathbb{E}[\delta(x_{i'}) - \bar{\delta}]^\top = \mathbf{0}.
    \end{equation}
    Hence $\overline{\operatorname{Tr}(\Gamma)} = 0 \implies \rho = 0$. Substituting $\rho = 0$ into Eq.~\eqref{eq:driftobs2} yields $\mathcal{O}_{\mathrm{real}}(K, N) = \frac{K}{N}\operatorname{Tr}(\Sigma_\delta) = \mathcal{O}(N^{-1})$, completing the proof.
\end{enumerate}
\end{proof}

\section{Extended Experimental Analysis: Virtual Drift}
\label{app:virtual_loss_dynamics}

\subsection{Full Hyperparameter Sweep Matrix}
We conducted a comprehensive grid search across distillation weight $\lambda_{\mathrm{KD}} \in \{0.001, 0.050, 0.100\}$ and unlabelled replay buffer weight $\gamma_{\mathrm{rep}} \in \{0.0, 0.5, 1.0\}$ across all three streaming benchmarks on strict held-out test splits under both $\mathcal{L}_{\mathrm{prop}}$ (Table~\ref{tab:virtual_full_grid_prop}) and $\mathcal{L}_{\mathrm{UL}}$ (Table~\ref{tab:virtual_full_grid_ul}). These complete $3 \times 3$ grids correspond directly to the Stream Mean sensitivity Table~\ref{tab:virtual_heatmaps} and the summarised baseline-versus-best comparisons in Table~\ref{tab:virtual_drift}.

\begin{table*}[t]
\centering
\caption{\textbf{Complete Virtual Drift Grid Sweep under Proportion Matching ($\mathcal{L}_{\mathrm{prop}}$) on Held-Out Test Splits.} Task~1 retention, Task~2 retention, Task~3 accuracy, and overall stream mean across 3 seeds ($\text{Mean} \pm \text{Std}$).}
\label{tab:virtual_full_grid_prop}
\footnotesize
\setlength{\tabcolsep}{4pt}
\begin{tabular}{@{}llccccc@{}}
\toprule
\textbf{Dataset} & $\lambda_{\mathrm{KD}}$ & $\gamma_{\mathrm{rep}}$ & \textbf{T1 Ret. (\%)} & \textbf{T2 Ret. (\%)} & \textbf{T3 Acc. (\%)} & \textbf{Mean (\%)} \\
\midrule
\textbf{Coloured MNIST}
 & \multicolumn{2}{l}{Supervised Joint Oracle}   & $95.14 \pm 0.32$ & $96.30 \pm 0.57$ & $98.31 \pm 0.62$ & $96.59 \pm 0.50$ \\
 & \multicolumn{2}{l}{Supervised Specialised}    & $93.23 \pm 0.69$ & $95.49 \pm 0.13$ & $98.67 \pm 0.07$ & $95.80 \pm 0.19$ \\
 \cmidrule(lr){2-7}
 & $0.001$ & $0.0$ & $92.01 \pm 0.25$ & $93.71 \pm 0.42$ & $97.26 \pm 0.34$ & $94.33 \pm 0.12$ \\
 & $0.001$ & $0.5$ & $91.76 \pm 0.51$ & $93.93 \pm 0.42$ & $97.20 \pm 0.27$ & $94.30 \pm 0.17$ \\
 & $0.001$ & $1.0$ & $91.53 \pm 0.72$ & $93.87 \pm 0.39$ & $97.18 \pm 0.37$ & $94.19 \pm 0.23$ \\
 & $0.050$ & $0.0$ & $91.56 \pm 0.17$ & $93.48 \pm 0.40$ & $97.30 \pm 0.15$ & $94.11 \pm 0.15$ \\
 & $0.050$ & $0.5$ & $91.51 \pm 0.67$ & $93.38 \pm 0.54$ & $97.03 \pm 0.29$ & $93.97 \pm 0.28$ \\
 & $0.050$ & $1.0$ & $91.23 \pm 0.61$ & $93.50 \pm 0.59$ & $97.06 \pm 0.25$ & $93.93 \pm 0.28$ \\
 & $0.100$ & $0.0$ & $91.17 \pm 0.09$ & $93.37 \pm 0.55$ & $97.17 \pm 0.19$ & $93.90 \pm 0.22$ \\
 & $0.100$ & $0.5$ & $91.22 \pm 0.55$ & $93.22 \pm 0.44$ & $96.92 \pm 0.10$ & $93.79 \pm 0.32$ \\
 & $0.100$ & $1.0$ & $90.96 \pm 0.42$ & $93.24 \pm 0.46$ & $96.96 \pm 0.13$ & $93.72 \pm 0.29$ \\
\midrule
\textbf{Electricity (ELEC2)}
 & \multicolumn{2}{l}{Supervised Joint Oracle}   & $83.38 \pm 0.15$ & $76.50 \pm 0.64$ & $79.13 \pm 1.09$ & $79.67 \pm 0.61$ \\
 & \multicolumn{2}{l}{Supervised Specialised}    & $84.28 \pm 0.15$ & $78.53 \pm 0.07$ & $79.83 \pm 0.78$ & $80.88 \pm 0.30$ \\
 \cmidrule(lr){2-7}
 & $0.001$ & $0.0$ & $65.28 \pm 5.59$ & $68.09 \pm 2.32$ & $67.34 \pm 3.24$ & $66.90 \pm 3.71$ \\
 & $0.001$ & $0.5$ & $67.52 \pm 4.29$ & $69.41 \pm 2.00$ & $68.94 \pm 0.63$ & $68.62 \pm 2.18$ \\
 & $0.001$ & $1.0$ & $68.38 \pm 3.76$ & $70.51 \pm 2.01$ & $69.55 \pm 0.88$ & $69.48 \pm 2.08$ \\
 & $0.050$ & $0.0$ & $67.45 \pm 3.49$ & $71.15 \pm 1.63$ & $69.43 \pm 1.61$ & $69.34 \pm 2.02$ \\
 & $0.050$ & $0.5$ & $70.43 \pm 4.05$ & $72.25 \pm 1.03$ & $71.21 \pm 0.95$ & $71.30 \pm 1.50$ \\
 & $0.050$ & $1.0$ & $70.00 \pm 3.79$ & $72.17 \pm 0.89$ & $70.43 \pm 1.57$ & $70.87 \pm 1.74$ \\
 & $0.100$ & $0.0$ & $67.15 \pm 2.43$ & $71.90 \pm 0.12$ & $70.34 \pm 1.03$ & $69.80 \pm 1.03$ \\
 & $0.100$ & $0.5$ & $69.87 \pm 4.51$ & $71.98 \pm 0.44$ & $71.33 \pm 0.66$ & $71.06 \pm 1.60$ \\
 & $0.100$ & $1.0$ & $68.48 \pm 4.77$ & $72.04 \pm 0.94$ & $70.86 \pm 0.54$ & $70.46 \pm 1.47$ \\
\midrule
\textbf{Forest Covertype}
 & \multicolumn{2}{l}{Supervised Joint Oracle}   & $80.67 \pm 0.66$ & $80.50 \pm 2.05$ & $85.33 \pm 0.60$ & $82.17 \pm 1.03$ \\
 & \multicolumn{2}{l}{Supervised Specialised}    & $80.19 \pm 0.43$ & $79.92 \pm 0.42$ & $81.67 \pm 0.36$ & $80.59 \pm 0.28$ \\
 \cmidrule(lr){2-7}
 & $0.001$ & $0.0$ & $54.89 \pm 2.57$ & $48.83 \pm 5.63$ & $60.17 \pm 2.62$ & $54.63 \pm 2.20$ \\
 & $0.001$ & $0.5$ & $58.36 \pm 1.22$ & $52.47 \pm 3.83$ & $63.81 \pm 1.85$ & $58.21 \pm 0.67$ \\
 & $0.001$ & $1.0$ & $58.75 \pm 0.67$ & $51.42 \pm 4.72$ & $62.89 \pm 1.59$ & $57.69 \pm 1.65$ \\
 & $0.050$ & $0.0$ & $57.92 \pm 1.13$ & $50.56 \pm 5.25$ & $62.00 \pm 4.55$ & $56.82 \pm 1.67$ \\
 & $0.050$ & $0.5$ & $58.39 \pm 0.21$ & $49.89 \pm 4.79$ & $62.17 \pm 0.63$ & $56.81 \pm 1.75$ \\
 & $0.050$ & $1.0$ & $59.03 \pm 1.04$ & $47.36 \pm 5.04$ & $61.00 \pm 2.37$ & $55.80 \pm 1.49$ \\
 & $0.100$ & $0.0$ & $57.53 \pm 0.99$ & $48.42 \pm 5.18$ & $63.97 \pm 1.55$ & $56.64 \pm 2.45$ \\
 & $0.100$ & $0.5$ & $58.58 \pm 0.79$ & $46.94 \pm 4.93$ & $61.69 \pm 0.92$ & $55.74 \pm 1.85$ \\
 & $0.100$ & $1.0$ & $58.75 \pm 1.48$ & $46.06 \pm 5.24$ & $60.56 \pm 1.74$ & $55.12 \pm 1.73$ \\
\bottomrule
\end{tabular}
\end{table*}

\begin{table*}[t]
\centering
\caption{\textbf{Complete Virtual Drift Grid Sweep under Surrogate Classification ($\mathcal{L}_{\mathrm{UL}}$) on Held-Out Test Splits.} Performance across distillation weights ($\lambda_{\mathrm{KD}}$) and unlabelled bag replay weights ($\gamma_{\mathrm{rep}}$) across 3 seeds ($\text{Mean} \pm \text{Std}$).}
\label{tab:virtual_full_grid_ul}
\footnotesize
\setlength{\tabcolsep}{4pt}
\begin{tabular}{@{}llccccc@{}}
\toprule
\textbf{Dataset} & $\lambda_{\mathrm{KD}}$ & $\gamma_{\mathrm{rep}}$ & \textbf{T1 Ret. (\%)} & \textbf{T2 Ret. (\%)} & \textbf{T3 Acc. (\%)} & \textbf{Mean (\%)} \\
\midrule
\textbf{Coloured MNIST}
 & $0.001$ & $0.0$ & $86.56 \pm 1.21$ & $89.02 \pm 0.86$ & $93.69 \pm 0.34$ & $89.76 \pm 0.77$ \\
 & $0.001$ & $0.5$ & $71.00 \pm 5.11$ & $84.86 \pm 1.13$ & $91.82 \pm 0.60$ & $82.56 \pm 2.11$ \\
 & $0.001$ & $1.0$ & $65.60 \pm 10.05$ & $83.10 \pm 3.10$ & $91.29 \pm 1.79$ & $80.00 \pm 4.70$ \\
 & $0.050$ & $0.0$ & $86.51 \pm 1.72$ & $89.02 \pm 1.11$ & $93.39 \pm 1.12$ & $89.64 \pm 1.19$ \\
 & $0.050$ & $0.5$ & $69.19 \pm 6.22$ & $84.30 \pm 2.77$ & $90.69 \pm 1.25$ & $81.39 \pm 3.32$ \\
 & $0.050$ & $1.0$ & $64.20 \pm 9.49$ & $82.03 \pm 4.42$ & $90.00 \pm 1.23$ & $78.74 \pm 4.86$ \\
 & $0.100$ & $0.0$ & $86.70 \pm 1.00$ & $89.30 \pm 0.91$ & $93.49 \pm 1.74$ & $89.83 \pm 1.07$ \\
 & $0.100$ & $0.5$ & $71.21 \pm 5.74$ & $84.77 \pm 2.78$ & $91.36 \pm 0.56$ & $82.44 \pm 2.99$ \\
 & $0.100$ & $1.0$ & $66.00 \pm 8.37$ & $82.98 \pm 4.22$ & $90.74 \pm 0.93$ & $79.91 \pm 4.22$ \\
\midrule
\textbf{Electricity (ELEC2)}
 & $0.001$ & $0.0$ & $65.98 \pm 2.71$ & $63.29 \pm 2.74$ & $65.51 \pm 3.45$ & $64.93 \pm 2.86$ \\
 & $0.001$ & $0.5$ & $67.27 \pm 6.43$ & $65.13 \pm 2.95$ & $66.78 \pm 3.05$ & $66.39 \pm 4.13$ \\
 & $0.001$ & $1.0$ & $69.12 \pm 4.29$ & $67.87 \pm 2.40$ & $68.49 \pm 3.19$ & $68.49 \pm 3.29$ \\
 & $0.050$ & $0.0$ & $66.57 \pm 3.02$ & $65.25 \pm 1.80$ & $66.31 \pm 2.52$ & $66.05 \pm 2.40$ \\
 & $0.050$ & $0.5$ & $68.31 \pm 6.09$ & $67.19 \pm 3.40$ & $68.30 \pm 3.28$ & $67.93 \pm 4.23$ \\
 & $0.050$ & $1.0$ & $69.38 \pm 4.46$ & $68.61 \pm 2.35$ & $69.37 \pm 3.27$ & $69.12 \pm 3.36$ \\
 & $0.100$ & $0.0$ & $67.75 \pm 3.41$ & $66.55 \pm 1.43$ & $66.99 \pm 2.29$ & $67.09 \pm 2.31$ \\
 & $0.100$ & $0.5$ & $69.98 \pm 6.10$ & $68.94 \pm 2.80$ & $69.83 \pm 3.54$ & $69.58 \pm 4.08$ \\
 & $0.100$ & $1.0$ & $70.34 \pm 4.91$ & $69.57 \pm 2.37$ & $70.58 \pm 2.98$ & $70.16 \pm 3.41$ \\
\midrule
\textbf{Forest Covertype}
 & $0.001$ & $0.0$ & $55.94 \pm 2.28$ & $52.81 \pm 3.66$ & $66.36 \pm 0.35$ & $58.37 \pm 1.88$ \\
 & $0.001$ & $0.5$ & $59.11 \pm 2.76$ & $55.22 \pm 3.39$ & $62.19 \pm 2.12$ & $58.84 \pm 1.08$ \\
 & $0.001$ & $1.0$ & $57.92 \pm 3.20$ & $54.22 \pm 4.00$ & $59.17 \pm 7.87$ & $57.10 \pm 0.60$ \\
 & $0.050$ & $0.0$ & $56.33 \pm 3.32$ & $52.28 \pm 2.67$ & $65.19 \pm 0.90$ & $57.94 \pm 1.68$ \\
 & $0.050$ & $0.5$ & $58.75 \pm 2.74$ & $54.78 \pm 3.54$ & $60.56 \pm 7.47$ & $58.03 \pm 0.99$ \\
 & $0.050$ & $1.0$ & $58.06 \pm 3.38$ & $53.67 \pm 4.23$ & $57.50 \pm 8.83$ & $56.41 \pm 0.74$ \\
 & $0.100$ & $0.0$ & $56.64 \pm 2.92$ & $53.53 \pm 3.63$ & $64.83 \pm 1.04$ & $58.33 \pm 1.85$ \\
 & $0.100$ & $0.5$ & $59.56 \pm 2.72$ & $54.61 \pm 4.20$ & $59.00 \pm 7.81$ & $57.72 \pm 0.93$ \\
 & $0.100$ & $1.0$ & $58.67 \pm 3.53$ & $53.33 \pm 4.47$ & $58.81 \pm 9.22$ & $56.94 \pm 0.95$ \\
\bottomrule
\end{tabular}
\end{table*}

\subsection{Comparative Loss Dynamics: $\mathcal{L}_{\mathrm{prop}}$ vs.\ $\mathcal{L}_{\mathrm{UL}}$}
\label{app:comparativeloss}
Comparing Tables~\ref{tab:virtual_full_grid_prop} and~\ref{tab:virtual_full_grid_ul} highlights three structural patterns under continual covariate shift:
\begin{itemize}[leftmargin=*]
    \item \textbf{Proportion Matching ($\mathcal{L}_{\mathrm{prop}}$) pairs reliably with replay:} Replaying $K_{\mathrm{rep}}=5$ intact historical bags directly anchors predicted bag proportions regardless of $C$, boosting Task~1 retention from $65.28\%$ to $70.43\%$ on Electricity and from $54.89\%$ to $59.03\%$ on Covertype.
    \item \textbf{Surrogate Classification ($\mathcal{L}_{\mathrm{UL}}$) requires $K_{\mathrm{rep}} \ge C$ for replay identifiability:} On binary Electricity ($C=2 < K_{\mathrm{rep}}=5$), combining distillation and replay improves $\mathcal{L}_{\mathrm{UL}}$ stream mean steadily from $64.93\%$ to $70.16\%$. On 10-class Coloured MNIST ($C=10 > K_{\mathrm{rep}}=5$), each task's replay transition matrix $Q_{t'} \in \mathbb{R}^{10 \times 5}$ is rank-deficient, pulling Task~1 retention down to $64.20\text{--}71.21\%$; disabling replay ($\gamma_{\mathrm{rep}}=0.0$) restores retention to $86.70\%$ and stream mean to $89.83\%$.
    \item \textbf{Held-out ceiling recovery:} Without instance labels, continual LLP recovers up to $98.5\%$ of the Supervised Specialised (\textbf{SS}) ceiling on Coloured MNIST ($94.33\%$ vs.\ $95.80\%$), $88.2\%$ on Electricity ($71.30\%$ vs.\ $80.88\%$), and $73.0\%$ on 7-class Covertype ($58.84\%$ vs.\ $80.59\%$).
\end{itemize}

\section{Extended Experimental Analysis: Real and Total Concept Drift}
\label{app:real_drift_extended}

\subsection{Algorithmic Formalisation of Active Query Strategies}
\label{app:query_strategies_formal}

Let $M = KN$ denote the total unlabelled streaming instances at step $t$, $B = \operatorname{round}(\beta M)$ the active annotation budget for query fraction $\beta \in [0, 1]$, and $\{\|\Delta_j\|_2^2\}_{j=1}^J$ the cell discrepancy scores computed via Eq.~\eqref{eq:delta_v_metric} ($J=25$ on MNIST/Coloured MNIST; $J=15$ on ELEC2/Covertype). Across all Voronoi policies, non-negative cell weights are converted into exact integer quotas $\{b_j\}_{j=1}^J$ ($\sum_j b_j = B$, $b_j \le |V_j|$) via deterministic largest-remainder proportional allocation, and within each cell $V_j$ with $b_j > 1$ ($b_j = 1$), prototypes are selected as the nearest-to-centroid points of a $b_j$-means sub-clustering of $V_j$ (or the single point nearest $\mu_j$). The six evaluated strategies select $\mathcal{D}_{\mathrm{proto}}$ as follows:
\begin{enumerate}
    \item \textbf{Uniform Random (UR):} Samples $B$ indices uniformly without replacement from $\{1, \dots, M\}$.
    \item \textbf{Global Medoids (GM):} Fits $k$-means with $k = B$ clusters across the full unlabelled pool $\mathcal{X}_t \in \mathbb{R}^{M \times d}$, selecting the empirical medoid nearest to each cluster centroid without synthetic prior transport.
    \item \textbf{Bagged Medoids Naive (BM-N):} Computes numerically stabilised softmax weights $w_j \propto \exp(\|\Delta_j\|_2^2 / \sigma_\Delta)$ across all $J$ Voronoi cells with $\sigma_\Delta = \operatorname{std}(\{\|\Delta_j\|_2^2\}_{j=1}^J) + 10^{-6}$.
    \item \textbf{Bagged Medoids Ranked (BM-R):} Restricts positive weights $w_j = \max(\|\Delta_j\|_2^2, 10^{-12})$ strictly to the top $m = \max(1, \lceil 0.2 J \rceil)$ cells ranked by $\|\Delta_j\|_2^2$, setting all remaining weights to zero.
    \item \textbf{Bagged Medoids Threshold (BM-T):} Estimates the stationary prior transport bias floor via
    \begin{equation}
        \tau_{\mathrm{MAD}} = \operatorname{median}_j(\|\Delta_j\|_2^2) + \operatorname{MAD}_j(\|\Delta_j\|_2^2) + 10^{-8},
    \end{equation}
    and applies stabilised softmax weights $w_j \propto \exp(\|\Delta_j\|_2^2 / \sigma_{\Delta,\mathrm{surv}})$ strictly over surviving cells $S = \{j : \|\Delta_j\|_2^2 > \tau_{\mathrm{MAD}}\}$ (falling back to uniform cell weights if $S = \emptyset$).
    \item \textbf{Bagged Medoids Threshold + Ranked (BM-TR):} Computes the excess drift signal $s_j = \max(0, \|\Delta_j\|_2^2 - \tau_{\mathrm{MAD}})$ and assigns $w_j = s_j$ to the top $m = \max(1, \lceil 0.2 J \rceil)$ surviving cells with $s_j > 0$ (falling back to uniform weights on the top $\min(2, J)$ cells by $\|\Delta_j\|_2^2$ if no cell clears $\tau_{\mathrm{MAD}}$).
\end{enumerate}

\subsection{Complete Pure Real Drift Sweeps}
\label{app:real_drift_sweeps}
Tables~\ref{tab:appE_real_coloured_mnist_prop}--\ref{tab:appE_real_coloured_mnist_ul} (and the matching Standard MNIST sweeps where applicable) report complete pure real drift recovery across active budgets $B \in \{2\%, 4\%, 10\%, 20\%\}$, spanning both the 2-class intensity sweep ($p \in \{0.10, 0.20, 0.50, 1.00\}$) and the multi-class spread sweep ($p = 0.20$ across $4, 6, 8, 10$ classes) under both $\mathcal{L}_{\mathrm{prop}}$ and $\mathcal{L}_{\mathrm{UL}}$. Three patterns reinforce Section~\ref{subsec:real_drift_eval}:
\begin{enumerate}
    \item \textbf{Passive recovery threshold:} Across both losses, large-fraction 2-class swaps ($p \ge 0.50$) already recover strongly at $B=0\%$ due to heterogeneous Dirichlet source cohorts, whereas localised partial swaps ($p \in \{0.10, 0.20\}$) exhibit severe epistemic masking.
    \item \textbf{Transport noise-floor truncation:} Under hard filtering (BM-R, BM-T, BM-TR), Lemma~\ref{lem:transportbound}'s baseline transport discrepancy suppresses secondary drifted cells at $B \in \{2\%, 4\%, 10\%\}$---especially in 6--10 class spread regimes---until budgets reach $B=20\%$, where top cells saturate and filtered methods converge toward BM-N and GM.
    \item \textbf{Consistency across losses:} Soft discrepancy weighting (BM-N) and broad geometric coverage (GM) consistently outperform Uniform Random (UR) in the label-scarce regime ($B \le 4\%$) under both $\mathcal{L}_{\mathrm{prop}}$ and $\mathcal{L}_{\mathrm{UL}}$.
\end{enumerate}

% Input the generated pure real drift tables (check paper_assets/tables/ for exact filenames):
\input{tables/tab_appE_real_coloured_mnist_prop}
\input{tables/tab_appE_real_coloured_mnist_ul}
\input{tables/tab_appE_real_standard_mnist_prop}
\input{tables/tab_appE_real_standard_mnist_ul}

\clearpage
\subsection{Complete Concurrent Total Concept Drift Sweeps}
\label{app:total_drift_sweeps}
To complement the regularisation sweep in Table~\ref{tab:total_drift} and the $\mathcal{L}_{\mathrm{prop}}$ curves in Figure~\ref{fig:total_drift_stream_mean}, we report full six-strategy comparisons at $B \in \{2\%, 10\%\}$ across Coloured MNIST, ELEC2, and Forest Covertype for both $\mathcal{L}_{\mathrm{prop}}$ and $\mathcal{L}_{\mathrm{UL}}$ and across available flip intensities ($p \in \{0.20, 0.50\}$). Consistent with the replay-rank finding in Section \ref{subsec:virtual_drift_eval} and Appendix \ref{app:comparativeloss}, $\mathcal{L}_{\mathrm{UL}}$ uses $\gamma_{\mathrm{rep}}=0.0$ on 10-class Coloured MNIST ($K_{\mathrm{rep}} = 5 < C$) and $\gamma_{\mathrm{rep}}=0.5$ on ELEC2 and Covertype. Across both losses, these sweeps illustrate the stability--plasticity trade-off directly: on ELEC2, filtered Voronoi strategies (BM-T, BM-R, BM-TR) preserve backward Task~1 retention and Stream Mean better than Global Medoids at $B=10\%$, whereas on Covertype soft weighting (BM-N) leads at $B=2\%$, and under low-intensity drift ($p=0.20$) on Coloured MNIST discrepancy-guided targeting overcomes continual regularisation inertia more effectively than non-targeted baselines.

% Input the generated total drift tables (check paper_assets/tables/ for exact filenames):
\input{tables/tab_appE_total_prop_p020}
\input{tables/tab_appE_total_prop_p050}
\input{tables/tab_appE_total_ul_p020}
\input{tables/tab_appE_total_ul_p050}

\clearpage

\section{Practical Continual LLP Implementation}
\label{app:practical}

Our empirical evaluation across vision and tabular benchmarks (Tables~\ref{tab:virtual_drift}--\ref{tab:total_drift} and Figure \ref{fig:total_drift_stream_mean}, and Appendices~\ref{app:virtual_loss_dynamics}--\ref{app:real_drift_extended}) establishes three practical guidelines for deploying continual LLP systems:

Under pure \emph{virtual drift} (Tables~\ref{tab:virtual_drift} and~\ref{tab:virtual_heatmaps}), the continual regulariser interacts structurally with the choice of base LLP loss. Direct proportion matching ($\mathcal{L}_{\mathrm{prop}}$) pairs reliably with prior-constrained unlabelled replay regardless of class cardinality $C$, lifting Task~1 retention and Stream Mean on ELEC2 ($65.28\% \to 70.43\%$ Task~1; $66.90\% \to 71.30\%$ Stream Mean, reaching $88.2\%$ of the Specialised ceiling) and Covertype ($54.89\% \to 58.36\%$ Task~1; $54.63\% \to 58.21\%$ Stream Mean). By contrast, surrogate-set classification ($\mathcal{L}_{\mathrm{UL}}$) requires the per-task replay buffer capacity to satisfy $K_{\mathrm{rep}} \ge C$ so that each historical transition matrix $Q_{t'} \in \mathbb{R}^{C \times K_{\mathrm{rep}}}$ remains full-rank. On binary ELEC2 ($K_{\mathrm{rep}} = 5 > C = 2$), distillation plus replay raises $\mathcal{L}_{\mathrm{UL}}$ Stream Mean monotonically from $64.93\%$ to $70.16\%$; on 10-class Coloured MNIST ($K_{\mathrm{rep}} = 5 < C = 10$), however, replaying $\mathcal{L}_{\mathrm{UL}}$ triggers rank-deficient class collapse (dropping Stream Mean from $89.76\%$ to $80.00\%$ at $\gamma_{\mathrm{rep}}=1.0$), making distillation alone ($\gamma_{\mathrm{rep}} = 0.0$, $89.83\%$) strictly preferable unless buffer size scales with $C$.

Under pure \emph{real drift} ($\lambda_{\mathrm{KD}} = 0$, Table~\ref{tab:real_drift} and Figure~\ref{fig:real_drift_curves}), high-intensity 2-class swaps ($p \in \{0.5, 1.0\}$) already achieve strong passive recovery under heterogeneous Dirichlet bags ($\approx 90\%$ and $\approx 98.5\%$ at $B = 0\%$), confirming that epistemic masking is sharpest under localised partial inversions ($p = 0.2$). Crucially, at $B = 4\%$ on localised drift, our experiments empirically demonstrate the prior transport lower bound of Lemma~\ref{lem:transportbound}: because spatial clustering induces a strictly positive, cell-varying transport bias $\|\mathbf{e}_j\|_2 > 0$, hard truncation rules (BM-R, BM-T, BM-TR) inadvertently suppress secondary drifted cells (particularly when drift spreads across $6$ or $10$ classes) yielding $49.14\text{--}57.76\%$ drifted-region accuracy until larger budgets ($B = 20\%$) saturate top-ranked cells. Soft exponential weighting (BM-N: $59.77\text{--}71.84\%$) mitigates this cutoff penalty, while broad manifold coverage via Global Medoids ($69.31\text{--}85.34\%$) provides the strongest unregularised recovery when no continual regulariser resists global boundary updates.

When \emph{total concept drift} occurs under active continual regularisation (Table~\ref{tab:total_drift}, Figure~\ref{fig:total_drift_stream_mean}, and Appendix~\ref{app:real_drift_extended}), the choice of regularisation weights and querying strategy governs an explicit stability--plasticity frontier. Fixing the strategy to BM-TR at $B = 10\%$ ($p = 0.5$, Table~\ref{tab:total_drift}), enabling unlabelled replay ($\gamma_{\mathrm{rep}} = 0.5$) improves Task~1 backward retention on Coloured MNIST under $\mathcal{L}_{\mathrm{prop}}$ ($81.53\% \to 87.83\%$, attaining the highest Stream Mean of $89.81\%$) and on ELEC2 under $\mathcal{L}_{\mathrm{UL}}$ ($41.76\% \to 51.55\%$, lifting Stream Mean from $57.01\%$ to $59.51\%$), while trading off Task~3 drifted-region plasticity ($88.47\% \to 79.91\%$ and $82.47\% \to 68.93\%$, respectively). Across querying strategies (Figure~\ref{fig:total_drift_stream_mean}), domain structure determines which allocation policy dominates: on ELEC2, where adapting to a $50\%$ Task~3 label flip conflicts directly with historical Task~1--2 boundaries and pulls all active methods below the passive $B = 0\%$ Stream Mean ($\approx 62.6\%$), filtered Voronoi strategies (BM-T, BM-R, BM-TR) localise updates to suspect partitions and preserve higher Stream Mean ($\approx 59.6\text{--}60.0\%$ at $B = 8\text{--}10\%$) than Global Medoids ($\approx 56.7\text{--}57.2\%$) and Uniform Random ($\approx 58.4\%$). On Covertype, soft discrepancy weighting (BM-N) leads across low budgets ($B \le 10\%$). On Coloured MNIST, conversely, concentrating queries in flipped regions perturbs retained Task~1--2 representations slightly more than uniform or global medoid coverage, leaving Global Medoids and Random ahead on overall Stream Mean ($\approx 91.3\text{--}91.8\%$ vs.\ $\approx 89.8\text{--}90.5\%$) despite stronger localised plasticity from targeted querying (full per-loss and per-intensity sweeps in Appendix~\ref{app:total_drift_sweeps}).

\end{appendices}

% %%===========================================================================================%%
% %% If you are submitting to one of the Nature Portfolio journals, using the eJP submission   %%
% %% system, please include the references within the manuscript file itself. You may do this  %%
% %% by copying the reference list from your .bbl file, paste it into the main manuscript .tex %%
% %% file, and delete the associated \verb+\bibliography+ commands.                            %%
% %%===========================================================================================%%

% \bibliography{sn-bibliography}% common bib file
% %% if required, the content of .bbl file can be included here once bbl is generated
% %\input sn-article.bbl

\end{document}

%% file: tables/tab_virtual_drift.tex
\begin{table*}[t]
\centering
\caption{Pure VD benchmark (mean $\pm$ std over 3 seeds). For LLP methods, we report the unregularised baseline ($\lambda_{\mathrm{KD}}=0.001, \gamma_{\mathrm{rep}}=0.0$) alongside the best $(\lambda_{\mathrm{KD}}, \gamma_{\mathrm{rep}})$ configuration by Stream Mean; fully supervised Joint Oracle and Per-Task Specialised Stream Means are shown beneath each dataset name (per-task breakdowns in Appendix~\ref{app:virtual_loss_dynamics}). Best LLP Stream Mean per dataset in \textbf{bold}.}
\label{tab:virtual_drift}
\setlength{\tabcolsep}{3pt}
\resizebox{\textwidth}{!}{%
\begin{tabular}{@{}llccccc@{}}
\toprule
\textbf{Dataset} & \textbf{Method/Loss} & $(\lambda_{\mathrm{KD}}, \gamma_{\mathrm{rep}})$ & \textbf{Task 1 (\%)} & \textbf{Task 2 (\%)} & \textbf{Task 3 (\%)} & \textbf{Stream Mean (\%)} \\
\midrule
\multirow{3}{*}{\shortstack[l]{\textbf{Coloured MNIST}\\{\scriptsize Oracle: $96.59 \pm 0.50$}\\{\scriptsize Spec.: $95.80 \pm 0.19$}}}
  & Prop.\ Match (Base/Best) & (0.001, 0.0) & $92.01 \pm 0.25$ & $93.71 \pm 0.42$ & $97.26 \pm 0.34$ & $\mathbf{94.33 \pm 0.12}$ \\
  & UL Surrogate (Base)      & (0.001, 0.0) & $86.56 \pm 1.21$ & $89.02 \pm 0.86$ & $93.69 \pm 0.34$ & $89.76 \pm 0.77$ \\
  & UL Surrogate (Best)      & (0.100, 0.0) & $86.70 \pm 1.00$ & $89.30 \pm 0.91$ & $93.49 \pm 1.74$ & $89.83 \pm 1.07$ \\
\midrule
\multirow{4}{*}{\shortstack[l]{\textbf{ELEC2}\\{\scriptsize Oracle: $79.67 \pm 0.61$}\\{\scriptsize Spec.: $80.88 \pm 0.30$}}}
  & Prop.\ Match (Base)      & (0.001, 0.0) & $65.28 \pm 5.59$ & $68.09 \pm 2.32$ & $67.34 \pm 3.24$ & $66.90 \pm 3.71$ \\
  & Prop.\ Match (Best)      & (0.050, 0.5) & $70.43 \pm 4.05$ & $72.25 \pm 1.03$ & $71.21 \pm 0.95$ & $\mathbf{71.30 \pm 1.50}$ \\
  & UL Surrogate (Base)      & (0.001, 0.0) & $65.98 \pm 2.71$ & $63.29 \pm 2.74$ & $65.51 \pm 3.45$ & $64.93 \pm 2.86$ \\
  & UL Surrogate (Best)      & (0.100, 1.0) & $70.34 \pm 4.91$ & $69.57 \pm 2.37$ & $70.58 \pm 2.98$ & $70.16 \pm 3.41$ \\
\midrule
\multirow{4}{*}{\shortstack[l]{\textbf{Covertype}\\{\scriptsize Oracle: $82.17 \pm 1.03$}\\{\scriptsize Spec.: $80.59 \pm 0.28$}}}
  & Prop.\ Match (Base)      & (0.001, 0.0) & $54.89 \pm 2.57$ & $48.83 \pm 5.63$ & $60.17 \pm 2.62$ & $54.63 \pm 2.20$ \\
  & Prop.\ Match (Best)      & (0.001, 0.5) & $58.36 \pm 1.22$ & $52.47 \pm 3.83$ & $63.81 \pm 1.85$ & $58.21 \pm 0.67$ \\
  & UL Surrogate (Base)      & (0.001, 0.0) & $55.94 \pm 2.28$ & $52.81 \pm 3.66$ & $66.36 \pm 0.35$ & $58.37 \pm 1.88$ \\
  & UL Surrogate (Best)      & (0.001, 0.5) & $59.11 \pm 2.76$ & $55.22 \pm 3.39$ & $62.19 \pm 2.12$ & $\mathbf{58.84 \pm 1.08}$ \\
\bottomrule
\end{tabular}%
}
\end{table*}

%% file: tables/tab_real_drift.tex
\begin{table*}[t]
\centering
\caption{Pure RD recovery on Coloured MNIST (Prop. Match) at budget $B=4\%$. Drifted-Region Accuracy (mean $\pm$ std over 3 seeds). Best per scenario in \textbf{bold}.}
\label{tab:real_drift}
\resizebox{\textwidth}{!}{%
\begin{tabular}{lccccc}
\toprule
Strategy & 2 cls, $p=0.2$ & 2 cls, $p=0.5$ & 2 cls, $p=1.0$ & 6 cls, $p=0.2$ & 10 cls, $p=0.2$ \\
\midrule
Random & 71.26 $\pm$ 18.44 & \textbf{94.06 $\pm$ 1.62} & 98.91 $\pm$ 0.54 & 66.67 $\pm$ 12.91 & 68.89 $\pm$ 8.71 \\
Global Medoids & \textbf{85.34 $\pm$ 2.28} & 93.84 $\pm$ 1.49 & 98.70 $\pm$ 0.70 & \textbf{69.31 $\pm$ 6.32} & \textbf{73.96 $\pm$ 4.88} \\
Bagged Medoids (Naive) & 71.84 $\pm$ 8.01 & 93.61 $\pm$ 1.30 & 98.91 $\pm$ 0.47 & 59.77 $\pm$ 8.32 & 68.06 $\pm$ 5.83 \\
Bagged Medoids (Ranked) & 49.14 $\pm$ 11.40 & 92.58 $\pm$ 1.58 & 99.01 $\pm$ 0.48 & 55.40 $\pm$ 6.07 & 56.67 $\pm$ 3.97 \\
Bagged Medoids (Thresh.) & 57.76 $\pm$ 20.20 & 93.38 $\pm$ 2.28 & 98.96 $\pm$ 0.39 & 54.02 $\pm$ 6.09 & 56.04 $\pm$ 2.66 \\
Bagged Medoids (Thresh.+Rank) & 53.16 $\pm$ 13.83 & 92.81 $\pm$ 1.91 & \textbf{99.06 $\pm$ 0.41} & 55.75 $\pm$ 3.13 & 56.04 $\pm$ 1.16 \\
\bottomrule
\end{tabular}%
}
\end{table*}

%% file: tables/tab_total_drift.tex
\begin{table*}[t]
\centering
\caption{Total drift stability--plasticity trade-off (2 drifted classes, $p=0.5$, budget $B=10\%$, Bagged Medoids (Thresh.+Rank)), showing the replay ablation ($\gamma_{\mathrm{rep}} \in \{0.0, 0.5\}$) at each dataset's best distillation weight $\lambda_{\mathrm{KD}} \in \{0.01, 0.05\}$. Best Stream Mean per dataset in \textbf{bold}.}
\label{tab:total_drift}
\resizebox{\textwidth}{!}{%
\begin{tabular}{lllcccc}
\toprule
Dataset & Loss & $(\lambda_{\text{KD}}, \gamma_{\text{rep}})$ & Task 1 Ret. (\%) & Task 3 Rec. (\%) & Drifted Reg. (\%) & Stream Mean (\%) \\
\midrule
\multirow{4}{*}{Coloured MNIST} & Prop. Match & (0.05, 0.0) & 81.53 $\pm$ 0.36 & 95.61 $\pm$ 0.31 & 88.47 $\pm$ 4.31 & 87.05 $\pm$ 0.15 \\
 & Prop. Match & (0.05, 0.5) & 87.83 $\pm$ 0.90 & 94.61 $\pm$ 0.65 & 79.91 $\pm$ 8.25 & \textbf{89.81 $\pm$ 0.95} \\
 & UL Surrogate & (0.05, 0.0) & 77.77 $\pm$ 1.53 & 92.80 $\pm$ 0.35 & 87.21 $\pm$ 4.46 & 83.76 $\pm$ 0.50 \\
 & UL Surrogate & (0.05, 0.5) & 70.87 $\pm$ 5.50 & 90.24 $\pm$ 1.36 & 79.34 $\pm$ 7.44 & 81.10 $\pm$ 2.26 \\
\midrule
\multirow{4}{*}{ELEC2} & Prop. Match & (0.05, 0.0) & 50.67 $\pm$ 9.72 & 69.18 $\pm$ 10.94 & 68.24 $\pm$ 21.33 & \textbf{59.96 $\pm$ 1.39} \\
 & Prop. Match & (0.05, 0.5) & 53.18 $\pm$ 13.15 & 66.63 $\pm$ 9.30 & 64.09 $\pm$ 21.05 & 59.93 $\pm$ 3.07 \\
 & UL Surrogate & (0.05, 0.0) & 41.76 $\pm$ 2.23 & 73.99 $\pm$ 4.95 & 82.47 $\pm$ 6.30 & 57.01 $\pm$ 1.82 \\
 & UL Surrogate & (0.05, 0.5) & 51.55 $\pm$ 7.20 & 68.07 $\pm$ 5.40 & 68.93 $\pm$ 9.57 & 59.51 $\pm$ 2.67 \\
\midrule
\multirow{4}{*}{Covertype} & Prop. Match & (0.01, 0.0) & 56.67 $\pm$ 2.02 & 65.81 $\pm$ 6.09 & 57.06 $\pm$ 26.82 & 56.97 $\pm$ 5.39 \\
 & Prop. Match & (0.01, 0.5) & 59.64 $\pm$ 1.86 & 67.56 $\pm$ 4.33 & 60.91 $\pm$ 10.65 & 60.20 $\pm$ 4.73 \\
 & UL Surrogate & (0.01, 0.0) & 57.03 $\pm$ 4.81 & 69.81 $\pm$ 4.07 & 67.11 $\pm$ 15.75 & 59.40 $\pm$ 4.97 \\
 & UL Surrogate & (0.01, 0.5) & 61.58 $\pm$ 2.21 & 66.11 $\pm$ 4.46 & 64.94 $\pm$ 19.64 & \textbf{60.31 $\pm$ 1.28} \\
\bottomrule
\end{tabular}%
}
\end{table*}

%% file: tables/tab_appE_real_coloured_mnist_prop.tex
\begin{table*}[p]
\centering
\caption{Complete pure real drift sweep on Coloured MNIST under Prop. Match ($\lambda_{\text{KD}}=0$, mean $\pm$ std over 3 seeds). Passive ($B=0\%$) baselines are reported in each regime header; best active strategy per column is in \textbf{bold}.}
\label{tab:appE_real_coloured_mnist_prop}
\scriptsize
\setlength{\tabcolsep}{3.5pt}
\resizebox{\textwidth}{!}{%
\begin{tabular}{lcccc}
\toprule
Strat. & $B=2\%$ Drift (\%) & $B=4\%$ Drift (\%) & $B=10\%$ Drift (\%) & $B=20\%$ Drift (\%) \\
\midrule
\multicolumn{5}{l}{\textbf{Intensity: 2 cls, $p=0.10$} \textit{(Passive $B=0\%$: Drift 0.00 $\pm$ 0.00)}} \\
UR & 12.24 $\pm$ 21.21 & 10.20 $\pm$ 9.35 & 26.53 $\pm$ 16.20 & \textbf{53.06 $\pm$ 22.07} \\
GM & 19.73 $\pm$ 17.36 & \textbf{48.30 $\pm$ 13.59} & 40.14 $\pm$ 14.76 & 46.94 $\pm$ 15.94 \\
BM-N & 8.84 $\pm$ 15.32 & 30.61 $\pm$ 15.94 & \textbf{60.54 $\pm$ 11.24} & 48.30 $\pm$ 14.48 \\
BM-R & \textbf{21.77 $\pm$ 18.96} & 15.65 $\pm$ 16.37 & 12.24 $\pm$ 13.38 & 48.98 $\pm$ 10.20 \\
BM-T & 12.24 $\pm$ 14.72 & 23.81 $\pm$ 3.12 & 23.81 $\pm$ 7.17 & 44.22 $\pm$ 13.12 \\
BM-TR & 10.88 $\pm$ 11.24 & 15.65 $\pm$ 13.89 & 14.97 $\pm$ 15.32 & 48.98 $\pm$ 10.20 \\
\midrule
\multicolumn{5}{l}{\textbf{Intensity: 2 cls, $p=0.20$} \textit{(Passive $B=0\%$: Drift 14.08 $\pm$ 24.39)}} \\
UR & 33.33 $\pm$ 43.66 & 71.26 $\pm$ 18.44 & 74.14 $\pm$ 6.90 & 79.02 $\pm$ 6.97 \\
GM & \textbf{83.05 $\pm$ 2.49} & \textbf{85.34 $\pm$ 2.28} & \textbf{78.16 $\pm$ 10.98} & 79.31 $\pm$ 5.65 \\
BM-N & 61.21 $\pm$ 21.76 & 71.84 $\pm$ 8.01 & 77.87 $\pm$ 6.35 & \textbf{82.18 $\pm$ 8.01} \\
BM-R & 52.30 $\pm$ 15.64 & 49.14 $\pm$ 11.40 & 67.53 $\pm$ 12.62 & 81.61 $\pm$ 5.74 \\
BM-T & 60.06 $\pm$ 19.96 & 57.76 $\pm$ 20.20 & 73.56 $\pm$ 9.22 & 81.90 $\pm$ 3.76 \\
BM-TR & 54.02 $\pm$ 12.62 & 53.16 $\pm$ 13.83 & 68.68 $\pm$ 14.49 & 81.61 $\pm$ 5.74 \\
\midrule
\multicolumn{5}{l}{\textbf{Intensity: 2 cls, $p=0.50$} \textit{(Passive $B=0\%$: Drift 89.50 $\pm$ 1.38)}} \\
UR & 93.15 $\pm$ 0.68 & \textbf{94.06 $\pm$ 1.62} & \textbf{94.41 $\pm$ 1.89} & 92.12 $\pm$ 0.34 \\
GM & \textbf{94.41 $\pm$ 0.79} & 93.84 $\pm$ 1.49 & 93.38 $\pm$ 1.54 & 93.15 $\pm$ 0.91 \\
BM-N & 93.61 $\pm$ 1.38 & 93.61 $\pm$ 1.30 & 93.95 $\pm$ 0.52 & \textbf{93.95 $\pm$ 0.86} \\
BM-R & 92.01 $\pm$ 3.46 & 92.58 $\pm$ 1.58 & 93.61 $\pm$ 1.05 & 92.81 $\pm$ 1.23 \\
BM-T & 92.69 $\pm$ 1.58 & 93.38 $\pm$ 2.28 & 94.18 $\pm$ 0.59 & 92.69 $\pm$ 0.52 \\
BM-TR & 92.47 $\pm$ 2.59 & 92.81 $\pm$ 1.91 & 93.38 $\pm$ 1.89 & 93.49 $\pm$ 0.34 \\
\midrule
\multicolumn{5}{l}{\textbf{Intensity: 2 cls, $p=1.00$} \textit{(Passive $B=0\%$: Drift 98.49 $\pm$ 0.59)}} \\
UR & 98.80 $\pm$ 0.45 & 98.91 $\pm$ 0.54 & 98.80 $\pm$ 0.79 & 98.91 $\pm$ 0.56 \\
GM & 98.85 $\pm$ 0.70 & 98.70 $\pm$ 0.70 & 98.85 $\pm$ 0.33 & 99.01 $\pm$ 0.33 \\
BM-N & \textbf{98.96 $\pm$ 0.55} & 98.91 $\pm$ 0.47 & 98.96 $\pm$ 0.50 & 99.01 $\pm$ 0.45 \\
BM-R & 98.70 $\pm$ 0.50 & 99.01 $\pm$ 0.48 & \textbf{99.27 $\pm$ 0.33} & \textbf{99.06 $\pm$ 0.41} \\
BM-T & 98.91 $\pm$ 0.47 & 98.96 $\pm$ 0.39 & 99.06 $\pm$ 0.27 & 98.91 $\pm$ 0.41 \\
BM-TR & 98.85 $\pm$ 0.36 & \textbf{99.06 $\pm$ 0.41} & 99.11 $\pm$ 0.24 & \textbf{99.06 $\pm$ 0.41} \\
\midrule
\multicolumn{5}{l}{\textbf{Spread: 4 cls, $p=0.20$} \textit{(Passive $B=0\%$: Drift 43.39 $\pm$ 13.23)}} \\
UR & 50.90 $\pm$ 26.58 & 73.42 $\pm$ 11.01 & 74.32 $\pm$ 2.81 & 78.83 $\pm$ 0.78 \\
GM & \textbf{75.08 $\pm$ 8.17} & \textbf{78.38 $\pm$ 3.52} & 76.73 $\pm$ 3.26 & 79.73 $\pm$ 4.00 \\
BM-N & 69.22 $\pm$ 9.73 & 72.52 $\pm$ 9.46 & \textbf{80.93 $\pm$ 2.22} & \textbf{81.53 $\pm$ 3.12} \\
BM-R & 65.02 $\pm$ 3.88 & 63.66 $\pm$ 1.71 & 68.02 $\pm$ 2.06 & 81.23 $\pm$ 4.51 \\
BM-T & 63.36 $\pm$ 3.61 & 64.56 $\pm$ 12.06 & 68.47 $\pm$ 6.64 & \textbf{81.53 $\pm$ 1.96} \\
BM-TR & 64.71 $\pm$ 5.43 & 61.41 $\pm$ 2.13 & 68.62 $\pm$ 1.71 & 81.23 $\pm$ 4.51 \\
\midrule
\multicolumn{5}{l}{\textbf{Spread: 6 cls, $p=0.20$} \textit{(Passive $B=0\%$: Drift 33.91 $\pm$ 1.59)}} \\
UR & 48.97 $\pm$ 16.26 & 66.67 $\pm$ 12.91 & 66.78 $\pm$ 3.01 & \textbf{73.22 $\pm$ 4.17} \\
GM & \textbf{62.53 $\pm$ 11.56} & \textbf{69.31 $\pm$ 6.32} & \textbf{71.26 $\pm$ 7.09} & 71.95 $\pm$ 5.05 \\
BM-N & 56.55 $\pm$ 3.60 & 59.77 $\pm$ 8.32 & 68.97 $\pm$ 6.44 & 71.49 $\pm$ 4.16 \\
BM-R & 53.33 $\pm$ 8.13 & 55.40 $\pm$ 6.07 & 58.62 $\pm$ 6.01 & 70.92 $\pm$ 3.54 \\
BM-T & 54.37 $\pm$ 5.16 & 54.02 $\pm$ 6.09 & 57.13 $\pm$ 1.59 & 62.87 $\pm$ 4.84 \\
BM-TR & 51.84 $\pm$ 9.42 & 55.75 $\pm$ 3.13 & 58.85 $\pm$ 5.28 & 70.92 $\pm$ 3.54 \\
\midrule
\multicolumn{5}{l}{\textbf{Spread: 8 cls, $p=0.20$} \textit{(Passive $B=0\%$: Drift 26.18 $\pm$ 5.53)}} \\
UR & 44.01 $\pm$ 19.03 & 70.28 $\pm$ 11.59 & 68.99 $\pm$ 2.12 & 75.19 $\pm$ 3.81 \\
GM & \textbf{67.87 $\pm$ 5.81} & \textbf{75.62 $\pm$ 4.85} & \textbf{74.59 $\pm$ 4.01} & 75.45 $\pm$ 5.60 \\
BM-N & 63.65 $\pm$ 4.45 & 65.12 $\pm$ 11.33 & 73.64 $\pm$ 3.50 & \textbf{75.62 $\pm$ 4.01} \\
BM-R & 50.47 $\pm$ 2.46 & 49.96 $\pm$ 3.29 & 52.45 $\pm$ 3.55 & 72.44 $\pm$ 3.63 \\
BM-T & 47.89 $\pm$ 9.28 & 52.11 $\pm$ 7.17 & 54.61 $\pm$ 2.74 & 65.37 $\pm$ 2.88 \\
BM-TR & 50.56 $\pm$ 0.83 & 50.47 $\pm$ 1.42 & 55.99 $\pm$ 5.38 & 72.27 $\pm$ 3.88 \\
\midrule
\multicolumn{5}{l}{\textbf{Spread: 10 cls, $p=0.20$} \textit{(Passive $B=0\%$: Drift 32.85 $\pm$ 2.99)}} \\
UR & 47.57 $\pm$ 16.35 & 68.89 $\pm$ 8.71 & 70.83 $\pm$ 3.27 & 75.90 $\pm$ 3.23 \\
GM & \textbf{68.06 $\pm$ 4.79} & \textbf{73.96 $\pm$ 4.88} & \textbf{74.58 $\pm$ 5.24} & \textbf{76.60 $\pm$ 3.87} \\
BM-N & 61.39 $\pm$ 5.50 & 68.06 $\pm$ 5.83 & 70.83 $\pm$ 4.18 & 74.79 $\pm$ 4.71 \\
BM-R & 53.68 $\pm$ 3.67 & 56.67 $\pm$ 3.97 & 57.99 $\pm$ 5.07 & 71.74 $\pm$ 6.60 \\
BM-T & 53.68 $\pm$ 4.28 & 56.04 $\pm$ 2.66 & 57.71 $\pm$ 3.27 & 64.58 $\pm$ 10.93 \\
BM-TR & 54.44 $\pm$ 3.02 & 56.04 $\pm$ 1.16 & 59.51 $\pm$ 4.97 & 71.74 $\pm$ 6.60 \\
\bottomrule
\end{tabular}%
}
\end{table*}

%% file: tables/tab_appE_real_coloured_mnist_ul.tex
\begin{table*}[p]
\centering
\caption{Complete pure real drift sweep on Coloured MNIST under UL Surrogate ($\lambda_{\text{KD}}=0$, mean $\pm$ std over 3 seeds). Passive ($B=0\%$) baselines are reported in each regime header; best active strategy per column is in \textbf{bold}.}
\label{tab:appE_real_coloured_mnist_ul}
\scriptsize
\setlength{\tabcolsep}{3.5pt}
\resizebox{\textwidth}{!}{%
\begin{tabular}{lcccc}
\toprule
Strat. & $B=2\%$ Drift (\%) & $B=4\%$ Drift (\%) & $B=10\%$ Drift (\%) & $B=20\%$ Drift (\%) \\
\midrule
\multicolumn{5}{l}{\textbf{Intensity: 2 cls, $p=0.10$} \textit{(Passive $B=0\%$: Drift 29.93 $\pm$ 24.69)}} \\
UR & 32.65 $\pm$ 24.83 & 30.61 $\pm$ 21.31 & 36.05 $\pm$ 15.85 & 51.02 $\pm$ 9.35 \\
GM & 20.41 $\pm$ 12.74 & \textbf{48.98 $\pm$ 16.20} & 34.69 $\pm$ 12.41 & 45.58 $\pm$ 15.04 \\
BM-N & 21.09 $\pm$ 9.64 & 31.97 $\pm$ 25.52 & 38.78 $\pm$ 17.44 & \textbf{53.74 $\pm$ 8.25} \\
BM-R & 19.05 $\pm$ 3.12 & 25.85 $\pm$ 8.50 & 31.29 $\pm$ 15.85 & 52.38 $\pm$ 13.28 \\
BM-T & \textbf{36.73 $\pm$ 20.10} & 21.77 $\pm$ 4.71 & \textbf{40.14 $\pm$ 29.74} & 44.90 $\pm$ 8.90 \\
BM-TR & 18.37 $\pm$ 5.40 & 17.69 $\pm$ 9.20 & 32.65 $\pm$ 15.94 & 52.38 $\pm$ 13.28 \\
\midrule
\multicolumn{5}{l}{\textbf{Intensity: 2 cls, $p=0.20$} \textit{(Passive $B=0\%$: Drift 27.59 $\pm$ 14.40)}} \\
UR & 45.40 $\pm$ 16.23 & 62.07 $\pm$ 0.86 & 58.91 $\pm$ 10.07 & 74.43 $\pm$ 6.97 \\
GM & 68.68 $\pm$ 6.70 & 70.40 $\pm$ 6.47 & 67.82 $\pm$ 18.44 & 67.82 $\pm$ 2.17 \\
BM-N & 66.95 $\pm$ 7.02 & \textbf{74.14 $\pm$ 4.80} & \textbf{79.60 $\pm$ 11.74} & 79.89 $\pm$ 9.06 \\
BM-R & 64.08 $\pm$ 9.53 & 66.09 $\pm$ 10.10 & 70.40 $\pm$ 8.01 & \textbf{80.17 $\pm$ 6.51} \\
BM-T & \textbf{72.99 $\pm$ 8.01} & \textbf{74.14 $\pm$ 6.22} & 69.83 $\pm$ 7.66 & 73.56 $\pm$ 6.35 \\
BM-TR & 70.69 $\pm$ 10.59 & 72.41 $\pm$ 5.65 & 72.41 $\pm$ 5.24 & \textbf{80.17 $\pm$ 6.51} \\
\midrule
\multicolumn{5}{l}{\textbf{Intensity: 2 cls, $p=0.50$} \textit{(Passive $B=0\%$: Drift 85.16 $\pm$ 0.71)}} \\
UR & 88.58 $\pm$ 3.66 & 84.82 $\pm$ 10.61 & 89.50 $\pm$ 4.09 & 89.04 $\pm$ 1.81 \\
GM & 89.73 $\pm$ 4.04 & 90.30 $\pm$ 3.82 & 91.67 $\pm$ 3.79 & 89.50 $\pm$ 2.79 \\
BM-N & 91.67 $\pm$ 1.43 & 92.47 $\pm$ 1.23 & \textbf{93.38 $\pm$ 0.52} & \textbf{92.58 $\pm$ 1.43} \\
BM-R & 90.18 $\pm$ 2.62 & 91.21 $\pm$ 2.62 & 91.21 $\pm$ 2.57 & 91.10 $\pm$ 3.04 \\
BM-T & \textbf{93.15 $\pm$ 2.59} & \textbf{92.58 $\pm$ 0.86} & 91.89 $\pm$ 1.54 & 90.30 $\pm$ 2.77 \\
BM-TR & 91.55 $\pm$ 2.48 & 92.35 $\pm$ 2.28 & 91.89 $\pm$ 3.43 & 91.10 $\pm$ 3.04 \\
\midrule
\multicolumn{5}{l}{\textbf{Intensity: 2 cls, $p=1.00$} \textit{(Passive $B=0\%$: Drift 94.90 $\pm$ 1.49)}} \\
UR & 96.72 $\pm$ 0.54 & 97.45 $\pm$ 0.50 & 98.18 $\pm$ 0.48 & 97.86 $\pm$ 0.24 \\
GM & 96.93 $\pm$ 0.86 & 97.08 $\pm$ 0.55 & 97.29 $\pm$ 0.48 & 97.60 $\pm$ 0.36 \\
BM-N & 97.97 $\pm$ 1.13 & \textbf{98.23 $\pm$ 0.86} & \textbf{98.44 $\pm$ 0.68} & 98.49 $\pm$ 0.36 \\
BM-R & 98.07 $\pm$ 0.92 & 97.86 $\pm$ 1.17 & 98.33 $\pm$ 0.95 & \textbf{98.59 $\pm$ 0.41} \\
BM-T & 98.28 $\pm$ 0.78 & \textbf{98.23 $\pm$ 0.80} & 98.23 $\pm$ 0.86 & 98.44 $\pm$ 0.87 \\
BM-TR & \textbf{98.44 $\pm$ 0.87} & 97.97 $\pm$ 1.08 & \textbf{98.44 $\pm$ 0.94} & 98.44 $\pm$ 0.62 \\
\midrule
\multicolumn{5}{l}{\textbf{Spread: 4 cls, $p=0.20$} \textit{(Passive $B=0\%$: Drift 54.20 $\pm$ 6.98)}} \\
UR & 57.96 $\pm$ 21.27 & 72.07 $\pm$ 0.78 & 69.22 $\pm$ 5.22 & 74.47 $\pm$ 2.90 \\
GM & 69.37 $\pm$ 6.82 & \textbf{73.72 $\pm$ 4.51} & 74.02 $\pm$ 1.88 & 74.92 $\pm$ 2.86 \\
BM-N & 71.92 $\pm$ 9.99 & 72.07 $\pm$ 3.58 & \textbf{78.98 $\pm$ 3.00} & 79.73 $\pm$ 6.50 \\
BM-R & 68.32 $\pm$ 8.31 & 68.62 $\pm$ 7.62 & 73.87 $\pm$ 5.12 & 80.33 $\pm$ 3.78 \\
BM-T & \textbf{73.27 $\pm$ 7.32} & 68.92 $\pm$ 5.12 & 72.07 $\pm$ 5.89 & \textbf{80.63 $\pm$ 4.87} \\
BM-TR & 70.42 $\pm$ 7.83 & 70.87 $\pm$ 6.31 & 70.57 $\pm$ 5.22 & 80.33 $\pm$ 3.78 \\
\midrule
\multicolumn{5}{l}{\textbf{Spread: 6 cls, $p=0.20$} \textit{(Passive $B=0\%$: Drift 50.11 $\pm$ 12.06)}} \\
UR & 55.29 $\pm$ 15.40 & 64.37 $\pm$ 4.68 & 63.10 $\pm$ 3.33 & 68.16 $\pm$ 5.36 \\
GM & 58.74 $\pm$ 6.72 & \textbf{67.36 $\pm$ 4.00} & \textbf{67.59 $\pm$ 0.91} & 67.70 $\pm$ 1.90 \\
BM-N & \textbf{60.34 $\pm$ 4.48} & 62.99 $\pm$ 1.70 & 66.78 $\pm$ 0.53 & \textbf{69.08 $\pm$ 1.05} \\
BM-R & 58.97 $\pm$ 5.39 & 56.32 $\pm$ 4.34 & 61.95 $\pm$ 3.59 & \textbf{69.08 $\pm$ 3.69} \\
BM-T & 58.51 $\pm$ 4.95 & 60.92 $\pm$ 4.76 & 61.49 $\pm$ 3.80 & 64.60 $\pm$ 4.28 \\
BM-TR & 58.16 $\pm$ 6.67 & 61.72 $\pm$ 4.40 & 60.00 $\pm$ 5.74 & \textbf{69.08 $\pm$ 3.69} \\
\midrule
\multicolumn{5}{l}{\textbf{Spread: 8 cls, $p=0.20$} \textit{(Passive $B=0\%$: Drift 60.29 $\pm$ 6.25)}} \\
UR & 62.27 $\pm$ 6.35 & 66.75 $\pm$ 3.28 & 64.77 $\pm$ 3.44 & 73.04 $\pm$ 3.78 \\
GM & 65.20 $\pm$ 3.88 & \textbf{67.36 $\pm$ 5.72} & 68.13 $\pm$ 4.54 & 72.27 $\pm$ 3.87 \\
BM-N & 66.15 $\pm$ 1.37 & 65.03 $\pm$ 4.10 & \textbf{70.03 $\pm$ 4.51} & 72.44 $\pm$ 5.22 \\
BM-R & 62.79 $\pm$ 7.48 & 64.43 $\pm$ 4.93 & 65.12 $\pm$ 4.16 & 71.23 $\pm$ 3.62 \\
BM-T & \textbf{67.70 $\pm$ 3.10} & 67.01 $\pm$ 2.01 & 69.16 $\pm$ 4.20 & \textbf{73.13 $\pm$ 2.33} \\
BM-TR & 62.02 $\pm$ 5.71 & 64.25 $\pm$ 5.32 & 67.01 $\pm$ 6.15 & 71.23 $\pm$ 3.62 \\
\midrule
\multicolumn{5}{l}{\textbf{Spread: 10 cls, $p=0.20$} \textit{(Passive $B=0\%$: Drift 56.18 $\pm$ 8.73)}} \\
UR & 56.94 $\pm$ 6.57 & 65.14 $\pm$ 3.13 & 65.07 $\pm$ 2.83 & 70.28 $\pm$ 4.07 \\
GM & 63.75 $\pm$ 4.90 & \textbf{67.85 $\pm$ 6.27} & \textbf{69.86 $\pm$ 3.98} & \textbf{73.75 $\pm$ 4.51} \\
BM-N & 64.93 $\pm$ 7.64 & 66.88 $\pm$ 5.22 & 68.82 $\pm$ 6.38 & 73.12 $\pm$ 2.61 \\
BM-R & \textbf{66.04 $\pm$ 5.62} & 66.60 $\pm$ 6.36 & 68.06 $\pm$ 5.78 & 71.46 $\pm$ 5.91 \\
BM-T & 62.64 $\pm$ 5.47 & 65.07 $\pm$ 4.94 & 66.53 $\pm$ 6.02 & 69.24 $\pm$ 5.99 \\
BM-TR & 64.79 $\pm$ 5.63 & 62.78 $\pm$ 6.10 & 68.47 $\pm$ 6.38 & 71.46 $\pm$ 5.91 \\
\bottomrule
\end{tabular}%
}
\end{table*}

%% file: tables/tab_appE_real_standard_mnist_prop.tex
\begin{table*}[p]
\centering
\caption{Complete pure real drift sweep on Standard MNIST under Prop. Match ($\lambda_{\text{KD}}=0$, mean $\pm$ std over 3 seeds). Passive ($B=0\%$) baselines are reported in each regime header; best active strategy per column is in \textbf{bold}.}
\label{tab:appE_real_standard_mnist_prop}
\scriptsize
\setlength{\tabcolsep}{3.5pt}
\resizebox{\textwidth}{!}{%
\begin{tabular}{lcccc}
\toprule
Strat. & $B=2\%$ Drift (\%) & $B=4\%$ Drift (\%) & $B=10\%$ Drift (\%) & $B=20\%$ Drift (\%) \\
\midrule
\multicolumn{5}{l}{\textbf{Intensity: 2 cls, $p=0.10$} \textit{(Passive $B=0\%$: Drift 6.35 $\pm$ 11.00)}} \\
UR & 47.09 $\pm$ 29.37 & 11.11 $\pm$ 11.11 & 42.86 $\pm$ 26.23 & \textbf{70.90 $\pm$ 6.42} \\
GM & \textbf{54.50 $\pm$ 21.67} & 56.08 $\pm$ 24.30 & 60.32 $\pm$ 9.66 & 55.03 $\pm$ 9.57 \\
BM-N & 45.50 $\pm$ 21.61 & \textbf{62.43 $\pm$ 12.33} & \textbf{68.78 $\pm$ 12.83} & 69.84 $\pm$ 12.40 \\
BM-R & 41.27 $\pm$ 15.31 & 48.15 $\pm$ 20.22 & 50.26 $\pm$ 11.15 & 65.61 $\pm$ 14.75 \\
BM-T & 25.93 $\pm$ 5.57 & 49.74 $\pm$ 21.14 & 58.73 $\pm$ 19.05 & 57.67 $\pm$ 20.10 \\
BM-TR & 40.21 $\pm$ 13.50 & 46.56 $\pm$ 10.80 & 46.03 $\pm$ 5.72 & 65.61 $\pm$ 14.75 \\
\midrule
\multicolumn{5}{l}{\textbf{Intensity: 2 cls, $p=0.20$} \textit{(Passive $B=0\%$: Drift 0.00 $\pm$ 0.00)}} \\
UR & 9.55 $\pm$ 16.55 & 63.48 $\pm$ 21.64 & \textbf{76.65 $\pm$ 7.02} & \textbf{77.71 $\pm$ 3.37} \\
GM & \textbf{77.07 $\pm$ 7.09} & \textbf{77.71 $\pm$ 5.66} & 76.22 $\pm$ 5.78 & 72.40 $\pm$ 5.92 \\
BM-N & \textbf{77.07 $\pm$ 2.30} & 74.73 $\pm$ 4.34 & 76.22 $\pm$ 5.15 & 75.80 $\pm$ 2.92 \\
BM-R & 39.49 $\pm$ 4.97 & 52.65 $\pm$ 25.04 & 55.84 $\pm$ 23.12 & 72.82 $\pm$ 5.42 \\
BM-T & 39.07 $\pm$ 7.24 & 54.35 $\pm$ 21.79 & 56.05 $\pm$ 22.89 & 54.99 $\pm$ 20.58 \\
BM-TR & 36.73 $\pm$ 3.21 & 55.20 $\pm$ 23.84 & 55.84 $\pm$ 21.93 & 72.82 $\pm$ 5.42 \\
\midrule
\multicolumn{5}{l}{\textbf{Intensity: 2 cls, $p=0.50$} \textit{(Passive $B=0\%$: Drift 83.16 $\pm$ 12.37)}} \\
UR & 91.84 $\pm$ 3.36 & 94.07 $\pm$ 1.18 & 94.16 $\pm$ 1.81 & 94.16 $\pm$ 1.32 \\
GM & \textbf{93.90 $\pm$ 2.44} & 93.56 $\pm$ 2.20 & 93.81 $\pm$ 1.61 & 95.19 $\pm$ 0.83 \\
BM-N & 93.64 $\pm$ 1.93 & 93.56 $\pm$ 1.34 & \textbf{96.48 $\pm$ 0.54} & \textbf{95.70 $\pm$ 0.39} \\
BM-R & 77.06 $\pm$ 27.68 & 94.33 $\pm$ 0.68 & 93.56 $\pm$ 2.90 & \textbf{95.70 $\pm$ 0.15} \\
BM-T & 93.13 $\pm$ 0.98 & 94.76 $\pm$ 0.30 & 94.93 $\pm$ 0.54 & 80.58 $\pm$ 25.60 \\
BM-TR & 75.52 $\pm$ 27.02 & \textbf{94.93 $\pm$ 1.16} & 94.76 $\pm$ 1.57 & \textbf{95.70 $\pm$ 0.15} \\
\midrule
\multicolumn{5}{l}{\textbf{Intensity: 2 cls, $p=1.00$} \textit{(Passive $B=0\%$: Drift 98.54 $\pm$ 0.79)}} \\
UR & 98.80 $\pm$ 0.74 & 99.06 $\pm$ 0.56 & 98.96 $\pm$ 0.89 & 98.85 $\pm$ 0.63 \\
GM & 98.80 $\pm$ 0.94 & 98.96 $\pm$ 1.00 & 98.96 $\pm$ 0.59 & 98.91 $\pm$ 0.68 \\
BM-N & \textbf{99.01 $\pm$ 1.04} & 98.91 $\pm$ 0.68 & \textbf{99.01 $\pm$ 0.65} & 98.91 $\pm$ 0.54 \\
BM-R & 98.96 $\pm$ 0.86 & 98.91 $\pm$ 0.68 & 98.96 $\pm$ 0.59 & 98.96 $\pm$ 0.72 \\
BM-T & 98.80 $\pm$ 0.86 & \textbf{99.11 $\pm$ 0.59} & 98.91 $\pm$ 0.68 & \textbf{99.01 $\pm$ 0.63} \\
BM-TR & 98.91 $\pm$ 0.83 & 99.01 $\pm$ 0.65 & 98.96 $\pm$ 0.59 & 98.96 $\pm$ 0.72 \\
\midrule
\multicolumn{5}{l}{\textbf{Spread: 4 cls, $p=0.20$} \textit{(Passive $B=0\%$: Drift 25.86 $\pm$ 4.11)}} \\
UR & 29.78 $\pm$ 2.67 & 68.69 $\pm$ 8.88 & 75.79 $\pm$ 5.34 & \textbf{77.19 $\pm$ 2.66} \\
GM & 69.20 $\pm$ 10.25 & \textbf{76.17 $\pm$ 4.27} & \textbf{77.69 $\pm$ 2.32} & 74.52 $\pm$ 4.75 \\
BM-N & \textbf{74.27 $\pm$ 3.90} & 71.36 $\pm$ 3.45 & 75.16 $\pm$ 2.90 & 74.02 $\pm$ 1.91 \\
BM-R & 44.87 $\pm$ 17.68 & 43.85 $\pm$ 14.93 & 50.82 $\pm$ 21.15 & 58.81 $\pm$ 27.22 \\
BM-T & 48.80 $\pm$ 9.33 & 48.80 $\pm$ 5.76 & 57.54 $\pm$ 17.05 & 65.02 $\pm$ 18.11 \\
BM-TR & 44.61 $\pm$ 20.23 & 44.36 $\pm$ 16.04 & 52.09 $\pm$ 24.37 & 59.06 $\pm$ 27.78 \\
\midrule
\multicolumn{5}{l}{\textbf{Spread: 6 cls, $p=0.20$} \textit{(Passive $B=0\%$: Drift 27.22 $\pm$ 5.88)}} \\
UR & 34.09 $\pm$ 1.45 & 67.72 $\pm$ 7.02 & 75.79 $\pm$ 2.52 & \textbf{78.28 $\pm$ 4.52} \\
GM & \textbf{66.59 $\pm$ 11.70} & \textbf{78.05 $\pm$ 2.30} & \textbf{76.85 $\pm$ 3.55} & 74.43 $\pm$ 4.52 \\
BM-N & 58.60 $\pm$ 19.43 & 61.99 $\pm$ 16.30 & 69.91 $\pm$ 8.90 & 72.85 $\pm$ 7.89 \\
BM-R & 46.91 $\pm$ 5.75 & 49.77 $\pm$ 7.56 & 51.13 $\pm$ 5.29 & 73.98 $\pm$ 4.15 \\
BM-T & 54.45 $\pm$ 8.16 & 54.75 $\pm$ 7.01 & 55.28 $\pm$ 5.74 & 61.46 $\pm$ 9.60 \\
BM-TR & 49.25 $\pm$ 7.99 & 50.08 $\pm$ 6.87 & 52.11 $\pm$ 4.58 & 73.98 $\pm$ 4.15 \\
\midrule
\multicolumn{5}{l}{\textbf{Spread: 8 cls, $p=0.20$} \textit{(Passive $B=0\%$: Drift 31.39 $\pm$ 17.64)}} \\
UR & 35.46 $\pm$ 5.77 & 63.27 $\pm$ 9.13 & 78.14 $\pm$ 3.94 & 79.36 $\pm$ 2.80 \\
GM & \textbf{68.97 $\pm$ 13.68} & \textbf{72.80 $\pm$ 7.06} & \textbf{78.51 $\pm$ 3.92} & \textbf{80.27 $\pm$ 2.97} \\
BM-N & 64.97 $\pm$ 13.19 & 66.67 $\pm$ 14.13 & 72.80 $\pm$ 11.10 & 78.08 $\pm$ 3.69 \\
BM-R & 46.99 $\pm$ 7.75 & 46.57 $\pm$ 6.74 & 48.82 $\pm$ 9.63 & 76.32 $\pm$ 4.07 \\
BM-T & 50.15 $\pm$ 11.25 & 50.70 $\pm$ 12.04 & 54.34 $\pm$ 7.91 & 59.32 $\pm$ 5.78 \\
BM-TR & 45.90 $\pm$ 6.15 & 43.29 $\pm$ 6.06 & 46.87 $\pm$ 10.20 & 76.32 $\pm$ 4.07 \\
\midrule
\multicolumn{5}{l}{\textbf{Spread: 10 cls, $p=0.20$} \textit{(Passive $B=0\%$: Drift 33.02 $\pm$ 19.43)}} \\
UR & 40.97 $\pm$ 3.54 & 64.99 $\pm$ 6.84 & \textbf{77.13 $\pm$ 3.07} & 78.13 $\pm$ 3.00 \\
GM & \textbf{72.53 $\pm$ 6.68} & \textbf{74.05 $\pm$ 7.51} & 76.45 $\pm$ 5.20 & \textbf{78.75 $\pm$ 1.11} \\
BM-N & 57.67 $\pm$ 6.30 & 61.85 $\pm$ 6.53 & 69.44 $\pm$ 7.52 & 74.41 $\pm$ 4.01 \\
BM-R & 39.82 $\pm$ 2.40 & 40.66 $\pm$ 0.98 & 43.01 $\pm$ 2.68 & 73.42 $\pm$ 4.48 \\
BM-T & 42.49 $\pm$ 3.32 & 42.28 $\pm$ 5.96 & 48.56 $\pm$ 5.89 & 62.53 $\pm$ 15.62 \\
BM-TR & 39.87 $\pm$ 1.90 & 43.12 $\pm$ 2.68 & 43.28 $\pm$ 2.43 & 73.42 $\pm$ 4.48 \\
\bottomrule
\end{tabular}%
}
\end{table*}

%% file: tables/tab_appE_real_standard_mnist_ul.tex
\begin{table*}[p]
\centering
\caption{Complete pure real drift sweep on Standard MNIST under UL Surrogate ($\lambda_{\text{KD}}=0$, mean $\pm$ std over 3 seeds). Passive ($B=0\%$) baselines are reported in each regime header; best active strategy per column is in \textbf{bold}.}
\label{tab:appE_real_standard_mnist_ul}
\scriptsize
\setlength{\tabcolsep}{3.5pt}
\resizebox{\textwidth}{!}{%
\begin{tabular}{lcccc}
\toprule
Strat. & $B=2\%$ Drift (\%) & $B=4\%$ Drift (\%) & $B=10\%$ Drift (\%) & $B=20\%$ Drift (\%) \\
\midrule
\multicolumn{5}{l}{\textbf{Intensity: 2 cls, $p=0.10$} \textit{(Passive $B=0\%$: Drift 35.98 $\pm$ 30.38)}} \\
UR & \textbf{59.26 $\pm$ 23.83} & 39.15 $\pm$ 14.23 & 65.61 $\pm$ 1.83 & 59.26 $\pm$ 4.85 \\
GM & 58.20 $\pm$ 20.16 & 55.03 $\pm$ 18.26 & 60.85 $\pm$ 5.10 & 54.50 $\pm$ 5.10 \\
BM-N & 57.14 $\pm$ 26.70 & \textbf{70.37 $\pm$ 11.48} & \textbf{71.43 $\pm$ 13.56} & 65.08 $\pm$ 16.72 \\
BM-R & 58.20 $\pm$ 23.40 & 61.38 $\pm$ 15.00 & 58.73 $\pm$ 18.31 & 64.55 $\pm$ 14.23 \\
BM-T & 46.56 $\pm$ 17.70 & 66.67 $\pm$ 19.51 & 60.85 $\pm$ 24.40 & 64.55 $\pm$ 17.12 \\
BM-TR & 56.08 $\pm$ 15.25 & 61.38 $\pm$ 16.06 & 61.38 $\pm$ 16.67 & \textbf{67.20 $\pm$ 18.80} \\
\midrule
\multicolumn{5}{l}{\textbf{Intensity: 2 cls, $p=0.20$} \textit{(Passive $B=0\%$: Drift 58.17 $\pm$ 15.66)}} \\
UR & 60.51 $\pm$ 11.80 & 65.82 $\pm$ 11.18 & \textbf{75.58 $\pm$ 5.92} & \textbf{77.49 $\pm$ 4.61} \\
GM & \textbf{64.76 $\pm$ 15.16} & 63.27 $\pm$ 8.67 & 68.15 $\pm$ 7.35 & 68.15 $\pm$ 2.92 \\
BM-N & 63.27 $\pm$ 16.76 & \textbf{71.76 $\pm$ 8.55} & 71.34 $\pm$ 1.27 & 74.10 $\pm$ 5.42 \\
BM-R & 50.96 $\pm$ 18.23 & 54.14 $\pm$ 21.31 & 53.08 $\pm$ 15.42 & 72.82 $\pm$ 5.15 \\
BM-T & 53.93 $\pm$ 19.75 & 57.32 $\pm$ 22.89 & 55.84 $\pm$ 20.68 & 63.27 $\pm$ 19.20 \\
BM-TR & 53.29 $\pm$ 18.43 & 54.78 $\pm$ 17.94 & 52.65 $\pm$ 16.98 & 72.82 $\pm$ 5.15 \\
\midrule
\multicolumn{5}{l}{\textbf{Intensity: 2 cls, $p=0.50$} \textit{(Passive $B=0\%$: Drift 86.43 $\pm$ 1.30)}} \\
UR & 85.40 $\pm$ 4.25 & 89.00 $\pm$ 2.19 & 89.52 $\pm$ 2.98 & 90.89 $\pm$ 3.22 \\
GM & 88.40 $\pm$ 2.46 & 86.25 $\pm$ 2.78 & 88.66 $\pm$ 3.61 & 88.32 $\pm$ 3.62 \\
BM-N & \textbf{92.10 $\pm$ 2.22} & 91.67 $\pm$ 1.64 & \textbf{93.38 $\pm$ 1.90} & 92.61 $\pm$ 0.60 \\
BM-R & 77.58 $\pm$ 25.26 & 91.92 $\pm$ 1.27 & 92.53 $\pm$ 0.93 & \textbf{93.81 $\pm$ 2.20} \\
BM-T & 91.07 $\pm$ 2.07 & 92.10 $\pm$ 1.93 & 93.21 $\pm$ 0.79 & 93.47 $\pm$ 1.42 \\
BM-TR & 90.38 $\pm$ 1.07 & \textbf{92.27 $\pm$ 1.61} & 92.70 $\pm$ 1.19 & \textbf{93.81 $\pm$ 2.20} \\
\midrule
\multicolumn{5}{l}{\textbf{Intensity: 2 cls, $p=1.00$} \textit{(Passive $B=0\%$: Drift 96.77 $\pm$ 2.13)}} \\
UR & 97.55 $\pm$ 1.11 & 97.81 $\pm$ 0.83 & 98.33 $\pm$ 0.24 & 98.23 $\pm$ 0.55 \\
GM & 97.86 $\pm$ 1.15 & 97.97 $\pm$ 0.78 & 98.12 $\pm$ 0.68 & 98.07 $\pm$ 0.33 \\
BM-N & 98.28 $\pm$ 0.87 & 98.12 $\pm$ 0.68 & 98.44 $\pm$ 0.41 & 98.70 $\pm$ 0.39 \\
BM-R & \textbf{98.59 $\pm$ 0.41} & 98.18 $\pm$ 0.72 & \textbf{98.85 $\pm$ 0.50} & \textbf{98.80 $\pm$ 0.48} \\
BM-T & 98.39 $\pm$ 0.63 & \textbf{98.49 $\pm$ 0.63} & \textbf{98.85 $\pm$ 0.50} & 98.75 $\pm$ 0.72 \\
BM-TR & 98.49 $\pm$ 0.72 & 98.28 $\pm$ 0.81 & 98.80 $\pm$ 0.36 & \textbf{98.80 $\pm$ 0.48} \\
\midrule
\multicolumn{5}{l}{\textbf{Spread: 4 cls, $p=0.20$} \textit{(Passive $B=0\%$: Drift 65.02 $\pm$ 7.80)}} \\
UR & 66.54 $\pm$ 8.18 & 71.10 $\pm$ 2.12 & 71.23 $\pm$ 1.76 & \textbf{77.06 $\pm$ 4.58} \\
GM & 67.68 $\pm$ 7.76 & \textbf{74.27 $\pm$ 5.27} & \textbf{73.64 $\pm$ 2.88} & 76.93 $\pm$ 4.54 \\
BM-N & \textbf{69.46 $\pm$ 5.69} & 68.19 $\pm$ 1.95 & 71.74 $\pm$ 0.96 & 74.78 $\pm$ 0.88 \\
BM-R & 62.48 $\pm$ 8.16 & 59.06 $\pm$ 7.55 & 63.88 $\pm$ 5.98 & 67.93 $\pm$ 13.39 \\
BM-T & 57.16 $\pm$ 5.72 & 56.78 $\pm$ 11.00 & 57.03 $\pm$ 11.48 & 70.98 $\pm$ 4.81 \\
BM-TR & 63.24 $\pm$ 5.46 & 60.84 $\pm$ 4.61 & 58.30 $\pm$ 14.03 & 70.09 $\pm$ 9.66 \\
\midrule
\multicolumn{5}{l}{\textbf{Spread: 6 cls, $p=0.20$} \textit{(Passive $B=0\%$: Drift 59.13 $\pm$ 7.85)}} \\
UR & 61.92 $\pm$ 8.89 & 71.34 $\pm$ 4.84 & \textbf{73.15 $\pm$ 2.83} & \textbf{77.60 $\pm$ 4.54} \\
GM & \textbf{70.97 $\pm$ 5.78} & \textbf{72.32 $\pm$ 2.20} & 73.08 $\pm$ 1.48 & 73.38 $\pm$ 2.76 \\
BM-N & 64.78 $\pm$ 15.64 & 66.59 $\pm$ 14.09 & 69.08 $\pm$ 7.74 & 74.74 $\pm$ 1.76 \\
BM-R & 57.62 $\pm$ 10.45 & 56.26 $\pm$ 12.81 & 60.63 $\pm$ 11.99 & 73.60 $\pm$ 3.58 \\
BM-T & 61.92 $\pm$ 11.16 & 59.35 $\pm$ 12.21 & 63.20 $\pm$ 12.70 & 66.97 $\pm$ 7.89 \\
BM-TR & 58.45 $\pm$ 9.60 & 58.60 $\pm$ 12.47 & 59.20 $\pm$ 12.81 & 73.60 $\pm$ 3.58 \\
\midrule
\multicolumn{5}{l}{\textbf{Spread: 8 cls, $p=0.20$} \textit{(Passive $B=0\%$: Drift 64.00 $\pm$ 5.85)}} \\
UR & 65.88 $\pm$ 7.34 & 72.62 $\pm$ 9.89 & 75.77 $\pm$ 2.37 & 77.53 $\pm$ 3.98 \\
GM & 72.62 $\pm$ 8.51 & \textbf{73.28 $\pm$ 5.93} & 74.44 $\pm$ 5.00 & 77.53 $\pm$ 2.82 \\
BM-N & \textbf{72.98 $\pm$ 4.95} & 71.40 $\pm$ 7.75 & \textbf{76.14 $\pm$ 4.47} & \textbf{77.66 $\pm$ 2.43} \\
BM-R & 64.66 $\pm$ 10.54 & 62.54 $\pm$ 10.98 & 69.76 $\pm$ 6.48 & 76.93 $\pm$ 3.22 \\
BM-T & 61.57 $\pm$ 5.21 & 64.18 $\pm$ 11.49 & 65.45 $\pm$ 7.90 & 70.07 $\pm$ 9.20 \\
BM-TR & 62.78 $\pm$ 5.90 & 64.12 $\pm$ 11.64 & 64.54 $\pm$ 12.79 & 76.93 $\pm$ 3.22 \\
\midrule
\multicolumn{5}{l}{\textbf{Spread: 10 cls, $p=0.20$} \textit{(Passive $B=0\%$: Drift 61.22 $\pm$ 3.89)}} \\
UR & 65.10 $\pm$ 6.45 & 69.75 $\pm$ 6.20 & \textbf{73.89 $\pm$ 4.59} & 74.15 $\pm$ 3.47 \\
GM & \textbf{72.95 $\pm$ 3.78} & \textbf{73.00 $\pm$ 6.76} & 72.84 $\pm$ 7.21 & \textbf{76.24 $\pm$ 1.89} \\
BM-N & 65.57 $\pm$ 9.43 & 68.97 $\pm$ 7.57 & 72.74 $\pm$ 8.28 & 76.03 $\pm$ 0.50 \\
BM-R & 63.11 $\pm$ 10.15 & 62.11 $\pm$ 11.53 & 62.27 $\pm$ 5.04 & 74.52 $\pm$ 2.54 \\
BM-T & 62.85 $\pm$ 10.15 & 63.27 $\pm$ 10.00 & 61.59 $\pm$ 8.26 & 70.85 $\pm$ 9.99 \\
BM-TR & 60.39 $\pm$ 12.04 & 64.68 $\pm$ 11.33 & 62.79 $\pm$ 9.18 & 75.77 $\pm$ 1.58 \\
\bottomrule
\end{tabular}%
}
\end{table*}

%% file: tables/tab_appE_total_prop_p020.tex
\begin{table*}[p]
\centering
\caption{Complete concurrent total concept drift comparison under Prop. Match (2 drifted classes, $p=0.20$, mean $\pm$ std over 3 seeds). Regularisation weights $(\lambda_{\text{KD}}, \gamma_{\text{rep}})$ are shown in each dataset header. Best active strategy per dataset and budget is in \textbf{bold}.}
\label{tab:appE_total_prop_p020}
\footnotesize
\setlength{\tabcolsep}{4.5pt}
\resizebox{\textwidth}{!}{%
\begin{tabular}{llcccc}
\toprule
Strat. & $B$ & Task 1 Ret. (\%) & Task 3 Rec. (\%) & Drifted Reg. (\%) & Stream Mean (\%) \\
\midrule
\multicolumn{6}{l}{\textbf{Coloured MNIST} ($\lambda_{\text{KD}}=0.05, \gamma_{\text{rep}}=0.5$)} \\
Passive & 0\% & 91.44 $\pm$ 0.50 & 93.08 $\pm$ 0.27 & 0.00 $\pm$ 0.00 & 92.69 $\pm$ 0.20 \\
\cmidrule(lr){1-6}
UR & 2\% & 91.26 $\pm$ 0.70 & 93.69 $\pm$ 0.25 & 23.56 $\pm$ 12.38 & 92.63 $\pm$ 0.26 \\
GM & 2\% & \textbf{91.40 $\pm$ 0.33} & 93.78 $\pm$ 0.25 & 27.87 $\pm$ 7.33 & 92.69 $\pm$ 0.08 \\
BM-N & 2\% & 91.31 $\pm$ 0.57 & 94.50 $\pm$ 0.52 & 50.29 $\pm$ 14.66 & \textbf{92.77 $\pm$ 0.20} \\
BM-R & 2\% & 91.28 $\pm$ 0.61 & 94.08 $\pm$ 0.64 & 40.80 $\pm$ 17.97 & 92.74 $\pm$ 0.26 \\
BM-T & 2\% & 90.89 $\pm$ 0.79 & \textbf{94.56 $\pm$ 0.74} & \textbf{52.30 $\pm$ 19.98} & 92.69 $\pm$ 0.28 \\
BM-TR & 2\% & 91.14 $\pm$ 0.66 & 94.07 $\pm$ 0.54 & 38.51 $\pm$ 19.44 & 92.72 $\pm$ 0.26 \\
\cmidrule(lr){1-6}
UR & 10\% & \textbf{91.23 $\pm$ 0.39} & 94.24 $\pm$ 0.18 & 39.37 $\pm$ 8.15 & 92.77 $\pm$ 0.14 \\
GM & 10\% & \textbf{91.23 $\pm$ 0.73} & 94.40 $\pm$ 0.38 & 33.05 $\pm$ 6.97 & \textbf{92.86 $\pm$ 0.26} \\
BM-N & 10\% & 90.86 $\pm$ 0.64 & \textbf{94.74 $\pm$ 0.16} & \textbf{64.66 $\pm$ 12.93} & 92.39 $\pm$ 0.24 \\
BM-R & 10\% & 90.71 $\pm$ 0.50 & 94.66 $\pm$ 0.18 & 60.63 $\pm$ 5.61 & 92.69 $\pm$ 0.18 \\
BM-T & 10\% & 90.82 $\pm$ 0.54 & 94.63 $\pm$ 0.43 & 63.79 $\pm$ 5.97 & 92.65 $\pm$ 0.27 \\
BM-TR & 10\% & 90.80 $\pm$ 0.40 & 94.52 $\pm$ 0.24 & 60.34 $\pm$ 6.03 & 92.63 $\pm$ 0.14 \\
\midrule
\multicolumn{6}{l}{\textbf{ELEC2} ($\lambda_{\text{KD}}=0.05, \gamma_{\text{rep}}=0.5$)} \\
Passive & 0\% & 68.59 $\pm$ 5.54 & 65.32 $\pm$ 3.19 & 40.83 $\pm$ 3.12 & 68.14 $\pm$ 2.63 \\
\cmidrule(lr){1-6}
UR & 2\% & \textbf{67.63 $\pm$ 3.79} & 65.70 $\pm$ 1.85 & 46.67 $\pm$ 3.60 & \textbf{67.26 $\pm$ 1.79} \\
GM & 2\% & 65.96 $\pm$ 4.66 & 66.83 $\pm$ 1.97 & 52.90 $\pm$ 5.83 & 66.87 $\pm$ 2.09 \\
BM-N & 2\% & 62.60 $\pm$ 6.37 & 66.98 $\pm$ 2.83 & \textbf{57.58 $\pm$ 8.26} & 65.43 $\pm$ 3.07 \\
BM-R & 2\% & 63.07 $\pm$ 5.90 & \textbf{67.25 $\pm$ 3.22} & 56.26 $\pm$ 10.90 & 65.63 $\pm$ 3.38 \\
BM-T & 2\% & 62.32 $\pm$ 4.79 & 66.41 $\pm$ 3.01 & 54.32 $\pm$ 7.59 & 65.59 $\pm$ 2.65 \\
BM-TR & 2\% & 62.16 $\pm$ 6.31 & 67.17 $\pm$ 3.13 & 56.32 $\pm$ 11.00 & 65.39 $\pm$ 3.40 \\
\cmidrule(lr){1-6}
UR & 10\% & 66.35 $\pm$ 3.50 & 67.81 $\pm$ 2.50 & 56.57 $\pm$ 4.91 & 66.59 $\pm$ 1.89 \\
GM & 10\% & 57.31 $\pm$ 7.80 & 67.54 $\pm$ 3.38 & \textbf{75.05 $\pm$ 3.73} & 61.96 $\pm$ 4.26 \\
BM-N & 10\% & 59.72 $\pm$ 7.17 & \textbf{68.47 $\pm$ 4.31} & 67.82 $\pm$ 1.02 & 64.13 $\pm$ 5.06 \\
BM-R & 10\% & \textbf{66.63 $\pm$ 4.80} & 66.73 $\pm$ 4.45 & 51.91 $\pm$ 8.59 & \textbf{67.21 $\pm$ 3.31} \\
BM-T & 10\% & 63.10 $\pm$ 8.58 & 67.57 $\pm$ 4.10 & 55.93 $\pm$ 3.30 & 66.25 $\pm$ 5.36 \\
BM-TR & 10\% & \textbf{66.63 $\pm$ 4.80} & 66.73 $\pm$ 4.45 & 51.91 $\pm$ 8.59 & \textbf{67.21 $\pm$ 3.31} \\
\midrule
\multicolumn{6}{l}{\textbf{Covertype} ($\lambda_{\text{KD}}=0.05, \gamma_{\text{rep}}=0.5$)} \\
Passive & 0\% & 59.06 $\pm$ 2.08 & 60.58 $\pm$ 4.21 & 57.75 $\pm$ 43.97 & 55.52 $\pm$ 2.12 \\
\cmidrule(lr){1-6}
UR & 2\% & \textbf{59.78 $\pm$ 0.72} & \textbf{65.25 $\pm$ 4.03} & 58.88 $\pm$ 44.14 & 57.63 $\pm$ 2.50 \\
GM & 2\% & 58.86 $\pm$ 0.65 & 63.58 $\pm$ 4.54 & 57.30 $\pm$ 42.86 & 58.10 $\pm$ 2.88 \\
BM-N & 2\% & 59.56 $\pm$ 0.98 & 65.22 $\pm$ 1.18 & \textbf{60.69 $\pm$ 43.30} & \textbf{59.53 $\pm$ 1.36} \\
BM-R & 2\% & 58.81 $\pm$ 1.50 & 64.72 $\pm$ 2.48 & 55.72 $\pm$ 42.05 & 57.61 $\pm$ 3.02 \\
BM-T & 2\% & 58.81 $\pm$ 0.64 & 65.17 $\pm$ 1.84 & 56.96 $\pm$ 46.19 & 58.67 $\pm$ 2.88 \\
BM-TR & 2\% & 58.67 $\pm$ 1.50 & 64.25 $\pm$ 2.13 & 55.61 $\pm$ 42.94 & 57.46 $\pm$ 2.92 \\
\cmidrule(lr){1-6}
UR & 10\% & 60.94 $\pm$ 1.36 & 68.64 $\pm$ 2.95 & \textbf{62.78 $\pm$ 32.00} & 61.00 $\pm$ 2.85 \\
GM & 10\% & \textbf{61.03 $\pm$ 2.13} & \textbf{69.50 $\pm$ 3.47} & 61.87 $\pm$ 34.92 & \textbf{62.11 $\pm$ 3.59} \\
BM-N & 10\% & 60.03 $\pm$ 0.92 & 67.72 $\pm$ 1.93 & 61.88 $\pm$ 30.89 & 60.25 $\pm$ 1.88 \\
BM-R & 10\% & 59.19 $\pm$ 2.77 & 65.33 $\pm$ 1.76 & 62.33 $\pm$ 31.33 & 58.95 $\pm$ 0.50 \\
BM-T & 10\% & 60.47 $\pm$ 1.28 & 66.47 $\pm$ 1.07 & 60.14 $\pm$ 37.93 & 59.59 $\pm$ 1.76 \\
BM-TR & 10\% & 59.19 $\pm$ 2.77 & 65.33 $\pm$ 1.76 & 62.33 $\pm$ 31.33 & 58.95 $\pm$ 0.50 \\
\bottomrule
\end{tabular}%
}
\end{table*}

%% file: tables/tab_appE_total_prop_p050.tex
\begin{table*}[p]
\centering
\caption{Complete concurrent total concept drift comparison under Prop. Match (2 drifted classes, $p=0.50$, mean $\pm$ std over 3 seeds). Regularisation weights $(\lambda_{\text{KD}}, \gamma_{\text{rep}})$ are shown in each dataset header. Best active strategy per dataset and budget is in \textbf{bold}.}
\label{tab:appE_total_prop_p050}
\footnotesize
\setlength{\tabcolsep}{4.5pt}
\resizebox{\textwidth}{!}{%
\begin{tabular}{llcccc}
\toprule
Strat. & $B$ & Task 1 Ret. (\%) & Task 3 Rec. (\%) & Drifted Reg. (\%) & Stream Mean (\%) \\
\midrule
\multicolumn{6}{l}{\textbf{Coloured MNIST} ($\lambda_{\text{KD}}=0.05, \gamma_{\text{rep}}=0.5$)} \\
Passive & 0\% & 90.97 $\pm$ 0.39 & 89.20 $\pm$ 2.25 & 21.92 $\pm$ 23.01 & 90.95 $\pm$ 0.44 \\
\cmidrule(lr){1-6}
UR & 2\% & \textbf{90.73 $\pm$ 0.44} & 92.11 $\pm$ 0.92 & 52.17 $\pm$ 8.42 & \textbf{91.50 $\pm$ 0.32} \\
GM & 2\% & 90.58 $\pm$ 0.57 & \textbf{93.31 $\pm$ 1.22} & \textbf{66.10 $\pm$ 12.69} & 91.50 $\pm$ 0.24 \\
BM-N & 2\% & 89.87 $\pm$ 0.75 & 93.16 $\pm$ 1.25 & 65.41 $\pm$ 12.50 & 91.02 $\pm$ 0.51 \\
BM-R & 2\% & 90.20 $\pm$ 0.34 & 92.88 $\pm$ 0.99 & 62.33 $\pm$ 8.68 & 91.10 $\pm$ 0.12 \\
BM-T & 2\% & 90.21 $\pm$ 0.63 & 92.49 $\pm$ 0.97 & 58.79 $\pm$ 9.59 & 91.17 $\pm$ 0.21 \\
BM-TR & 2\% & 89.88 $\pm$ 0.53 & 93.14 $\pm$ 0.69 & 64.95 $\pm$ 7.40 & 90.92 $\pm$ 0.33 \\
\cmidrule(lr){1-6}
UR & 10\% & \textbf{90.52 $\pm$ 0.22} & 93.28 $\pm$ 1.46 & 63.81 $\pm$ 19.30 & \textbf{91.56 $\pm$ 0.37} \\
GM & 10\% & \textbf{90.52 $\pm$ 0.23} & 93.12 $\pm$ 1.78 & 61.76 $\pm$ 19.72 & 91.30 $\pm$ 0.25 \\
BM-N & 10\% & 89.39 $\pm$ 0.76 & 94.00 $\pm$ 1.06 & 73.97 $\pm$ 8.05 & 90.79 $\pm$ 0.54 \\
BM-R & 10\% & 88.87 $\pm$ 0.74 & \textbf{94.61 $\pm$ 0.78} & 77.97 $\pm$ 7.86 & 90.37 $\pm$ 0.80 \\
BM-T & 10\% & 88.97 $\pm$ 0.35 & 94.36 $\pm$ 0.75 & 77.40 $\pm$ 7.46 & 90.38 $\pm$ 0.67 \\
BM-TR & 10\% & 87.83 $\pm$ 0.90 & \textbf{94.61 $\pm$ 0.65} & \textbf{79.91 $\pm$ 8.25} & 89.81 $\pm$ 0.95 \\
\midrule
\multicolumn{6}{l}{\textbf{ELEC2} ($\lambda_{\text{KD}}=0.05, \gamma_{\text{rep}}=0.5$)} \\
Passive & 0\% & 62.93 $\pm$ 3.30 & 58.67 $\pm$ 7.18 & 45.61 $\pm$ 13.69 & 62.58 $\pm$ 0.47 \\
\cmidrule(lr){1-6}
UR & 2\% & \textbf{57.01 $\pm$ 4.50} & 63.43 $\pm$ 3.46 & 57.86 $\pm$ 6.10 & \textbf{60.45 $\pm$ 2.73} \\
GM & 2\% & 54.50 $\pm$ 7.02 & 65.54 $\pm$ 5.12 & 60.98 $\pm$ 11.35 & \textbf{60.45 $\pm$ 0.96} \\
BM-N & 2\% & 53.18 $\pm$ 7.93 & \textbf{66.64 $\pm$ 4.64} & \textbf{63.66 $\pm$ 11.57} & 59.88 $\pm$ 1.74 \\
BM-R & 2\% & 52.87 $\pm$ 6.26 & 64.60 $\pm$ 10.35 & 59.37 $\pm$ 20.25 & 59.60 $\pm$ 1.02 \\
BM-T & 2\% & 54.45 $\pm$ 9.78 & 65.19 $\pm$ 8.41 & 61.43 $\pm$ 17.61 & 60.05 $\pm$ 1.57 \\
BM-TR & 2\% & 54.67 $\pm$ 8.51 & 63.38 $\pm$ 12.08 & 57.67 $\pm$ 22.52 & 59.80 $\pm$ 1.25 \\
\cmidrule(lr){1-6}
UR & 10\% & 46.86 $\pm$ 8.17 & 70.56 $\pm$ 3.74 & 73.82 $\pm$ 6.79 & 58.42 $\pm$ 2.58 \\
GM & 10\% & 44.06 $\pm$ 4.90 & \textbf{72.12 $\pm$ 1.80} & \textbf{76.65 $\pm$ 2.50} & 57.18 $\pm$ 2.99 \\
BM-N & 10\% & 45.25 $\pm$ 5.73 & 69.99 $\pm$ 4.19 & 73.03 $\pm$ 9.39 & 57.58 $\pm$ 1.70 \\
BM-R & 10\% & 52.30 $\pm$ 11.46 & 67.16 $\pm$ 8.86 & 64.81 $\pm$ 20.19 & 59.81 $\pm$ 2.79 \\
BM-T & 10\% & \textbf{54.25 $\pm$ 9.11} & 64.81 $\pm$ 7.00 & 60.47 $\pm$ 15.87 & 59.78 $\pm$ 1.85 \\
BM-TR & 10\% & 53.18 $\pm$ 13.15 & 66.63 $\pm$ 9.30 & 64.09 $\pm$ 21.05 & \textbf{59.93 $\pm$ 3.07} \\
\midrule
\multicolumn{6}{l}{\textbf{Covertype} ($\lambda_{\text{KD}}=0.05, \gamma_{\text{rep}}=0.5$)} \\
Passive & 0\% & 59.75 $\pm$ 0.96 & 63.56 $\pm$ 2.72 & 50.05 $\pm$ 23.92 & 56.44 $\pm$ 2.79 \\
\cmidrule(lr){1-6}
UR & 2\% & \textbf{60.56 $\pm$ 1.10} & \textbf{66.36 $\pm$ 4.85} & 56.35 $\pm$ 30.60 & 57.95 $\pm$ 3.28 \\
GM & 2\% & 58.33 $\pm$ 1.67 & 64.89 $\pm$ 2.36 & \textbf{56.42 $\pm$ 15.15} & 57.32 $\pm$ 3.15 \\
BM-N & 2\% & 59.78 $\pm$ 1.50 & 65.67 $\pm$ 3.34 & 54.64 $\pm$ 20.22 & \textbf{59.53 $\pm$ 3.66} \\
BM-R & 2\% & 59.14 $\pm$ 0.54 & 65.06 $\pm$ 3.13 & 53.63 $\pm$ 19.74 & 58.17 $\pm$ 2.83 \\
BM-T & 2\% & 59.72 $\pm$ 1.00 & 65.39 $\pm$ 2.31 & 53.72 $\pm$ 20.78 & 58.33 $\pm$ 3.15 \\
BM-TR & 2\% & 59.28 $\pm$ 0.77 & 65.33 $\pm$ 2.62 & 53.84 $\pm$ 19.79 & 58.19 $\pm$ 2.74 \\
\cmidrule(lr){1-6}
UR & 10\% & 60.83 $\pm$ 2.40 & \textbf{69.72 $\pm$ 4.96} & \textbf{69.37 $\pm$ 19.49} & 60.67 $\pm$ 3.48 \\
GM & 10\% & \textbf{61.00 $\pm$ 1.28} & 69.17 $\pm$ 5.41 & 65.24 $\pm$ 15.07 & 60.22 $\pm$ 4.82 \\
BM-N & 10\% & 60.11 $\pm$ 1.64 & 67.47 $\pm$ 3.47 & 57.64 $\pm$ 15.65 & \textbf{60.89 $\pm$ 3.60} \\
BM-R & 10\% & 59.25 $\pm$ 2.46 & 64.14 $\pm$ 2.54 & 57.76 $\pm$ 11.76 & 57.97 $\pm$ 2.07 \\
BM-T & 10\% & 60.17 $\pm$ 2.31 & 65.89 $\pm$ 5.72 & 54.57 $\pm$ 21.09 & 60.48 $\pm$ 4.35 \\
BM-TR & 10\% & 59.25 $\pm$ 2.46 & 64.14 $\pm$ 2.54 & 57.76 $\pm$ 11.76 & 57.97 $\pm$ 2.07 \\
\bottomrule
\end{tabular}%
}
\end{table*}

%% file: tables/tab_appE_total_ul_p020.tex
\begin{table*}[p]
\centering
\caption{Complete concurrent total concept drift comparison under UL Surrogate (2 drifted classes, $p=0.20$, mean $\pm$ std over 3 seeds). Regularisation weights $(\lambda_{\text{KD}}, \gamma_{\text{rep}})$ are shown in each dataset header. Best active strategy per dataset and budget is in \textbf{bold}.}
\label{tab:appE_total_ul_p020}
\footnotesize
\setlength{\tabcolsep}{4.5pt}
\resizebox{\textwidth}{!}{%
\begin{tabular}{llcccc}
\toprule
Strat. & $B$ & Task 1 Ret. (\%) & Task 3 Rec. (\%) & Drifted Reg. (\%) & Stream Mean (\%) \\
\midrule
\multicolumn{6}{l}{\textbf{Coloured MNIST} ($\lambda_{\text{KD}}=0.05, \gamma_{\text{rep}}=0.0$)} \\
Passive & 0\% & 85.71 $\pm$ 2.03 & 90.69 $\pm$ 0.98 & 35.34 $\pm$ 9.94 & 88.07 $\pm$ 1.32 \\
\cmidrule(lr){1-6}
UR & 2\% & 85.37 $\pm$ 1.86 & 91.63 $\pm$ 0.35 & 43.10 $\pm$ 12.76 & 88.11 $\pm$ 0.98 \\
GM & 2\% & 85.41 $\pm$ 1.30 & 91.07 $\pm$ 0.67 & 45.98 $\pm$ 10.95 & 88.00 $\pm$ 1.00 \\
BM-N & 2\% & \textbf{85.82 $\pm$ 1.68} & \textbf{92.00 $\pm$ 0.90} & \textbf{59.20 $\pm$ 5.54} & \textbf{88.41 $\pm$ 1.26} \\
BM-R & 2\% & 85.59 $\pm$ 2.07 & 91.56 $\pm$ 0.85 & 58.05 $\pm$ 3.59 & 88.26 $\pm$ 1.29 \\
BM-T & 2\% & 85.41 $\pm$ 1.79 & 91.33 $\pm$ 0.73 & 56.03 $\pm$ 10.77 & 88.01 $\pm$ 1.21 \\
BM-TR & 2\% & 85.50 $\pm$ 1.84 & 91.31 $\pm$ 0.56 & 52.30 $\pm$ 10.28 & 88.03 $\pm$ 1.20 \\
\cmidrule(lr){1-6}
UR & 10\% & 86.23 $\pm$ 0.62 & 92.22 $\pm$ 0.68 & 53.16 $\pm$ 4.25 & 88.60 $\pm$ 0.48 \\
GM & 10\% & \textbf{86.54 $\pm$ 1.86} & 92.11 $\pm$ 0.97 & 51.72 $\pm$ 2.99 & 88.88 $\pm$ 1.22 \\
BM-N & 10\% & 85.98 $\pm$ 1.47 & \textbf{92.67 $\pm$ 0.71} & \textbf{72.41 $\pm$ 12.70} & 88.56 $\pm$ 0.78 \\
BM-R & 10\% & 86.32 $\pm$ 1.29 & 92.00 $\pm$ 0.49 & 63.22 $\pm$ 4.07 & 88.90 $\pm$ 0.90 \\
BM-T & 10\% & 86.22 $\pm$ 1.27 & 92.03 $\pm$ 0.58 & 62.64 $\pm$ 3.59 & 88.82 $\pm$ 0.92 \\
BM-TR & 10\% & 86.31 $\pm$ 1.59 & 91.92 $\pm$ 0.66 & 60.06 $\pm$ 6.12 & \textbf{88.92 $\pm$ 0.90} \\
\midrule
\multicolumn{6}{l}{\textbf{ELEC2} ($\lambda_{\text{KD}}=0.05, \gamma_{\text{rep}}=0.5$)} \\
Passive & 0\% & 63.97 $\pm$ 2.88 & 67.19 $\pm$ 4.40 & 53.57 $\pm$ 4.48 & 66.21 $\pm$ 1.99 \\
\cmidrule(lr){1-6}
UR & 2\% & 61.88 $\pm$ 5.86 & 64.80 $\pm$ 1.88 & 56.62 $\pm$ 2.96 & 63.81 $\pm$ 2.07 \\
GM & 2\% & \textbf{67.52 $\pm$ 4.54} & 68.07 $\pm$ 2.62 & 56.28 $\pm$ 2.29 & \textbf{67.21 $\pm$ 2.81} \\
BM-N & 2\% & 63.40 $\pm$ 7.57 & 67.51 $\pm$ 3.11 & 62.48 $\pm$ 9.76 & 65.50 $\pm$ 4.11 \\
BM-R & 2\% & 60.43 $\pm$ 2.80 & 67.30 $\pm$ 2.95 & 63.34 $\pm$ 11.97 & 63.98 $\pm$ 1.73 \\
BM-T & 2\% & 59.21 $\pm$ 1.11 & 67.94 $\pm$ 1.85 & 64.59 $\pm$ 11.20 & 63.94 $\pm$ 0.64 \\
BM-TR & 2\% & 59.48 $\pm$ 0.78 & \textbf{68.17 $\pm$ 2.16} & \textbf{64.96 $\pm$ 11.60} & 64.21 $\pm$ 1.07 \\
\cmidrule(lr){1-6}
UR & 10\% & 64.61 $\pm$ 3.58 & 66.81 $\pm$ 3.33 & 64.92 $\pm$ 0.49 & 64.57 $\pm$ 2.88 \\
GM & 10\% & 61.18 $\pm$ 5.84 & 67.88 $\pm$ 3.49 & \textbf{71.50 $\pm$ 3.20} & 63.60 $\pm$ 3.50 \\
BM-N & 10\% & 62.96 $\pm$ 4.00 & 66.92 $\pm$ 4.12 & 65.88 $\pm$ 0.49 & 64.15 $\pm$ 3.39 \\
BM-R & 10\% & 65.70 $\pm$ 2.95 & \textbf{68.30 $\pm$ 3.92} & 57.74 $\pm$ 7.33 & 66.84 $\pm$ 2.77 \\
BM-T & 10\% & \textbf{66.53 $\pm$ 4.37} & 68.26 $\pm$ 3.87 & 58.61 $\pm$ 7.64 & \textbf{67.11 $\pm$ 3.18} \\
BM-TR & 10\% & 65.70 $\pm$ 2.95 & \textbf{68.30 $\pm$ 3.92} & 57.74 $\pm$ 7.33 & 66.84 $\pm$ 2.77 \\
\midrule
\multicolumn{6}{l}{\textbf{Covertype} ($\lambda_{\text{KD}}=0.05, \gamma_{\text{rep}}=0.5$)} \\
Passive & 0\% & 60.33 $\pm$ 1.91 & 61.14 $\pm$ 8.76 & 58.62 $\pm$ 36.33 & 58.78 $\pm$ 1.55 \\
\cmidrule(lr){1-6}
UR & 2\% & 61.33 $\pm$ 0.58 & \textbf{67.53 $\pm$ 2.42} & 54.24 $\pm$ 27.55 & \textbf{61.61 $\pm$ 1.50} \\
GM & 2\% & \textbf{61.81 $\pm$ 0.54} & 63.97 $\pm$ 6.16 & 64.46 $\pm$ 37.98 & 60.63 $\pm$ 2.85 \\
BM-N & 2\% & 61.64 $\pm$ 0.43 & 66.31 $\pm$ 5.13 & \textbf{65.13 $\pm$ 30.58} & 61.60 $\pm$ 2.02 \\
BM-R & 2\% & 61.56 $\pm$ 1.06 & 65.89 $\pm$ 5.87 & 60.42 $\pm$ 31.17 & 61.16 $\pm$ 1.81 \\
BM-T & 2\% & 60.69 $\pm$ 0.54 & 66.14 $\pm$ 3.31 & 62.91 $\pm$ 29.00 & 60.67 $\pm$ 0.96 \\
BM-TR & 2\% & 61.53 $\pm$ 1.14 & 65.53 $\pm$ 6.07 & 60.42 $\pm$ 31.17 & 61.08 $\pm$ 1.89 \\
\cmidrule(lr){1-6}
UR & 10\% & 61.56 $\pm$ 0.24 & 67.31 $\pm$ 5.42 & 64.28 $\pm$ 31.38 & 61.77 $\pm$ 2.76 \\
GM & 10\% & 61.64 $\pm$ 2.56 & \textbf{69.89 $\pm$ 2.66} & 64.69 $\pm$ 35.37 & \textbf{62.40 $\pm$ 2.04} \\
BM-N & 10\% & \textbf{61.97 $\pm$ 0.63} & 68.22 $\pm$ 3.86 & \textbf{65.73 $\pm$ 27.10} & 62.31 $\pm$ 2.09 \\
BM-R & 10\% & 61.72 $\pm$ 0.84 & 65.47 $\pm$ 8.75 & 65.62 $\pm$ 27.63 & 61.15 $\pm$ 3.67 \\
BM-T & 10\% & 61.50 $\pm$ 0.36 & 64.89 $\pm$ 7.86 & 65.17 $\pm$ 27.42 & 61.05 $\pm$ 3.35 \\
BM-TR & 10\% & 61.72 $\pm$ 0.84 & 65.47 $\pm$ 8.75 & 65.62 $\pm$ 27.63 & 61.15 $\pm$ 3.67 \\
\bottomrule
\end{tabular}%
}
\end{table*}

%% file: tables/tab_appE_total_ul_p050.tex
\begin{table*}[p]
\centering
\caption{Complete concurrent total concept drift comparison under UL Surrogate (2 drifted classes, $p=0.50$, mean $\pm$ std over 3 seeds). Regularisation weights $(\lambda_{\text{KD}}, \gamma_{\text{rep}})$ are shown in each dataset header. Best active strategy per dataset and budget is in \textbf{bold}.}
\label{tab:appE_total_ul_p050}
\footnotesize
\setlength{\tabcolsep}{4.5pt}
\resizebox{\textwidth}{!}{%
\begin{tabular}{llcccc}
\toprule
Strat. & $B$ & Task 1 Ret. (\%) & Task 3 Rec. (\%) & Drifted Reg. (\%) & Stream Mean (\%) \\
\midrule
\multicolumn{6}{l}{\textbf{Coloured MNIST} ($\lambda_{\text{KD}}=0.05, \gamma_{\text{rep}}=0.0$)} \\
Passive & 0\% & 78.51 $\pm$ 2.80 & 90.40 $\pm$ 0.26 & 64.73 $\pm$ 10.65 & 83.40 $\pm$ 1.28 \\
\cmidrule(lr){1-6}
UR & 2\% & \textbf{78.47 $\pm$ 2.02} & 90.76 $\pm$ 0.21 & 68.84 $\pm$ 6.34 & \textbf{83.46 $\pm$ 1.08} \\
GM & 2\% & 77.78 $\pm$ 2.27 & 91.30 $\pm$ 0.17 & 72.37 $\pm$ 2.52 & 83.36 $\pm$ 1.07 \\
BM-N & 2\% & 77.98 $\pm$ 2.93 & 91.41 $\pm$ 0.58 & 77.40 $\pm$ 6.99 & 83.24 $\pm$ 1.54 \\
BM-R & 2\% & 77.87 $\pm$ 2.84 & 91.62 $\pm$ 0.53 & 78.08 $\pm$ 9.95 & 83.30 $\pm$ 1.37 \\
BM-T & 2\% & 77.56 $\pm$ 3.05 & 91.23 $\pm$ 0.03 & 76.26 $\pm$ 10.81 & 83.03 $\pm$ 1.74 \\
BM-TR & 2\% & 77.50 $\pm$ 3.47 & \textbf{91.71 $\pm$ 0.83} & \textbf{80.14 $\pm$ 8.86} & 83.14 $\pm$ 1.67 \\
\cmidrule(lr){1-6}
UR & 10\% & \textbf{78.24 $\pm$ 1.11} & 92.28 $\pm$ 0.42 & 78.65 $\pm$ 6.93 & 83.81 $\pm$ 0.64 \\
GM & 10\% & 78.09 $\pm$ 1.31 & 91.97 $\pm$ 0.90 & 78.77 $\pm$ 10.97 & 83.58 $\pm$ 0.38 \\
BM-N & 10\% & 78.20 $\pm$ 1.24 & \textbf{92.84 $\pm$ 0.35} & 85.50 $\pm$ 2.99 & 83.84 $\pm$ 0.49 \\
BM-R & 10\% & 78.18 $\pm$ 1.86 & 92.36 $\pm$ 0.25 & 82.42 $\pm$ 5.31 & 83.69 $\pm$ 0.85 \\
BM-T & 10\% & 78.22 $\pm$ 1.63 & 92.48 $\pm$ 0.36 & 85.84 $\pm$ 5.20 & \textbf{83.88 $\pm$ 0.62} \\
BM-TR & 10\% & 77.77 $\pm$ 1.53 & 92.80 $\pm$ 0.35 & \textbf{87.21 $\pm$ 4.46} & 83.76 $\pm$ 0.50 \\
\midrule
\multicolumn{6}{l}{\textbf{ELEC2} ($\lambda_{\text{KD}}=0.05, \gamma_{\text{rep}}=0.5$)} \\
Passive & 0\% & 48.52 $\pm$ 3.03 & 68.84 $\pm$ 1.74 & 69.43 $\pm$ 1.50 & 58.59 $\pm$ 1.24 \\
\cmidrule(lr){1-6}
UR & 2\% & 47.53 $\pm$ 4.98 & 68.24 $\pm$ 2.91 & 70.74 $\pm$ 5.76 & 57.74 $\pm$ 2.25 \\
GM & 2\% & 49.09 $\pm$ 5.67 & 67.21 $\pm$ 4.40 & 65.95 $\pm$ 8.69 & \textbf{58.62 $\pm$ 1.45} \\
BM-N & 2\% & 47.59 $\pm$ 3.61 & 67.79 $\pm$ 3.55 & 67.61 $\pm$ 5.26 & 57.59 $\pm$ 0.98 \\
BM-R & 2\% & 47.02 $\pm$ 5.00 & \textbf{70.09 $\pm$ 4.66} & \textbf{72.79 $\pm$ 5.90} & 58.01 $\pm$ 1.09 \\
BM-T & 2\% & \textbf{49.19 $\pm$ 6.34} & 69.39 $\pm$ 5.35 & 70.78 $\pm$ 6.56 & 58.47 $\pm$ 2.00 \\
BM-TR & 2\% & 47.10 $\pm$ 4.79 & 69.61 $\pm$ 5.24 & 71.48 $\pm$ 7.47 & 57.93 $\pm$ 1.40 \\
\cmidrule(lr){1-6}
UR & 10\% & 44.64 $\pm$ 4.58 & 68.49 $\pm$ 5.93 & \textbf{73.20 $\pm$ 7.25} & 56.12 $\pm$ 0.72 \\
GM & 10\% & 45.02 $\pm$ 2.10 & \textbf{69.78 $\pm$ 2.98} & 72.96 $\pm$ 2.49 & 56.73 $\pm$ 1.14 \\
BM-N & 10\% & 48.43 $\pm$ 4.06 & 69.11 $\pm$ 3.19 & 71.79 $\pm$ 5.28 & 58.42 $\pm$ 0.81 \\
BM-R & 10\% & \textbf{52.06 $\pm$ 7.59} & 67.66 $\pm$ 5.10 & 68.54 $\pm$ 9.36 & \textbf{59.54 $\pm$ 2.49} \\
BM-T & 10\% & 48.54 $\pm$ 6.27 & 68.21 $\pm$ 4.59 & 68.79 $\pm$ 7.25 & 58.23 $\pm$ 2.37 \\
BM-TR & 10\% & 51.55 $\pm$ 7.20 & 68.07 $\pm$ 5.40 & 68.93 $\pm$ 9.57 & 59.51 $\pm$ 2.67 \\
\midrule
\multicolumn{6}{l}{\textbf{Covertype} ($\lambda_{\text{KD}}=0.05, \gamma_{\text{rep}}=0.5$)} \\
Passive & 0\% & 60.44 $\pm$ 3.05 & 61.72 $\pm$ 8.08 & 50.69 $\pm$ 26.86 & 58.38 $\pm$ 1.74 \\
\cmidrule(lr){1-6}
UR & 2\% & 61.00 $\pm$ 1.29 & \textbf{67.17 $\pm$ 4.63} & 55.77 $\pm$ 29.09 & 60.56 $\pm$ 1.75 \\
GM & 2\% & \textbf{62.19 $\pm$ 0.72} & 67.08 $\pm$ 5.80 & \textbf{59.90 $\pm$ 19.60} & \textbf{60.96 $\pm$ 2.59} \\
BM-N & 2\% & 59.92 $\pm$ 2.95 & 64.14 $\pm$ 6.80 & 53.70 $\pm$ 25.65 & 59.16 $\pm$ 1.87 \\
BM-R & 2\% & 60.17 $\pm$ 1.58 & 64.14 $\pm$ 6.79 & 52.06 $\pm$ 27.41 & 59.20 $\pm$ 1.44 \\
BM-T & 2\% & 60.83 $\pm$ 2.89 & 65.33 $\pm$ 6.39 & 54.75 $\pm$ 25.70 & 60.12 $\pm$ 1.84 \\
BM-TR & 2\% & 59.83 $\pm$ 2.87 & 64.19 $\pm$ 5.75 & 58.43 $\pm$ 20.54 & 59.03 $\pm$ 0.95 \\
\cmidrule(lr){1-6}
UR & 10\% & 60.61 $\pm$ 1.55 & \textbf{69.75 $\pm$ 4.79} & \textbf{69.66 $\pm$ 23.51} & 61.24 $\pm$ 2.35 \\
GM & 10\% & 62.08 $\pm$ 1.30 & 69.72 $\pm$ 3.75 & 64.23 $\pm$ 16.03 & 61.28 $\pm$ 2.39 \\
BM-N & 10\% & \textbf{62.14 $\pm$ 0.92} & 67.81 $\pm$ 5.47 & 60.38 $\pm$ 21.11 & \textbf{61.60 $\pm$ 2.85} \\
BM-R & 10\% & 61.53 $\pm$ 1.47 & 64.78 $\pm$ 7.34 & 59.17 $\pm$ 21.92 & 59.78 $\pm$ 1.96 \\
BM-T & 10\% & 61.67 $\pm$ 1.60 & 62.14 $\pm$ 12.76 & 54.31 $\pm$ 26.16 & 59.19 $\pm$ 4.84 \\
BM-TR & 10\% & 61.53 $\pm$ 1.47 & 64.78 $\pm$ 7.34 & 59.17 $\pm$ 21.92 & 59.78 $\pm$ 1.96 \\
\bottomrule
\end{tabular}%
}
\end{table*}